\documentclass{article}
\usepackage[T1]{fontenc}
\usepackage{graphicx,booktabs}
\usepackage[hyperfootnotes=false]{hyperref}
\usepackage[preprint]{icml2027}
\newcommand{\PreprintAuthor}{Di Wu}
\newcommand{\PreprintEmail}{smallshoots12670@gmail.com}
\newcommand*{\PreprintAffiliation}{College of Computer Science and Technology, Inner Mongolia Minzu University, Tongliao, Inner Mongolia, China}
\renewcommand{\bottomtitlebar}{\vskip .22in\hrule height 1pt\vskip \dimexpr.3in-12pt\relax}

\hypersetup{pdfsubject={Preprint on repeated K-fold cross-validation}}
\makeatletter
\newcommand{\PreprintNotice}{%
  \global\icml@noticeprintedtrue
  \begingroup\let\thefootnote\relax
  \footnotetext{\hspace*{-\footnotesep}\textit{Preprint. Revised January 2027.}\quad\href{https://github.com/Smallshoots/ranking-risk-grouped-cv}{Code and data}}%
  \endgroup}
\makeatother
\usepackage{amsmath,amssymb,amsthm,mathtools}
\usepackage{tikz}
\usepackage{microtype}
\definecolor{deep}{HTML}{005E64}
\definecolor{warn}{HTML}{A13621}
\definecolor{slate}{HTML}{344951}
\definecolor{shade}{HTML}{FAEDE6}
\definecolor{mist}{HTML}{E4F2F1}
\newtheorem{theorem}{Theorem}
\newtheorem{proposition}[theorem]{Proposition}
\newtheorem{corollary}[theorem]{Corollary}
\newtheorem{lemma}[theorem]{Lemma}
\newcommand{\E}{\mathbb{E}}
\newcommand{\Prob}{\mathbb{P}}
\newcommand{\ind}{\mathbf{1}}
\newcommand{\R}{\mathbb{R}}

\newcommand{\calT}{\mathcal{T}}
\newcommand{\calA}{\mathcal{A}}

\newcommand{\calP}{\mathcal{P}}
\newcommand{\calI}{\mathcal{I}}

\newcommand{\calV}{\mathcal{V}}

\newcommand{\Var}{\operatorname{Var}}

\newcommand{\Cov}{\operatorname{Cov}}

\newcommand{\triple}{\binom{[n]}{3}}
\newcommand{\trip}{\binom n3}

\newcommand{\nn}{\nonumber}

\newcommand{\argmin}{\operatorname*{arg\,min}}
\newcommand{\argmax}{\operatorname*{arg\,max}}
\newcommand{\KL}{D_{\mathrm{KL}}}

\newcommand{\cG}{\mathcal G}
\newcommand{\cH}{\mathcal H}

\icmltitlerunning{The Cost of Variance Minimization in Repeated K-Fold Cross-Validation}
\begin{document}
\twocolumn[
\icmltitle{The Cost of Variance Minimization in Repeated\texorpdfstring{\\}{ }K-Fold Cross-Validation}
\begin{icmlauthorlist}
\icmlauthor{\PreprintAuthor}{}
\ifx\PreprintAffiliation\empty\else\\{\small\PreprintAffiliation}\fi
\\\href{mailto:\PreprintEmail}{\small\texttt{\PreprintEmail}}
\end{icmlauthorlist}
\icmlkeywords{cross-validation, model selection, permutation statistics, experimental design}
\vskip 0.20in
]
\PreprintNotice

\begin{abstract}
Does estimating a score difference more precisely help select the better classifier? We fix the data and assign participants by one uniform permutation to all rounds of $K$-fold cross-validation. A reversal means that the winner over all splits at that training size loses on the chosen schedule. For two rounds with distinct test folds, we characterize the overlap caps admitting a binary task where every variance minimizer maximizes reversal risk and a safer schedule exists. On synthetic five- and ten-fold tasks, the risk gap exceeds 12 percentage points against the safest schedule but stays below 0.2 points against independent rounds. Even allowing $5\%$ more variance leaves over 11 points against the safest schedule. Now assume the exhaustive lead is at least $\rho_0$ times the range of fold differences. For fixed $R\ge2$ rounds over all schedules with distinct folds of size at least three, the worst excess risk vanishes exactly when $K\rho_0$ diverges. For $\rho_0=O(K^{-1/2})$, its order is $(1+K\rho_0)^{-1}$ uniformly in fold size, even for the safest variance minimizer. In this regime the worst excess loss in exhaustive score is of order $1/K$ in range units.
\end{abstract}
\section{Introduction}\label{sec:intro}

Suppose a lab can afford ten fits per classifier. It runs two rounds of five-fold cross-validation on 150 participants. For the second round, should the lab spread the members of each original fold equally across the five new folds?

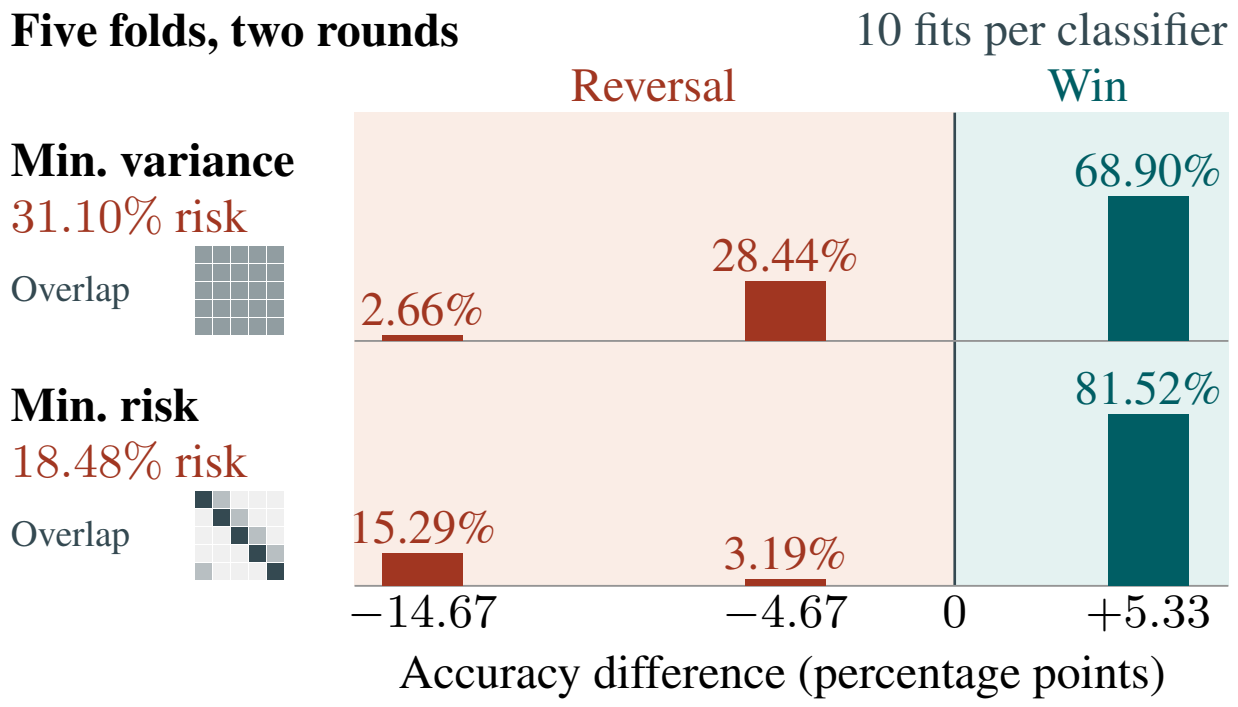
\begin{figure}[!ht]
\centering
\begin{tikzpicture}[x=1cm,y=1cm,font=\footnotesize]
\node[anchor=west,inner sep=0pt] at (0,4.27){\textbf{Five folds, two rounds}};
\node[anchor=east,inner sep=0pt,slate] at (8.06,4.27){10 fits per classifier};
\fill[fill=shade] (2.28,.62) rectangle (6.25,3.75);
\fill[mist] (6.25,.62) rectangle (8.06,3.75);
\draw[slate,line width=.5pt] (6.25,.62)--(6.25,3.75);
\node[warn] at (4.26,3.93){Reversal};
\node[deep] at (7.13,3.93){Win};
\foreach \idx/\base/\a/\b/\c/\loss/\desc in {
0/2.24/2.66/28.44/68.90/31.10/Min.\ variance,
1/.62/15.29/3.19/81.52/18.48/Min.\ risk}{
\draw[black!42,line width=.35pt] (2.28,\base)--(8.06,\base);
\begin{scope}[shift={(0,\base)}]
\node[anchor=west,inner sep=0pt] at (0,1.20){\textbf{\desc}};
\node[anchor=west,inner sep=0pt,warn] at (0,.83){$\loss\%$ risk};
\foreach \x/\val/\tone in {2.73/\a/warn,5.13/\b/warn,7.53/\c/deep}{
 \fill[\tone] (\x-.265,0) rectangle (\x+.265,{\val*.0139});
 \node[text=\tone,above,inner sep=1.6pt,font=\footnotesize] at (\x,{\val*.0139}){\val\%};
}
\foreach \i in {0,1,2,3,4}{
 \foreach \j in {0,1,2,3,4}{
  \ifnum\idx=0
    \fill[slate!54] ({1.23+.119*\j},{.042+.119*(4-\i)}) rectangle ++(.106,.106);
  \else
    \pgfmathtruncatemacro{\dist}{mod(5+\j-\i,5)}
    \ifnum\dist=0 \def\cc{slate}\else \ifnum\dist=1 \def\cc{slate!35}\else \def\cc{black!6}\fi\fi
    \fill[\cc] ({1.23+.119*\j},{.042+.119*(4-\i)}) rectangle ++(.106,.106);
  \fi
 }}
\node[anchor=west,inner sep=0pt,slate,font=\scriptsize] at (0,.32){Overlap};
\end{scope}}
\foreach \x/\lab in {2.73/-14.67,5.13/-4.67,6.25/0,7.53/+5.33}
 \node[below,inner sep=1.7pt] at (\x,.62){$\lab$};
\node at (5.11,.02){Accuracy difference (percentage points)};
\end{tikzpicture}
\caption{Exact probabilities on a constructed task with 150 participants. The grids show the overlap of first- and second-round folds. Each row splits 30 people as $(6,6,6,6,6)$ or as a shift of $(29,1,0,0,0)$. A bar's height gives the probability of that outcome. Both schedules estimate the same $1.96$-point lead.}
\label{fig:opening}
\end{figure}

On the synthetic task in Figure~\ref{fig:opening}, this rule gives the smallest possible mean squared error for the difference in accuracy. It also gives the \emph{highest} probability of naming the wrong winner. Another schedule at the same cost cuts that probability from $31.10\%$ to $18.48\%$.

We define the reference winner by averaging each classifier's accuracy over every test set of 30, training on the other 120 each time. On these fixed data, the expected score difference is the same for every schedule. How often it changes sign depends on who is tested together.

Variance measures the mean squared error in estimating the lead. Given the score table, it follows from fold overlaps \citep{fuchs,fuchs16} and predicts correct selection under a normal approximation \citep{arlot}. A one-sided moment bound also motivates optimizing the mean and variance of score differences \citep{xue}. We ask how much this proxy can cost when the mean is fixed and every variance is known exactly.

The two negative outcomes in Figure~\ref{fig:opening} show why these objectives can conflict. The more precise schedule makes severe defeats rare, but narrow defeats become much more common. A rule that awards the win to the larger score counts both defeats equally.

\paragraph{Three results.}
First, we characterize when two rounds allow every variance minimizer to maximize risk. One pair of learning rules covers all such cases. Ridge classifiers illustrate the effect at five and ten folds.

Second, we bound the excess probability of choosing the exhaustive loser. The bound depends on the number of folds and stays uniform as their size grows. We prove a matching lower bound for close comparisons, simultaneously for \emph{all} variance minimizers on the same score table. We identify when the worst excess risk vanishes and give a sufficient tolerance for near minimizers.

Third, we quantify the expected loss in exhaustive score. This loss can vanish even when reversals remain frequent. We examine both measures on two activity datasets and give a way to certify a winner when training is sufficiently stable.

\section{What Is Being Optimized?}\label{sec:design}

\paragraph{A fixed reference.}
Let $n=Ks$ participants each contribute one or more observations. For every set $T$ of $s$ participants, train both learners on its complement and let $g(T)$ be the first test score minus the second. Keep preprocessing rules and fit-level randomness fixed. Define
\[
 \mu=\binom ns^{-1}\sum_{|T|=s}g(T),\qquad
 B=\max_T g(T)-\min_T g(T).
\]
Orient the comparison so $\mu>0$. We assume $B>0$ since a constant table gives no reversals. Write $\rho=\mu/B$ for the relative lead. These quantities describe a fixed benchmark. Predicting performance on new participants requires an additional sampling model.

\paragraph{The randomization.}
A schedule $A$ specifies $R$ partitions of $n$ positions into $K$ equal folds. Assign participants to positions by one uniform permutation $\pi$ and keep that assignment for all rounds. If $\mathcal B(A)$ lists the $RK$ fold slots, put
\[
 D_A=\frac{1}{RK}\sum_{S\in\mathcal B(A)}g(\pi S),\qquad
 p_A=\Prob(D_A<0).
\]
A reversal is strict. We report ties separately. Each $\pi S$ is uniform, so $\E D_A=\mu$ and $\sigma_A^2=\Var D_A$ equals the mean squared error for $\mu$. Because each round tests every participant once, any additive term $\sum_{i\in T}a_i$ contributes the constant $K^{-1}\sum_i a_i$ to the average.

\paragraph{A common budget.}
The \emph{full family} consists of all schedules in which no test fold occurs twice. Each uses $RK$ fits per learner. Participants may meet repeatedly. We also study restrictions such as requiring that any two folds from different rounds share at most half their members. We always compare schedules at the same $K,s,R$. Letting $K$ grow at fixed $R$ increases the budget. Choosing $K$ at a fixed total cost would also change training size.

\paragraph{The price of using variance.}
For a nonempty, prespecified family $\calA$ set
\[
 \calV=\argmin_{A\in\calA}\sigma_A^2,\qquad
 p^*=\min_{A\in\calA}p_A,\qquad
 \sigma_v=\min_{A\in\calA}\sigma_A .
\]
To separate a failure of the objective from an unlucky choice between minimizers, define
\begin{equation}\label{eq:deltas}
 \Delta_-=\min_{A\in\calV}p_A-p^*,\qquad
 \Delta_+=\max_{A\in\calV}p_A-p^* .
\end{equation}
A positive $\Delta_-$ means every variance minimizer loses to some other schedule. A small $\Delta_+$ protects every minimizer. These are comparisons between ideal choices given $g$. Learning which schedule to use from a few observed folds is a separate statistical problem.

Independent rounds amount to drawing a random schedule before applying $\pi$. Because all schedules have mean $\mu$, mixing them averages both their risks and their variances. A mixture supported on $\calA$ can therefore improve neither minimum. With just one round, all schedules have the same distribution.

\section{When Precision and Selection Conflict}\label{sec:reverse}

Two rounds suffice to characterize the possibility of a complete reversal of objectives. Write $X=(x_{ij})$ for the overlap table. Its entry $x_{ij}$ counts how many positions in fold $i$ of round one also belong to fold $j$ of round two. Row and column sums are $s$. Conversely, any nonnegative integer table with these margins gives a schedule by assigning $x_{ij}$ positions to cell $(i,j)$.

Fix an integer cap $1\le u<s$ on each entry. The choice $u=s-1$ excludes only repeated folds. The choice $u=\lfloor s/2\rfloor$ excludes large overlaps as well. A schedule exists exactly when $Ku\ge s$, since cyclic shifts of a row of sum $s$ give the required margins.

\begin{theorem}[Complete reversal]\label{thm:reverse}
Let $K\ge2$ and $Ku\ge s$. Over the two-round family with cap $u$, there exists a binary classification task with $\Delta_->0$ if and only if
\begin{equation}\label{eq:cap}
 u\ge2\qquad\text{and}\qquad Ku\ge s+2 .
\end{equation}
Whenever~\eqref{eq:cap} holds, a task can satisfy both
\begin{align*}
 \argmin_A \sigma_A^2&=\argmax_A p_A,\\
 \argmax_A \sigma_A^2&=\argmin_A p_A .
\end{align*}
One pair of fixed learning rules and prefixes of one data sequence suffice for all these parameters. Every assignment gives a strict ranking.
\end{theorem}

For distinct folds this covers $K\ge3,s\ge3$ as well as $K=2,s\ge4$.

To see the boundary, consider two folds. With four people per fold, rows can be $(2,2)$ or $(3,1)$ up to order. With three people per fold only $(2,1)$ remains. The theorem characterizes when the objectives \emph{can} disagree globally. Section~\ref{sec:data} gives examples of agreement on measured data.

\paragraph{Implementing an overlap table.}
Draw the first partition uniformly. Within each fold $i$, randomly send $x_{ij}$ of its participants to each new fold $j$, uniformly over all allocations with those counts. This realizes the common permutation without consulting labels or scores. Ordinary independent repetition leaves the overlap table itself to chance.

\subsection{Why lower variance can cost more errors}

\begin{figure}[t]
\centering
\begin{tikzpicture}[x=1cm,y=1cm,font=\footnotesize]
\foreach \yb/\dist/\lab/\fr in {2.04/2.06/Events spread out/More reversals,.25/.47/Events coincide/Fewer reversals}{
\begin{scope}[shift={(0,\yb)}]
\node[anchor=west,inner sep=0pt,slate] at (0,1.17){\textbf{\lab}};
\node[anchor=east,inner sep=0pt,warn] at (8.03,1.17){\fr};
\foreach \yc/\start/\lbl in {.72/2.02/First round,.31/{2.02+\dist}/Second round}{
  \node[anchor=east,inner sep=1pt] at (1.87,\yc){\lbl};
  \fill[black!6] (2.02,\yc-.13) rectangle (8.02,\yc+.13);
  \fill[deep] (\start,\yc-.13) rectangle ({\start+2.55},\yc+.13);
}
\fill[warn!21] (2.02,-.05) rectangle ({4.57+\dist},.055);
\fill[warn] ({2.02+\dist},-.05) rectangle (4.57,.055);
\end{scope}}
\node[anchor=west,inner sep=0pt,deep] at (0,-.25){\rule{.27cm}{.21cm}~~Trigger};
\node[anchor=west,inner sep=0pt] at (2.04,-.25){\textcolor{warn!35}{\rule{.27cm}{.21cm}}~~One trigger};
\node[anchor=west,inner sep=0pt] at (4.6,-.25){\textcolor{warn}{\rule{.27cm}{.21cm}}~~Two triggers};
\end{tikzpicture}
\caption{Each strip has the same probability of a trigger. Aligning them increases the chance of two triggers and shortens their union. In~\eqref{eq:switch} the union is the error event. Horizontal length represents probability, schematically.}
\label{fig:events}
\end{figure}
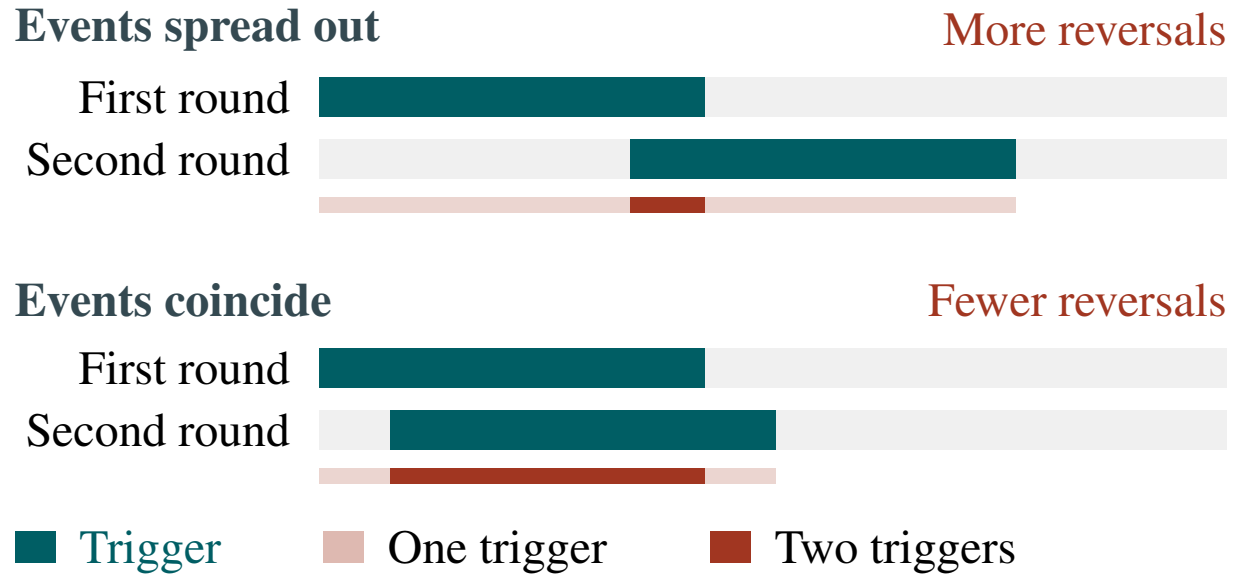

Suppose the sum of the $K$ score differences in a round is $a-cI$, where $I$ indicates an adverse event and $c>0$. Write $q$ for its probability in either round and $\theta$ for the probability it occurs in both. If $q<a/c<1/2$, then $\mu=(a-cq)/K>0$, but a single event overturns the decision. Consequently
\begin{align}
 D_A&=\{a-c(I_1+I_2)/2\}/K,\nn\\
 p_A&=2q-\theta,\qquad
 \sigma_A^2=\frac{c^2}{2K^2}(q+\theta-2q^2).
 \label{eq:switch}
\end{align}
At fixed $q$, increasing $\theta$ by $\epsilon$ removes $2\epsilon$ of probability from the one-trigger outcome and puts $\epsilon$ on each extreme. This increases variance and reduces reversal risk (Figure~\ref{fig:events}). The cutoff matters. If $1/2<a/c<1$, only a double event overturns the decision and $p_A=\theta$. At $a/c=1/2$, one trigger gives a tie. Breaking ties by a fair coin gives error $\theta+(q-\theta)=q$ regardless of overlap.

\begin{proof}[Proof of Theorem~\ref{thm:reverse}]
For sufficiency, assume~\eqref{eq:cap}. Give three participants marks $+1,+1,-1$ and everyone else zero. Trigger the event if the two positive marks share a fold without the negative mark. Appendix~\ref{app:finite} gives two learners that minimize penalized squared error among three candidates each. Their accuracy difference on $T$ equals the sum of marks in $T$ minus three times the indicator that $T$ triggers. The marks sum to one and at most one fold can trigger per round, so $a=1,c=3$.

Write $(b)_j=b(b-1)\cdots(b-j+1)$. Then
\begin{align*}
 q&=\frac{(s-1)(n-s)}{(n-1)(n-2)}<\frac13,\\
 \theta&=\frac{\sum_{ij}(x_{ij})_2(n-2s+x_{ij})}{(n)_3}.
\end{align*}
The strict bound on $q$ uses~\eqref{eq:cap} for $K=2$ (Appendix~\ref{app:finite}). A double trigger places the two positives in one cell and the negative outside both its row and column.

The centered second difference of the summand at $x\ge1$ is $2(n-2s)+6x-2>0$. Every row therefore minimizes its contribution when split as evenly as possible and maximizes it by filling cells to $u$ before using a further cell. Cyclic shifts attain both extremes. The two row types differ under~\eqref{eq:cap} (Appendix~\ref{app:finite}). By~\eqref{eq:switch} the two optimizations run in opposite directions.

For necessity, suppose~\eqref{eq:cap} fails. Then either the entries are binary or each row falls short of $Ku$ by at most one. In either case all rows have the same multiset of entries. For \emph{any} score table, the expected product of two fold scores depends only on their intersection size, by uniform relabeling. All schedules then have equal variance. Some variance minimizer minimizes risk, giving $\Delta_-=0$.
\end{proof}

\subsection{What happens at five and ten folds?}

A single training observation can change the sign of a fitted slope. To see how this affects model selection, distinguish one participant and mark $2(K-1)$ others. In each round, a trigger occurs if the distinguished participant shares a fold with none of the marked participants. Appendix~\ref{app:ridge} gives two one-dimensional ridge classifiers for which this event reverses the first classifier's predictions on that fold. Each person supplies one observation. Neither predictions nor rankings tie. Generative AI helped design the synthetic tasks. Appendix~\ref{app:finite} gives deterministic formulas for the data and training rules.

\paragraph{Reading Figure~\ref{fig:opening}.}
Without a trigger, the first classifier makes eight more correct predictions per round. A trigger costs 30 correct predictions. The difference over 300 predictions in two rounds is therefore $16$, $-14$ or $-44$. A trigger in a given round has probability
\[
  q=\binom{120}{8}\big/\binom{149}{8}\simeq0.1688.
\]
With equal overlaps, a second trigger given the first has probability $\binom{96}{8}/\binom{120}{8}$ because the eight marks must avoid both folds of 30 sharing six people. With rows of type $(29,1,0,0,0)$, the distinguished person lands in a cell of size 29 with probability $29/30$. In that case the marks need to avoid just one more position for the event to recur.

\begin{table}[t]
\caption{Reversal probabilities (\%) for two synthetic ridge tasks. The variance minimum gives the highest risk under both overlap caps. Independent rounds allow repeats. The last two columns minimize risk over distinct folds and under the stricter half-fold cap.}
\label{tab:finite}
\centering\small
\begin{tabular}{@{}rrrrrr@{}}
\toprule
& & At min. & Independent & \multicolumn{2}{c}{Min.\ risk}\\
\cmidrule(l){5-6}
$K$ & $n$ & variance & rounds & Distinct & Half cap\\
\midrule
5  & 150 & 31.103 & 30.916 & 18.477 & 28.165\\
10 & 600 & 27.880 & 27.805 & 15.746 & 24.783\\
\bottomrule
\end{tabular}
\end{table}

In Figure~\ref{fig:opening}, equal overlaps reduce the standard deviation from $7.28$ to $5.26$ percentage points. The probability of losing by 44 correct predictions falls from $15.29\%$ to $2.66\%$, but the probability of losing by 14 rises from $3.19\%$ to $28.44\%$. The extra narrow losses outweigh the severe losses avoided.

\paragraph{Which comparison matters?}
The gaps exceeding 12 percentage points in Table~\ref{tab:finite} compare the two optima. The usual practice of drawing the rounds independently gives risk $2q-q^2$, just $0.186$ and $0.075$ points below the maximum. Independent rounds tend to spread the overlap, making a second trigger less likely given the first. The lowest risks require nearly repeating folds. Capping overlap at half a fold leaves gaps of $2.94$ and $3.10$ points. Each row compares schedules on one task. The data and training sizes differ across rows.

\paragraph{Allowing a little more variance.}
Could the lab avoid the cost by accepting $5\%$ more variance? Here $c=1$ in~\eqref{eq:switch}, so $p_A+2K^2\sigma_A^2$ is constant across schedules. Among fixed distinct-fold schedules within this allowance, excess risk is at least $11.93$ points at five folds and $11.49$ at ten. Appendix~\ref{app:ridge} gives the calculation and shows why, at fixed $K\ge3$, the conflict can persist as the number of people per fold grows.

\section{A Bound Uniform in Fold Size}\label{sec:upper}

If the estimated lead were normal, lower variance would always mean fewer reversals. Substituting the exact means and variances from Figure~\ref{fig:opening} into a normal distribution predicts reversal probabilities of $35.50\%$ and $39.40\%$, respectively. The actual probabilities, $31.10\%$ and $18.48\%$, have the opposite ordering. Both schedules give the same three possible scores but put very different masses near zero.

We need an error bound at the decision threshold that remains valid as more participants contribute jointly to each score. The next theorem captures the improvement when the threshold lies far from the mean. At $x=0$, the strict inequality counts reversals, while the weak inequality also counts ties.

\begin{samepage}
\begin{theorem}[One schedule and one threshold]\label{thm:normal}
Fix $R\ge1$. Let $A$ be any complete schedule with $K,s\ge2$, possibly with repeated folds. If $\sigma_A>0$, then for $x\in\R$ and $\diamond\in\{<,\le\}$,
\begin{align}
 &\left|\Prob(D_A\diamond x)
   -\Phi\left(\frac{x-\mu}{\sigma_A}\right)\right| \nn\\
 &\hspace{8mm}\le
 \frac{C_R}{1+RK(\sigma_A+|x-\mu|)/B}.
 \label{eq:cdf}
\end{align}
Here $\Phi$ is the standard normal distribution function and $C_R$ depends only on the number of rounds.
\end{theorem}
\end{samepage}

\begin{corollary}[Price on one table]\label{cor:price}
For any nonempty family of deterministic complete schedules, let $t=\sigma_v/B$. Then
\begin{equation}\label{eq:price}
 0\le\Delta_-\le\Delta_+\le
 \frac{C'_R}{1+K(\rho+t)} .
\end{equation}
If $t=0$, both gaps vanish.
\end{corollary}
\begin{proof}
If $\sigma_v=0$, every variance minimizer gives $D_A=\mu>0$ surely. Otherwise apply Theorem~\ref{thm:normal} at zero to a variance minimizer and a risk minimizer. Since $\Phi(-\mu/\sigma)$ increases with $\sigma$, the normal approximation favors the variance minimizer or gives a tie. Thus the excess risk is at most the sum of the two approximation errors. Both obey~\eqref{eq:cdf} with $\sigma_v$ in place of $\sigma_A$.
\end{proof}

Changing one of the $RK$ summands within its range moves the average by at most $B/(RK)$. A repeated test set contributes once per occurrence. When the lead or the smallest standard deviation spans many such steps, the risk gap is small. No search penalty enters because both schedules are chosen before assignment.

\paragraph{Which variation matters?}
One classifier may struggle with a particular participant regardless of who else is tested. That participant's fixed contribution cancels when we compare complete schedules. The bounds in this section therefore hold with $B$ replaced by
\[
 B_{\rm int}=\min_{\sum_i c_i=0}
 \operatorname{range}_{|T|=s}\Big(g(T)-\sum_{i\in T}c_i\Big).
\]
Every adjusted table gives exactly the same $D_A$ for every assignment because the corrections sum to zero in each round. Thus we can apply the bounds to a minimizing table, rescaling both $\rho$ and $t$. If $B_{\rm int}=0$, then $D_A=\mu$ surely. Section~\ref{sec:discussion} relates this range to training stability.

\paragraph{Why the proof is uniform in fold size.}
To prove Theorem~\ref{thm:normal}, we remove individual effects by least squares. Let $\beta$ be the residual variance of one normalized fold score $(g-\mu)/B$. For $W=RK(D_A-\mu)/B$ and large enough $K$, Appendix~\ref{app:projection} shows that
\[
 c_R K\beta\le \Var W\le C_R K\beta.
\]
The lower bound is crucial. Even disjoint folds draw from the same pool, but after projection the negative covariances of a given fold sum to only $O_R(\beta/K)$ in magnitude.

We group positions into layers of size proportional to $K$, with at most one position per fold in each layer. Given the participants in the layers, their orders are independent uniform permutations. As we reveal these orders, a fixed error per layer would accumulate with $s$. We instead charge each increment according to its conditional variance, so a layer that reveals little about the score contributes little error.

\paragraph{Why nine groups of swaps?}
The normal approximation comes from expanding the characteristic function $\E e^{izW}$. Swapping participants within layers makes its phase fluctuate, which helps cancel the error. The complication is that a swap may also change the term multiplying the exponential in the Taylor expansion.

Given the layer sets and the order of revelation, each term of the third-order correction depends on at most seven folds (Appendix~\ref{app:terminal}). Differentiating the exponential introduces at most one more fold per term. We group the swaps so each fold meets at most one of nine groups. For each term this leaves a group free to vary the phase without changing its multiplier. Controlling the derivative this way lets the error decrease with distance from the mean (Appendices~\ref{app:layers}--\ref{app:fourier}).

\paragraph{What can be computed at small $K$?}
The constants in~\eqref{eq:price} depend on $R$ and may be large. For the full family of distinct folds, averaging over complete rounds and applying Cantelli's inequality gives
\begin{equation}\label{eq:finite}
 \Delta_+\le\frac{1}{1+4R(K-1)\rho^2}.
\end{equation}
For any complete schedule, a permutation inequality of \citet[Proposition~21]{barthe} gives $p_A\le e^{-K\rho^2}$ (Appendix~\ref{app:finitebound}). At $\rho\simeq0.01545$ in Figure~\ref{fig:opening}, both upper bounds exceed $0.99$. This is why we used exact counts there. If $\sigma_A^2$ is known, Cantelli's bound $\sigma_A^2/(\sigma_A^2+\mu^2)$ on failing to win can be much sharper.

\section{When Does the Cost Disappear?}\label{sec:boundary}

How large a lead suffices across \emph{all} bounded real score tables? For the full family with distinct folds, define
\[
 U_\pm(K,s,R,\rho_0)=
 \sup_{g:\,B>0,\,\mu/B\ge\rho_0}\Delta_\pm(g).
\]
We optimize both objectives on the same table before taking the worst case. The two signs allow different choices among variance minimizers. If $U_-$ stays large, even the best way of breaking variance ties cannot guarantee a small cost.

\begin{samepage}
\begin{theorem}[Uniform boundary]\label{thm:boundary}
Fix an integer $R\ge2$. Let $K\to\infty$, with any sequence $s=s_K\ge3$ and $0<\rho_0=\rho_0(K)<1$. For either sign,
\begin{equation}\label{eq:iff}
 U_\pm\longrightarrow0
 \quad\Longleftrightarrow\quad K\rho_0\longrightarrow\infty.
\end{equation}
For each fixed $C>0$, uniformly in $s\ge3$ and $0<\rho_0\le C/\sqrt K$,
\begin{equation}\label{eq:rates}
 U_-\asymp_{C,R}U_+\asymp_{C,R}
              \frac{1}{1+K\rho_0}.
\end{equation}
The constants bounding the ratios above and below and the starting value of $K$ depend only on $C,R$.
\end{theorem}
\end{samepage}

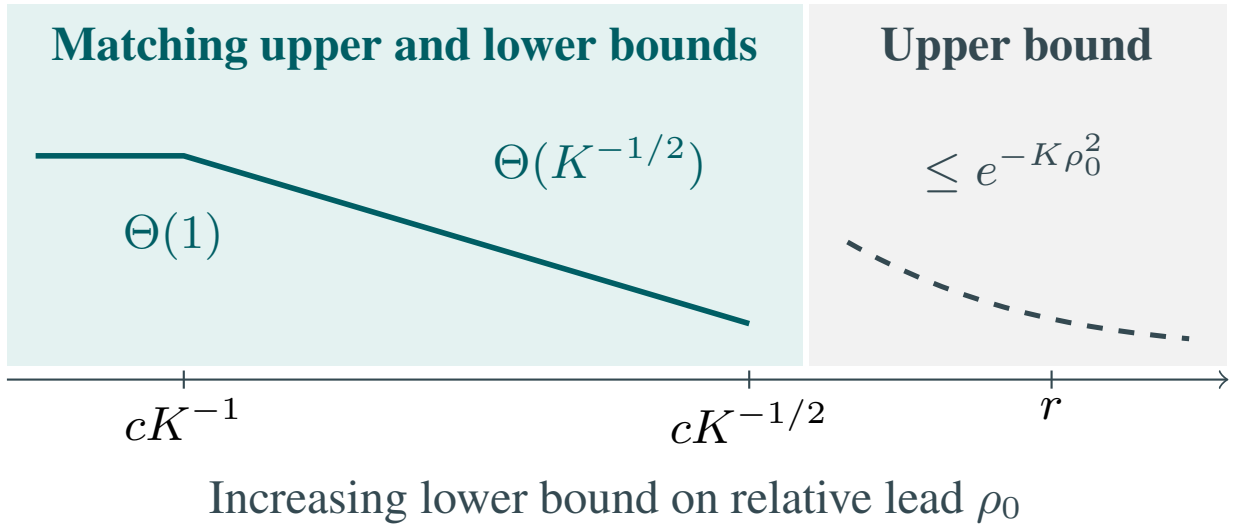
\begin{figure}[t]
\centering
\begin{tikzpicture}[x=1cm,y=1cm,font=\footnotesize]
\fill[mist] (0,.76) rectangle (5.26,3.15);
\fill[black!5] (5.31,.76) rectangle (8.07,3.15);
\node[deep] at (2.63,2.86){\textbf{Matching upper and lower bounds}};
\node[slate] at (6.68,2.86){\textbf{Upper bound}};
\draw[deep,line width=1.05pt] (.19,2.15)--(1.17,2.15)--(4.91,1.04);
\draw[slate,dashed,line width=.95pt] (5.56,1.58) .. controls (6.30,1.16) and (7.03,1.01) .. (7.82,.94);
\node[deep] at (1.10,1.62){$\Theta(1)$};
\node[deep] at (3.92,2.11){$\Theta(K^{-1/2})$};
\node[slate] at (6.67,2.10){$\le e^{-K\rho_0^2}$};
\draw[->,slate] (0,.67)--(8.08,.67);
\foreach \x/\lab in {1.17/cK^{-1},4.91/cK^{-1/2},6.91/r}
 {\draw[slate] (\x,.73)--(\x,.61);
 \node[below,inner sep=2pt] at (\x,.62){$\lab$};}
\node[slate] at (4.03,-.14){Increasing lower bound on relative lead $\rho_0$};
\end{tikzpicture}
\caption{Worst excess reversal risk at fixed $R\ge2$ (schematic). The solid segment represents the order $(1+K\rho_0)^{-1}$ up to $C/\sqrt K$. At a fixed $0<r<1$ the dashed segment gives an upper bound only. The separation between panels indicates a change of guarantee.}
\label{fig:scale}
\end{figure}

A lead of $c/K$ allows a constant penalty, whereas at $c/\sqrt K$ the penalty is of order $K^{-1/2}$ (Figure~\ref{fig:scale}). In between, take $\rho_0=K^{-3/4}$. Both explicit bounds in Section~\ref{sec:upper} approach one, yet the worst excess risk is of order $K^{-1/4}$. We can control the cost of the choice even when those bounds tell us little about either risk.

The necessity in~\eqref{eq:iff} concerns a guarantee across tables. On a particular task even an arbitrarily small lead can suffice, as the case $B_{\rm int}=0$ illustrates. The minimum fold size also matters. For $s=2$, distinct folds meet in zero or one position. Equal exposure fixes the counts of both intersection sizes, so all variances tie and $\Delta_-=0$.

\subsection{Why every variance minimizer can pay}

Corollary~\ref{cor:price} gives the upper bound. A matching lower bound requires a single table on which even the safest variance minimizer pays the claimed price. We bound $p^*$ from above by averaging over admissible random schedules.

\begin{lemma}[One table for all minimizers]\label{lem:witness}
Fix $R\ge2$, $C>0$. For all sufficiently large $K$, every $s\ge3$ and $0<\rho_0\le C/\sqrt K$, there is a table without ranking ties satisfying, with $t=\sigma_v/B$,
\begin{align*}
 \rho\ge\rho_0,\qquad
 \rho\asymp_{C,R} t&\asymp_{C,R} K^{-1}+\rho_0,\\
 \min_{A\in\calV}p_A-p^*&\ge\frac{c_{C,R}}{1+K\rho_0}.
\end{align*}
\end{lemma}

\paragraph{How the table controls variance.}
Two features of a test set play different roles. Whether it is active affects the decision. Its sign controls how overlaps affect variance.

In Appendix~\ref{app:witness}, active sets contain an odd number of red participants and no green ones. Give opposite signs to matched active sets differing in one person, and zero to inactive sets. Matched signs cancel when both sets appear. With high probability over the signs, every variance minimizer therefore has overlap rows $(s-1,1,0,\ldots,0)$ between each pair of rounds. These very rows minimized \emph{risk} in Figure~\ref{fig:opening}.

\paragraph{How the table controls the winner.}
The sign sum has the parity of the active count. With an even number of reds, a round has an even active count if no red meets a green and an odd count if just one red meets one green. Large overlaps make these meetings recur. We can thus favor even totals over independent rounds conditioned on distinct folds.

Shift the scores so that a reversal starts at an even integer. An odd sum must go one step farther. Averaging over the signs adds a tail term of order $1/\sqrt m$ for even sums, with error $O(1/m)$, where $m$ is the expected active count. Taking $m$ of order $(1+K\rho_0)^2$ gives the claimed rate.

\paragraph{Why one table works.}
We must fix the signs before assigning participants. For triples, direct concentration loses too much to cover all schedules. Instead we flip both signs in a matched pair. Their effects nearly cancel when probabilities two lattice points apart are close. Appendix~\ref{app:three} proves this smoothness by exchanging two participants.

\begin{proof}[Proof of Theorem~\ref{thm:boundary}]
Lemma~\ref{lem:witness} bounds $U_-$ from below and Corollary~\ref{cor:price} bounds $U_+$ from above, giving~\eqref{eq:rates}. The upper bound vanishes if $K\rho_0\to\infty$. Otherwise $K\rho_0$ stays bounded on a subsequence where the lower bound is positive.
\end{proof}

\paragraph{How close to the minimum?}
In~\eqref{eq:deltas}, replace $\calV$ by all schedules with $\sigma_A^2\le(1+\eta)\sigma_v^2$, keeping $p^*$ unrestricted. Both conclusions of Theorem~\ref{thm:boundary} still hold if
\[
 0\le\eta\le\frac{R-1}{16s^2(K-1)}.
\]
Why this scale? On the table in Lemma~\ref{lem:witness}, each departure from the minimizing row type costs variance. Within the stated allowance some pair of rounds must still have at least half its rows of that type. This suffices for the parity argument. In the upper bound the normal comparison incurs only an additional $O(\eta)$ error (Appendix~\ref{app:choice}).

The displayed tolerance need not be sharp. On that table, any fixed $\eta>0$ eventually admits every schedule (Appendix~\ref{app:force}).

The ridge construction is more robust. Over distinct folds, even $\eta=5\%$ leaves at least $1.15$ percentage points of excess risk in the limit for any sequence $s\ge3$ as $K$ grows. For $s=3$ the minimum tends to $14/1215$, about $1.15$ points. For $s\to\infty$ it tends to $0.95(e^{-2}-e^{-4})$, about $11.12$ points. Here $\rho$ is of order $1/K$ (Appendix~\ref{app:ridge}).

\subsection{Frequency and cost of a wrong choice}

Choosing the exhaustive loser costs $\mu$, regardless of its observed winning margin $-D_A$. In units of $B$, charging zero for ties gives excess expected loss $\rho\Delta_\pm$.

In Figure~\ref{fig:opening} a defeat by $4.67$ or $14.67$ points costs the same $1.96$ points in exhaustive accuracy. The $12.63$ extra points of risk thus cost $0.247$ accuracy points in expectation ($0.609$ versus $0.362$).

\begin{corollary}[Score sacrificed]\label{cor:loss}
In the range of~\eqref{eq:rates},
\[
 \sup_{g:\,B>0,\,\rho\ge\rho_0}\rho\Delta_\pm
             \asymp_{C,R} K^{-1}.
\]
\end{corollary}
\begin{proof}
Multiply~\eqref{eq:price} by $\rho$. For the lower bound multiply the lead and penalty on the same table in Lemma~\ref{lem:witness}.
\end{proof}

Thus at a lead of order $1/K$, frequent reversals can change who wins a benchmark even as the expected score at stake vanishes.

\subsection{Beyond close comparisons}

For two rounds we can quantify much smaller risks.

\paragraph{A moving threshold.}
For the full family, $\sigma_v^2/B^2\le1/[8(K-1)]$ (Appendix~\ref{app:finitebound}). A normal approximation would suggest an exponent at least $4(K-1)\rho_0^2$. Variance alone cannot justify it. For $s\ge3$ and $1\le w_0=K\rho_0^2\le C_0K^{1/11}$, Theorem~\ref{thm:moderate} (Appendix~\ref{app:window}) gives
\[
 U_-\asymp_{C_0}U_+\asymp_{C_0}K^{-1/2}e^{-4w_0}.
\]
Comparing the two tails on the same random sets cancels a common skewness correction and preserves the $K^{-1/2}$ factor. The upper endpoint comes from our error estimates.

\paragraph{A fixed threshold.}
For $s=6K$ and fixed $\rho_0=r\in(0,1)$, Theorem~\ref{thm:rate} (Appendix~\ref{app:rate}) gives
\[
 -K^{-1}\log U_-\to 2I(r),\quad
 I(r)=\min_{0<q\le1-r}\KL(q+r\|q),
\]
where $\KL$ is binary relative entropy. The result holds both for distinct folds and with a half-fold cap. The choice among tied minimizers matters. Rearranging overlaps can preserve variance while changing the reversal exponent, so the limit can fail for $U_+$ in the full family (Appendix~\ref{app:short}).

\section{Comparisons at Matched Budgets}\label{sec:data}

We compare a synthetic task with two activity datasets. The supplement gives all 84 or 1,330 triple scores for each comparison and code for verification without refitting.

\begin{table}[t]
\caption{Pair balance versus independent rounds conditioned on distinct triples. Variance is in squared percentage points. Reversals and ties are percentages. The first classifier wins exhaustively. NN denotes nearest neighbors and LR denotes logistic regression.}
\label{tab:har}
\centering\small
\begin{tabular}{@{}lrrr@{}}
\toprule
Design & Variance & Reversal & Tie\\
\midrule
\multicolumn{4}{@{}l}{\emph{9 people, 12 fits, synthetic 1-NN (columns 1 vs.\ 2)}}\\
Random   & $1.46721$ & $1.0934$ & $0$\\
Balanced & $1.36054$ & $14.2857$ & $0$\\
\midrule
\multicolumn{4}{@{}l}{\emph{9 people, 12 fits, 5-NN vs.\ 1-NN (original)}}\\
Random   & $0.14284$ & $0.0351$ & $0.0103$\\
Balanced & $0.04525$ & $0$ & $0$\\
\midrule
\multicolumn{4}{@{}l}{\emph{9 people, 12 fits, LR vs.\ 5-NN (post hoc)}}\\
Random   & $0.90771$ & $7.8358$ & $0.2605$\\
Balanced & $0.32423$ & $0.9524$ & $0$\\
\midrule
\multicolumn{4}{@{}l}{\emph{21 people, 70 fits, LR vs.\ 5-NN (original)}}\\
Random   & $0.0289^{*}$ & $0$ & $0$\\
Balanced & $0.00445$ & $0$ & $0$\\
\bottomrule
\end{tabular}

\smallskip
\parbox{\columnwidth}{\footnotesize
$^{*}$From 50,000 accepted schedules. The zeros follow from an integer bound (Appendix~\ref{app:data}).}
\end{table}

With \emph{pair balance} each pair is tested together once. The rounds form a Kirkman triple system \citep{kirkman}. We average over balanced schedules at nine people and relabel one at 21.

\paragraph{The same design can help or hurt.}
At nine people, pair balance minimizes variance in every comparison in Table~\ref{tab:har}. On the synthetic task it raises reversal risk by $13.19$ percentage points. For a fixed schedule with distinct triples, avoiding all reversals requires at least $5.40\%$ more variance. With a $5\%$ allowance the lowest risk is $1/84$ (Appendix~\ref{app:nine}).

On the phone subset of Heterogeneity Activity Recognition \citep{hhar}, the original NN comparison rarely reverses. We chose LR versus 5-NN after inspecting the results. Balance cuts risk by $6.88$ points and the mean deficit on reversal from $0.442$ to $0.274$ accuracy points. Across all 474 schedule classes, balance minimizes both criteria for all six pairs of four classifiers, allowing ties.

\paragraph{When the winner cannot change.}
On the training partition of Human Activity Recognition Using Smartphones \citep{har}, LR leads 5-NN by $3.1695$ points. Pair balance reduces variance by $84.6\%$. Yet every ten-round schedule with distinct triples already selects LR.

Removing individual effects cuts the range of correct-count differences from $63$ to $29.5$ (Appendix~\ref{app:overlap}). The bound on $\Delta_+$ in~\eqref{eq:finite} improves from $13.56\%$ to $3.32\%$.

Cantelli's inequality and Appendix~\ref{app:random} bound the probability of failing to win by $0.288\%$ for random and $0.0443\%$ for balanced schedules. An integer certificate using all 1,330 triples proves a lead of at least 116 correct predictions for every admissible ten-round schedule. The same archive yields exact minimum budgets. Three rounds (21 fits) rule out reversals and four (28 fits) guarantee a strict win (Appendix~\ref{app:budgets}). These guarantees require the archive.

\paragraph{How much is at stake?}
Two suboptimal nine-person schedules selected after inspection illustrate a conflict in a four-way choice. Moving to the schedule with lower variance for every model pair raises the probability of missing the best classifier by at least $0.9766$ percentage points under any tie rule. The additional expected loss is only $0.0204$ to $0.0253$ accuracy points (Appendix~\ref{app:four}). Neither dataset exhibits the global reversal of objectives in Theorem~\ref{thm:reverse}.

\section{Related Work}\label{sec:related}

\paragraph{What counts as a correct choice?}
The $5\times2$ test compares classifiers over five rounds of two folds \citep{dietterich}. Generalization inference accounts for sampling variability \citep{nadeau,bates,bayle}. We condition on the data as in \citet{vanwinckelen}. \citet{ritz} study agreement across independent random splits. With no ties, two runs agree with probability $p^2+(1-p)^2$, identical for $p$ and $1-p$. We measure agreement with the exhaustive winner.

\paragraph{Why minimize variance?}
\citet{xue} use a one-sided bound to motivate a high signal-to-noise ratio for reproducible comparisons. At fixed positive lead this criterion and the normal approximation of \citet[Eq.~(22)]{arlot} favor minimum variance. \citet{li} study Bayesian inference under controlled overlap. We ask how much minimizing variance can increase the exact reversal probability.

\paragraph{What do overlaps tell us?}
Classical overlap calculations determine variance from the frequencies of intersection sizes \citep{fuchs,fuchs16,oconnell}. Reversal risk can depend on how the intersections fit together. Appendix~\ref{app:short} moves one participant per fold along either one long cycle or many short cycles. The two schedules have identical overlap counts and different exponential rates of reversal.

\paragraph{Normal approximation.}
Classical permutation bounds treat sums of array entries \citep{bolthausen}. For incomplete $U$-statistics on independent observations, disjoint sets read independent data \citep{miglioli}. Here disjoint folds draw from the same finite pool. Fixing one participant's position leaves the conditional mean at $\mu$, so the first-order term required by \citet[Theorem~2.2]{dodos} vanishes. Refined approximations for array sums and double-indexed permutation statistics \citep{liuarray,liudouble} address related tail questions. Theorem~\ref{thm:normal} allows the number of positions per score to grow. Theorem~\ref{thm:moderate} controls differences of tails.

\section{Implications for Evaluation}\label{sec:discussion}

A lab reporting an accuracy difference can reasonably minimize squared error. A lab naming a winner also needs to ask how often the difference crosses zero and what that mistake costs. In Figure~\ref{fig:opening} the same ten fits lead to opposite choices under these objectives.

\paragraph{What can an archive tell us?}
To audit a cheaper protocol, a benchmark maintainer can replay it on archived comparisons with known exhaustive winners. Recording reversals, ties and the score lost reveals the cost for those pairs. New learners require separate evidence.

\paragraph{Can a partial evaluation settle the ranking?}
Suppose $b\ge B_{\rm int}$ is known. All complete-round differences and $\mu$ lie in one interval of width at most $b$. One round with $|D_{\rm obs}|>b$ certifies the same strict winner for every complete schedule at that training size. The bound must cover unseen folds as well. A small range among the folds already scored cannot justify stopping. On the 21-person task even the sharp $b=29.5$ cannot certify a win. Every round mean lies in $[-89/28,737/28]$ in count units (Appendix~\ref{app:overlap}).

One source of $b$ is algorithmic stability. Suppose a fold score is an average of individual differences and replacing one training participant changes any held-out person's difference by at most $\gamma$. For a given person, two training complements differ by at most $s-1$ replacements. Centering each person's scores at their midrange gives $B_{\rm int}\le(s-1)\gamma$ (Appendix~\ref{app:finitebound}). This requires stability of the evaluated score. For classifiers, stability of a continuous prediction alone need not control the zero--one loss \citep{bousquet}. A small slope change can flip a prediction near zero. A bound on the fraction of predictions near the decision boundary could make such a stability estimate useful.

\paragraph{What does another round buy?}
At fixed $n,K$, adding rounds preserves training size. With distinct folds, $M=\binom{n-1}{s-1}$ rounds exhaust the test sets. For $R<M$, Appendix~\ref{app:finitebound} sharpens~\eqref{eq:finite} by multiplying $4R(K-1)\rho^2$ by $(M-1)/(M-R)$. This does not imply monotonicity of the risk. Theorem~\ref{thm:boundary} fixes $R$ and increases $K$, changing the budget and training fraction. Its constants may depend on $R$, so it cannot tell the lab how many repetitions to buy.

\paragraph{How should ties count?}
A fixed charge $0\le\lambda\le1$ for a tie gives risk $(1-\lambda)\Prob(D_A<0)+\lambda\Prob(D_A\le0)$. Corollary~\ref{cor:price} and Theorem~\ref{thm:boundary} still hold with this risk throughout. Both bounds in Theorem~\ref{thm:normal} have the same normal term, and Lemma~\ref{lem:witness} has no ties.

For LR versus 5-NN at nine people, a fair coin raises the random design's error to $7.9661\%$ and leaves balanced error at $0.9524\%$. In the synthetic example a half-point tolerance makes every balanced reversal inconclusive. The random design still loses by more than half a point in $0.5961\%$ of cases. Reporting the rate of inconclusive comparisons keeps abstentions distinct from correct choices.

\paragraph{From a benchmark to a population.}
Even perfect agreement with the exhaustive winner leaves uncertainty about a new population. Suppose a separate sampling model gives a standard error proportional to $n^{-1/2}$. For a lead proportional to $1/K$, the ratio of the lead to that error scales as $\sqrt{s/K}$. It vanishes at fixed fold size but grows if $s/K\to\infty$. Our bounds concern random assignment on fixed data. Stratification, unequal folds and decisions based on interim scores require separate analysis.

The lesson for the lab with ten fits is to ask which errors its design prevents. In Figure~\ref{fig:opening}, equal overlaps prevent many large errors in the estimated lead at the cost of more narrow defeats. A comparison intended to select a winner should report both how often the lead changes sign and how much score is at stake.

\clearpage
\section*{Impact Statement}
A benchmark can influence which model receives further testing or deployment resources. The frequency of a ranking change and the performance at stake can lead to different decisions. Reporting both, together with the randomization and the treatment of ties, can help readers judge the consequences of a close comparison. Our fixed-data results do not establish superiority on a new population. The activity analyses compare learning procedures and support no decisions about individual participants.

\section*{AI Disclosure Statement}
We set the research direction, selected the results and checked the main proofs by hand. We used generative AI to help formulate questions and conjectures, develop proofs and counterexamples, design experiments and synthetic tasks, and review related work. It also assisted with analysis and verification code, interpretation, figures, tables and substantial portions of the writing. We checked finite claims by exact enumeration and comparison with archived counts. We take full responsibility for the paper and supplementary materials.

\bibliography{references}
\bibliographystyle{icml2027}
\clearpage
\appendix
\onecolumn
\numberwithin{equation}{section}
\section{Two Exact Classification Constructions}\label{app:finite}

The proofs follow two routes. This appendix gives actual training problems and optimizes both objectives at finite $K,s$. Appendices~\ref{app:projection}--\ref{app:fourier} prove the uniform upper bound for a general table. Sections~\ref{app:parity}--\ref{app:choice} construct a table for the matching lower bound. The two tail refinements that follow are independent of the proof of Theorem~\ref{thm:boundary}. We finish with the smaller nearest-neighbor example and the activity data. Constants denoted by $C,c$ may change between displays. A subscript records permitted dependence. We use $(b)_j$ for a falling factorial with $(b)_0=1$ and take infeasible binomial coefficients to be zero.

\subsection{A pair of learning rules independent of all design parameters}

Read the first $n$ entries of the sequence $(x_i,y_i)$ cycling through $(1,1),(1,-1),(-1,1),(-1,-1)$. The label is $z_i=x_i y_i$. A third feature is $m_i$, with sequence $1,1,-1,0,0,\ldots$. Put $\epsilon_0=1$ and $\epsilon_t=-1$ for $t\ne0$. The two score families are
\[
 h^A_t(x,y,m)=xy[1+\epsilon_t(4-tm)],\quad t\in\{-1,0,2\},
 \qquad
 h^B_t(x,y,m)=xy[1-\epsilon_t(4-tm)],\quad t\in\{-1,0,1\}.
\]
Each learner minimizes $\sum_{i\notin T}(z_i-h_t(x_i,y_i,m_i))^2+4t^2$ and predicts by sign. The training loss is a sum. If $b,j$ are the sum and sum of squares of the training marks, the objective relative to $t=0$ is $(j+4)t^2-8bt$ in both families. The six possibilities below follow by substitution. The entries $u_+,u_-$ count test marks of either sign.
\[
\begin{array}{ccrrr}
\toprule
(u_+,u_-)&(b,j)&t_A&t_B&g(T)\\\midrule
(0,0)&(1,3)&0&1&0\\
(1,0)&(0,2)&0&0&1\\
(2,0)&(-1,1)&-1&-1&-1\\
(0,1)&(2,2)&2&1&-1\\
(1,1)&(1,1)&0&1&0\\
(2,1)&(0,0)&0&0&1\\\bottomrule
\end{array}
\]
Each training minimum is unique and $4-tm\ge2$. The two learners classify every observation correctly exactly when $t_A=0$ and $t_B\ne0$, respectively. The construction exploits the difference between squared loss on scores and accuracy of their signs. It gives
$g(T)=\sum_{i\in T}m_i-3\ind_{\{1,2\in T,\,3\notin T\}}$.
In the sufficiency branch of Theorem~\ref{thm:reverse}, $K=2$ requires $s\ge4$, so $q=s/[2(2s-1)]\le2/7$. At the excluded point $K=s=2$ the same counting formula gives $q=1/3$. For $K\ge3$, $q<(K-1)/K^2$ since $n(n-K)<(n-1)(n-2)$. Thus under~\eqref{eq:cap}, $\mu=(1-3q)/K>0$ and the only possible outcomes are $1/K,-1/(2K),-2/K$. The learner has no access to the other folds.

\paragraph{Equality cases in Theorem~\ref{thm:reverse}.}
For $f(x)=(x)_2(n-2s+x)$ the centered second difference at $x\ge1$ is $2(n-2s)+6x-2>0$. Exchanging one unit between entries differing by at least two strictly decreases the sum if it goes to the smaller entry. Conversely, if two entries are strictly between 0 and $u$, moving a unit to the larger increases it. Let $b$ be the row with entries $\lfloor s/K\rfloor,\lceil s/K\rceil$ summing to $s$, and $h_u$ the row with $\lfloor s/u\rfloor$ copies of $u$, one nonzero remainder if needed, and zeros. The extreme tables are precisely the legal tables with each row a permutation of $b$ or each row a permutation of $h_u$, respectively. A cyclic realization always exists. If $u\ge2$ and $h_u$ has a zero, it cannot be balanced. With no zero, at most one entry is below $u$, so balance requires $Ku-s\le1$. For $u=1$ the multiset is forced. This proves the claimed necessity as well as sufficiency. When all variances tie, equality of all risks does not follow from the variance argument.

\subsection{Ridge classifiers and the two finite evaluations}\label{app:ridge}

Let $K,s\ge3$, $N=n-s$, and distinguish a participant $o$. Mark $m=2(K-1)$ others, denoting their set by $M$. Select another $d=\lceil s/4\rceil$ people in $E$, disjoint from $M\cup\{o\}$. Choose labels $y_i\in\{-1,1\}$, for instance alternating. Generate two scalar features
\[
 x_i^A=y_i\left[\frac{m-1/2}{N}+\ind_{\{i=o\}}-\ind_{\{i\in M\}}\right],
 \qquad
 x_i^B=y_i
 \begin{cases}
 -1/n,&i\in E\cup M,\\
 1,&\text{otherwise}.
 \end{cases}
\]
This specifies the synthetic joint data once, before randomization. Predictions use only the appropriate feature. Each learner minimizes the sum of training squared residuals plus the square of its slope, without an intercept. The slope has the sign of $\sum_{i\notin T}x_i y_i$. For $A$ this sum is $-1/2+\ind_{\{o\notin T\}}+|T\cap M|$. It is negative exactly on a trigger $I(T)=\ind_{\{o\in T,\,T\cap M=\emptyset\}}$. For $B$ it is positive because $N-m-d=(K-1)(s-2)-d\ge1$ and the negative terms sum to more than $-1$.

With positive slope, $A$ errs on $M$ and $B$ on $M\cup E$. On a trigger, $A$ errs on the whole fold. This gives
\[
 g(T)=|T\cap E|/s-I(T),\qquad
 \beta_0=d/s,\qquad B=1+\beta_0,\qquad
 D_A=\frac{\beta_0-(I_1+I_2)/2}{K}.
\]
The endpoints use a trigger disjoint from $E$ and a fold containing $E$ without $o$. Since $1/4\le\beta_0\le2/5$, one trigger suffices for strict reversal. To check the sign of the mean, apply concavity of $\log(1-m/x)$ to the denominators $n-1,\ldots,n-s+1$ in the product for $q$. Using $\log(1-y)\le-2y/(2-y)$ gives
\[
 q=\binom Nm\big/\binom{n-1}m\le
 (1-8/(5s))^{s-1}\le \exp\{-8(s-1)/(5s-4)\}\le e^{-16/11}<6/25.
\]
Thus $\mu=(\beta_0-q)/K>0$. For $J=I_1+I_2$ the probabilities of $0,1,2$ are $1-2q+\theta,2(q-\theta),\theta$.

\paragraph{Computing the optima without enumerating assignments.}
Given that $o$ occupies cell $(i,j)$, the first trigger puts all $m$ marks into the $N$ positions outside row $i$. The second trigger excludes a further $s-x_{ij}$ positions. Put
\[
 H(x)=\binom{n-2s+x}{m}\big/\binom Nm,\quad
 T(z)=s^{-1}\sum_j z_jH(z_j),\quad
 \theta(X)=\frac q{Ks}\sum_{ij}x_{ij}H(x_{ij}).
\]
The second difference of $xH(x)$ at $x\ge1$, multiplied by $\binom Nm$, is
$(x+1)\binom{n-2s+x-1}{m-2}+2\binom{n-2s+x-1}{m-1}>0$
because $m\le n-2s+2$. Hence the same row argument gives
\[
 p_v=q(2-T(b)),\quad p^*=q(2-T(h_u)),\qquad
 \Delta_-=\Delta_+=q\{T(h_u)-T(b)\}.
\]
For Table~\ref{tab:finite}, $s=6K$, all entries of $b$ are 6. The nonzero entries of $h_u$ are $(s-1,1)$ or $(s/2,s/2)$. The following values are rounded only after computing the ratios.
\[
\begin{array}{rrrrrrr}
\toprule
 K & d & q &\rho & p_v & p^*_{\rm distinct}&p^*_{\rm half}\\\midrule
5&8&.168834871&.015447126&.311026055&.184773952&.281646321\\
10&15&.150324542&.007974037&.278801531&.157455987&.247828643\\\bottomrule
\end{array}
\]
Adding a common constant to all fold scores changes the lead but preserves the range. In this example changing $d$ alters the \emph{individual} term $|T\cap E|/s$, which becomes constant only on summing over a round. As long as the endpoint folds exist, the slopes have the signs proved above and $q<d/s<1/2$, changing $d$ changes both $B$ and $\mu$ while preserving the reversal events.

\paragraph{Independent repetition.}
If the two rounds are independent, the trigger events are independent as well. Thus $p_{\rm ind}=2q-q^2$, giving $.309164528$ and $.278051616$ in the two examples. Conditioning on no repeated fold changes any probability by at most the probability of a repetition. By a union bound over cross-round pairs this is at most $K^2/\binom{Ks}{s}$, below $8\cdot10^{-31}$ and $4\cdot10^{-82}$, respectively. This calculation does not cover conditioning on the half-fold cap.

\paragraph{A tolerance on variance.}
For either family and $\eta\ge0$, write $v_*=\sigma_v^2$. For these ridge examples, $p_A+2K^2\sigma_A^2=3q-2q^2$ by~\eqref{eq:switch}. Consequently
\[
  L_\eta:=\min_{A:\,\sigma_A^2\le(1+\eta)v_*}(p_A-p^*)
   \ \ge\ [\Delta_- -2K^2\eta v_*]_+ .
\]
The allowance applies to each deterministic schedule. Substituting $2K^2v_*=q+qT(b)-2q^2$ and $\eta=0.05$ gives lower bounds of $11.9328$ and $11.4996$ percentage points with distinct folds and $2.2456$ and $2.4624$ under the half-fold cap, rounded down. Discreteness can prevent equality.

\paragraph{Increasing the number of participants.}
At fixed $K\ge3$ as $s\to\infty$, $q\to Q_K=(1-1/K)^{2(K-1)}$. If $x/s\to z$ then $H(x)\to(1-(1-z)/(K-1))^{2(K-1)}$. Thus $T(b)\to Q_K$, $T(h_{s-1})\to1$ and the distinct-fold gap tends to $Q_K(1-Q_K)$. With a half-fold cap the limit of $T(h_u)$ becomes $(1-1/(2(K-1)))^{2(K-1)}$.

\paragraph{Exact cost of a variance allowance as $K$ grows.}
For distinct folds and fixed $\eta\ge0$, if $s$ is fixed or tends to infinity, then
\[
 L_\eta\longrightarrow [G_s-\eta V_s]_+,\qquad
 G_s=q_s(1-1/s)(a_s-q_s),\quad V_s=q_s(1-q_s),\quad
 a_s=1-2/s,\quad q_s=a_s^{s-1}.
\]
Use $a_\infty=1$, $q_\infty=Q=e^{-2}$ when $s\to\infty$. To see the lower bound, at fixed $s$ draw the $s-1$ companions of $o$ in the first round, then the $s-x$ new companions in the second. The available unmarked fractions tend to $a_s$, so $q,H(1)\to q_s$ and $H(s-1)\to a_s$. All nonzero entries of $b$ are eventually one. Thus $\Delta_-\to G_s$ and $2K^2v_*\to V_s$. At $s=3$ this gives $K\rho\to1/6$ and $G_3=4/243$. A half-fold cap forces all entries to be binary there.

When both $K,s\to\infty$, the products
\[
 q=\prod_{j=0}^{m-1}\left(1-\frac{s-1}{n-1-j}\right),\qquad
 H(x)=\prod_{j=0}^{m-1}\left(1-\frac{s-x}{n-s-j}\right)
\]
tend to $Q$ and $e^{-2(1-z)}$ if $x/s\to z$, by taking logarithms (the squared fractions sum to $O(1/K)$). The largest entry of $b$ divided by $s$ is at most $1/K+1/s$. Thus $T(b)\to Q$, $T(h_{s-1})\to1$, $G_\infty=V_\infty=Q(1-Q)$ and $K\rho\to(1/4-Q)/(5/4)$. The half-fold cap gives $T(h_u)\to e^{-1}$ and gap $e^{-3}-Q^2$.

For attainability with distinct folds, $\eta=0$ is immediate. Otherwise fix $0<\alpha<\min(1,\eta V_s/G_s)$ using the limiting index. Make a block diagonal intersection matrix. Use cyclic shifts of $(s-1,1,0,\ldots)$ on $\lfloor\alpha K\rfloor$ rows and of an evenly split row on the remaining $k$ rows. Both blocks have at least two rows eventually. Evaluate both with the original $q,H$. In the second block the nonzero entries are eventually one for fixed $s$, or at most $s/k+1$ for growing $s$, so its limit is the balanced one. The excess risk tends to $(1-\alpha)G_s$ and $2K^2(\sigma_A^2-v_*)\to\alpha G_s<\eta V_s$. Approach the endpoint from below.

Uniformly over sequences $s\ge3$, $\liminf L_\eta\ge[4-24\eta]_+/243$, sharp at $s=3$. Indeed $q_s\ge1/9$ since $\log q_s=-2\operatorname{arctanh}(x)/x$ for $x=1/(s-1)$ and the series for $\operatorname{arctanh}(x)/x$ increases in $x$. Also $a_s^{s-2}\le1/3$ by Bernoulli's inequality. Hence $(1-1/s)(a_s-q_s)\ge4/27$ and $1-q_s\le8/9$. Every subsequence has a further subsequence with fixed or diverging $s$, proving the claim.

\section{Fold Projections and Conditioning on the Layers}\label{app:projection}

We prove Theorem~\ref{thm:normal} for a fixed schedule. For the main approximation $R$ is fixed. All estimates with subscript $R$ are uniform in the table, schedule, $K$ and $s$. We may take $K$ larger than any fixed threshold depending on $R$. Indeed, $\tau=RK\sigma_A/B\le RK$ and for bounded $\tau$ the unit variance tail bound at $|x|\ge1$, with the trivial bound elsewhere, gives the required $C_R/(1+\tau(1+|x|))$ on the standardized scale. No lower variance assumption is needed at small $K$.

\subsection{Projection and the overlap operator}\label{app:spectrum}

For a uniform $s$-set $T$, put
\[
 f=(g-\mu)/B,\qquad a_i=\frac{n-1}{n-s}\E[f(T)\mid i\in T],\qquad
 V(T)=\sum_{i\in T}a_i,\qquad h=f-V,\qquad \beta=\E h^2.
\]
Then $\sum_i a_i=0$, $|a_i|\le2$, and $\E[V(T)\mid i\in T]=(n-s)a_i/(n-1)$. Thus $h$ is orthogonal to constants and individual terms, $\beta\le\Var f\le1/4$, and $\Var V=s(n-s)\sum_i a_i^2/[n(n-1)]\le1$. Every full round cancels $V$. Writing $h_S=h(\pi S)$ for each fold slot $S$, we have
\[
 W=\sum_S h_S=RK(D_A-\mu)/B,\qquad \tau^2=\E W^2,\qquad X=K\beta .
\]

Let $P_q$ average a function over sets meeting its argument in exactly $q$ elements. It is self-adjoint for the uniform law. Let $U_d$ be the span of containment indicators of $d$-sets, increasing from constants to the full space. If $|J|=d$ and $|T\cap J|=l$, then
\[
 P_q\ind_{\{J\subseteq\cdot\}}(T)
  =\frac{(q)_l}{(s)_l}\frac{(s-q)_{d-l}}{(n-s)_{d-l}} .
\]
Multilinear expansion in the membership bits of $J$ shows that the top coefficient is the $d$th difference in $l$. The rest belongs to $U_{d-1}$, so self-adjointness gives a scalar $\lambda_d(q)$ on $U_d\ominus U_{d-1}$. If $L$ counts hits on $q$ marked objects in $d$ draws without replacement from $s$, then
\[
 \Prob(L=l)\frac{(s-l)_{d-l}}{(n-s)_{d-l}}
 =\binom dl\frac{(q)_l}{(s)_l}\frac{(s-q)_{d-l}}{(n-s)_{d-l}},\qquad
 \lambda_d(q)=\E\left[(-1)^{d-L}\frac{(s-L)_{d-L}}{(n-s)_{d-L}}\right].
\]
With $b=1/(K-1)$ the absolute value in the expectation is at most $b^{d-L}$. For $d\ge2$, $L=d$ requires hits on the first two draws and $L=d-1$ requires at least one hit there. Therefore
\begin{equation}\label{eq:spectral}
 -2bq/s-b^2\le\lambda_d(q)\le (q)_2/(s)_2+2bq/s+b^2.
\end{equation}
For slots $S,T$ with intersection $q$, $\E h_Sh_T=\langle h,P_q h\rangle$ is the sum of these eigenvalues weighted by squared norms totaling $\beta$. In a row of the covariance matrix, $\sum_{T\ne S}|S\cap T|/s=R-1$ counting other slots even if repeated. The negative part off the diagonal sums to at most $\beta\{2b(R-1)+(RK-1)b^2\}$. Bounding $(q)_2/(s)_2$ by $q/s$ gives
\begin{equation}\label{eq:tauscale}
 c_R X\le\tau^2\le C_R X\qquad(K\ge K_0(R)).
\end{equation}

\subsection{Finite bounds in the full family}\label{app:finitebound}

This paragraph also applies to growing $R$. Write $M=\binom{n-1}{s-1}$. The full family is nonempty for $1\le R\le M$ by the complete factorization theorem of \citet{baranyai}. At $q=0$ the eigenvalue on degree $d$ is $(-1)^d(s)_d/(n-s)_d$. For $s\ge2$ its maximum over nonconstant degrees is at most $(s)_2/(n-s)_2$. The variance $v_1$ of one round's average of $f$ thus satisfies
\[
 v_1\le\frac{\Var f}{K}\left(1+(K-1)\frac{(s)_2}{(n-s)_2}\right)
 \le\frac{Ks-2}{4K((K-1)s-1)}\le\frac1{4(K-1)} .
\]
Take a factorization of all $s$-sets into $M$ rounds. Given a permutation, the $M$ round averages have mean zero. Choose $R$ rounds uniformly without replacement. The variance of their mean is $(M-R)/[R(M-1)]$ times the average squared round mean. Average over permutations. Each selection of rounds gives a deterministic schedule with the same mean, so the minimum variance divided by $B^2$ is at most $v_1(M-R)/[R(M-1)]$. Cantelli's inequality therefore gives, for $R<M$,
\[
 \Delta_+\le\max_{A\in\calV}\Prob(D_A\le0)
 \le\left(1+4R(K-1)\rho^2\,\frac{M-1}{M-R}\right)^{-1}.
\]
Dropping the finite population correction gives~\eqref{eq:finite}. When $R=M$ every test set occurs once, so $\Delta_+=0$.

We use the following consequence of \citet[Proposition~21]{barthe}. For nonnegative functions $F_i$ of the labels in position sets $S_i$, if the weights of the functions affected by any one transposition sum to at most one, then $\E\prod_i F_i^{w_i}\le\prod_i(\E F_i)^{w_i}$. For complete rounds use $w_i=1/(2R)$. Since $\log\E e^{u f}\le u^2/8$ by integrating the bound $1/4$ on the tilted variance, $\log\E e^{-zW}\le KR^2z^2/4$. Taking $z=2\rho/R$ bounds $\Prob(D_A\le0)$ by $\exp(-K\rho^2)$. Unlike the variance argument this uses no availability of a particular schedule.

\paragraph{Removing individual effects by minimizing the range.}
For $c\in\R^n$ with $\sum_i c_i=0$, write $g_c(T)=g(T)-\sum_{i\in T}c_i$. Minimizing its range is a finite linear program in $c$ and two endpoints bounding all $g_c(T)$. The objective is bounded below and $c=0$ is feasible, so a minimum $B_{\rm int}\le B$ is attained. This need not use the least-squares coefficients of Appendix~\ref{app:spectrum}. Every complete schedule satisfies
\[
 D_A(g_c)-D_A(g)=-\frac{1}{RK}\sum_{j=1}^R\sum_{i=1}^n c_i=0
\]
for every permutation. Taking expectations preserves $\mu$ as well. This proves the substitution in Section~\ref{sec:upper} for a fixed table, including both threshold conventions. If $B_{\rm int}=0$, every average equals the same constant. Otherwise all the averages, including $\mu$, lie between the extreme adjusted scores. In particular $|D_A-D_{A'}'|\le B_{\rm int}$ even for different schedules and assignments, where the prime denotes a second assignment.

\paragraph{A sufficient stability condition.}
Suppose $g(T)=s^{-1}\sum_{i\in T}d_i(T^c)$ and replacing a training participant changes the held-out score difference $d_i$ by at most $\gamma$, uniformly over all allowed complements excluding $i$. Two such complements can be connected by at most $s-1$ replacements because the two test folds both contain $i$. Let $a_i$ be the midpoint of the possible $d_i$ values and $\bar a=n^{-1}\sum_i a_i$. With $c_i=(a_i-\bar a)/s$ we get
\[
 g_c(T)=\bar a+s^{-1}\sum_{i\in T}(d_i(T^c)-a_i),\qquad
 |g_c(T)-\bar a|\le (s-1)\gamma/2.
\]
Consequently $B_{\rm int}\le\min\{B,(s-1)\gamma\}$. Bounds on the two learners' scores add. Under a deletion-based stability convention \citep[Definition~6]{bousquet}, one replacement involves two comparisons to the same smaller training set. The bound must cover preprocessing and all records of a participant. Stability of real-valued predictions alone need not control thresholded accuracy.

\subsection{Keeping a residual moment proportional to its variance}\label{app:hmoment}

Although $|f|\le1$, $h$ need not be uniformly bounded. We need $\E|h|^p\le(Cp)^p\beta$ for integer $p\ge2$. In a sequential draw of $T$, the conditional mean of $V$ after $j$ labels is
$V_j=(n-s)\sum_{i\le j}a_{\pi(i)}/(n-j)$, with increments bounded by 4. Stop the first time $|V_j|\ge10$. On a hit $|V_j|\le14$. The remaining centered sum $U=V_s-V_j$ has conditional variance at most $(s-j)\sum_i a_i^2/(n-j)\le4$. Its conditional moments $\E[\exp(\pm U/4)\mid\text{prefix}]$ are at most $e^{1/4}$. Indeed, the normalized elementary symmetric mean of the exponentials is at most the corresponding power of their arithmetic mean, and a centered draw $x$ satisfies $|x|\le4$, $e^{x/4}\le1+x/4+x^2/16$. With probability at least $15/16$ after a hit, $|U|\le8$, so $|h|\ge1$. The hit probability is at most $16\beta/15$. On a hit use $|h|\le15+|U|$ and the exponential moment. Off this event $|h|^p\le11^{p-2}h^2$. This proves the claim, including when $\beta$ is very small.

\subsection{Averaging within a partition of positions}\label{app:projlayer}

Use the uniform $L^2$ space on permutations. Let $\mathcal A_d$ be spanned by functions of the positions of $d$ specified people. Equivalently, one can use the labels at $d$ specified positions, by expanding either description in indicators. Write $\Pi_d$ for projection onto $\mathcal H_d=\mathcal A_d\ominus\mathcal A_{d-1}$, starting with constants. For a partition into layers, let $Q$ average over permutations within layers. Let $P_U$ average over permutations outside a position set $U$ with $|U|\le n/2$. If $\xi$ is the maximum fraction of a layer occupied by $U$, we claim
\begin{equation}\label{eq:layercontract}
 \|Q\Pi_d F\|_2\le (2\xi)^{d/2}\|\Pi_d F\|_2
 \quad\text{whenever }P_UF=F.
\end{equation}

For a tuple $I$ of $d$ distinct people define $T_Iv(\pi)=v(\pi^{-1}I)$ for kernels on ordered distinct positions. The positive operator $G=\sum_I T_IT_I^*$ commutes with position permutations and preserves the degree spaces since $T_IT_I^*$ averages permutations of the other people. On $\mathcal H_d$ it has zero kernel since the ranges span $\mathcal A_d$. The map $F\mapsto(T_I^*G^{-1/2}F)_I$ is an isometry intertwining the position actions. Each image kernel has zero sum in any coordinate with the rest fixed, by orthogonality to $\mathcal A_{d-1}$.

For a tuple $x$ with $j$ coordinates in $U$, $a=|U|$, averaging a kernel $v$ outside $U$ gives
\[
 P_Uv(x)=(-1)^{d-j}c(x)\E_{\rm fill}v,\qquad
 c(x)=\frac{(a-j)_{d-j}}{(n-a)_{d-j}}\le1.
\]
The fill keeps those $j$ positions and completes the tuple uniformly inside $U$, returning zero if impossible. Sum out the outside coordinates one by one using the zero sums. For any set of inside indices, Jensen's inequality cancels the outside multiplicity against the denominator of $c$ and the inside multiplicity against its numerator. Summing the at most $2^d$ index sets gives $\|P_Uv\|_2^2\le2^d\E[|v|^2\ind_{\{x\subset U\}}]$. A layer-invariant kernel depends just on the layer sequence, given which the chance all coordinates fall in $U$ is at most $\xi^d$. This proves the bound for $P_U Q$ on degree $d$. Taking adjoints gives~\eqref{eq:layercontract}, since both averages preserve degree.

\subsection{The first two degrees of a product}\label{app:lowproduct}

For two slots $S,T$ write $q=|S\cap T|$, $\alpha=q/s+1/K$ and $P=h_Sh_T$. We show
\begin{equation}\label{eq:prodprojection}
 \|\Pi_1 P\|_2\le C\sqrt\beta\,\alpha,\qquad
 \|\Pi_2 P\|_2\le C\sqrt{\beta\alpha}.
\end{equation}
First, multiplication by $h_S$ sends a degree-at-most-$d$ function $F$ to a function of norm at most $C_d\|F\|_2$. Here is a proof to account for potentially large residuals. For unordered transpositions $u$ of positions, set
$\mathcal L=n^{-1}\sum_u(1-u)$, $\Delta_u F=F-F\circ u$, $\Gamma F=(2n)^{-1}\sum_u(\Delta_u F)^2$. Then $\E H\mathcal LF=(2n)^{-1}\sum_u\E\Delta_u H\Delta_u F$. On $\mathcal A_d$ we have $\E\Gamma F\le2d\|F\|_2^2$. In each invariant subspace for a specified tuple at most $dn$ moves affect the tuple. The quadratic form bound there follows from $(x-y)^2\le2(x^2+y^2)$ and the same spectral bound holds on their span.

Put $V=V(\pi S)$ and $Z=\sum_{i\in\pi S}a_i^2$. Direct summation over swaps across $S$ gives $\mathcal LV=V$, $\mathcal LZ=Z-\E Z$, $\E Z\le2$, $|\Delta_u V|\le4$ and $\Gamma V+\Gamma Z\le C(Z+1)$ using $\sum_i a_i^2\le2n/s$. For $H=\E F^2(Z+1)$, expanding $\Delta_u(F^2)$ and using symmetry gives
$H\le3\|F\|_2^2+C(\E\Gamma F)^{1/2}\sqrt H$. Thus $H\le C_d\|F\|_2^2$. Apply the same integration by parts to $P_0=\E[V F^2\mathcal LV]$. Writing primes for swapped values,
\[
 P_0\le \E[F^2\Gamma V]+(\E\Gamma F)^{1/2}
 \left(\frac1{2n}\sum_u \E(\Delta_u V)^2(V')^2(F+F')^2\right)^{1/2}
 \le C_d\|F\|_2^2+C_d\|F\|_2(P_0+\|F\|_2^2)^{1/2}.
\]
For the last bound use $|V'|\le|V|+4$ and the preceding estimate for $F$ and $VF\in\mathcal A_{d+1}$. Solving and using $|f|\le1$ proves the multiplication bound.

Let $b=s-q$. Given the ordered labels on $S$ and $j$ specified extra positions in $T\setminus S$, write $M_j$ for the conditional mean of $h_T$. Two independent completions share $q+j+J$ labels where $\E J=(b-j)^2/(n-s-j)$ and $\E(J)_2=(b-j)_2^2/(n-s-j)_2$. The completed sets, conditional on overlap alone, are uniform by relabeling. Equation~\eqref{eq:spectral} gives
\[
 \|M_j\|_2^2\le C\beta\left\{\frac{(q+j)_2}{s^2}+\frac{q+j}{sK}+\frac1{K^2}\right\}.
\]
In particular $\|M_0\|_2\le C\sqrt\beta\,\alpha$. For $b>0$ take $\ell=\min(b,\lceil\alpha b\rceil)$. The $\ell$ single-position updates $M_{\{z\}}-M_0$ have conditionally nonpositive pair covariances by sampling without replacement. Their inner products with $M_\ell-M_0$ equal their squared norms by nesting. Cauchy--Schwarz gives $\ell\|M_1-M_0\|_2^2\le\|M_\ell\|_2^2$. Since $q+\ell\le 2s\alpha+1$, retaining the falling factorial gives $\|M_1-M_0\|_2^2\le C\beta\alpha/b$.

Test $P$ against a unit function of degree one or two. Averaging outside $S\cup T$ preserves degree and the pairing. Such a test splits into centered one-position functions or two-position kernels with row and column sums zero. Indeed, summing external coordinates over unused labels amounts to subtracting internal labels from full sums. Removing the additive projections of the resulting pair functions leaves zero-sum kernels orthogonal even to a third coordinate, by deleting its row and column. Distinct centered terms have cross inner products bounded by the product of norms times $1/(n-1)$ in degree one. For two different unordered pairs the factors are $1/(n-2)$ when incident and $2/((n-2)(n-3))$ when disjoint, by the same exclusion sums. With $m=|S\cup T|\le2s$, the latter row sum is at most $2(m-2)/(n-2)+(m-2)(m-3)/[(n-2)(n-3)]<1/2$ for large $K$. Hence the sum of squared component norms is bounded, as is the norm of any subsum.

For a subsum supported on $S$, use the multiplication bound and $M_0$ to obtain $|\E P F_S|\le C\sqrt\beta\,\alpha\|F_S\|_2$. The same argument applies within $T$. Only degree two has cross terms. Group them by their endpoint $z$ in $T\setminus S$ as $G=\sum_z G_z$. Then
\[
 \E PG=\E[h_S G M_0]+\sum_z \E[h_S G_z(M_{\{z\}}-M_0)] .
\]
Use $\sum_z\|G_z\|_2\le C\sqrt b$ and the single-position update bound. This proves~\eqref{eq:prodprojection}.

\subsection{A layer partition for any fixed number of rounds}\label{app:layerinitial}

Connect two positions if they ever share a fold. The maximum degree is at most $R(s-1)$. Greedily color with $2Rs$ colors, allowing empty classes. For $a=\lfloor K/(4R)\rfloor$, the neighbors of a class of size less than $a$ occupy at most $aRs\le n/4$ positions, and classes of size at most $a$ use at most $n/2$. Move an eligible position from a larger class to reduce the total shortfall, until every class has size at least $a$. Thus each layer has size $m_l\in[K/(8R),K]$ and each fold touches it in at most one position. For two rounds we can alternatively use $s$ layers of size $K$ by decomposing the regular bipartite overlap multigraph into perfect matchings. Hall's condition follows by counting edges from any subset on one side. Removing a matching preserves regularity.

Write $\mathcal G$ for the sets of people assigned to layers, $A_0=\E[W\mid\mathcal G]$ and $N=\Var(W\mid\mathcal G)$. We claim
\begin{equation}\label{eq:environment}
 \E A_0^2\le C_R\beta,\qquad \E(N-\tau^2)^2\le C_R X .
\end{equation}
A fold has no components of degree zero or one, so~\eqref{eq:layercontract} gives the first inequality by summing $RK$ terms. For two folds use $\xi\le16R/K$. The norm of $P$ is $O(\sqrt\beta)$ by the fourth moment bound. Apply~\eqref{eq:prodprojection} to the first two degrees and~\eqref{eq:layercontract} to all degrees to get
\[
 \|Q(P-\E P)\|_2\le C_R\sqrt\beta
 \left(\alpha/\sqrt K+\sqrt\alpha/K+K^{-3/2}\right).
\]
For ordered slots the sums of $\alpha$ and $\sqrt\alpha$ are $2R^2 K$ and at most $C_RK^{3/2}$. Consequently $J=\E[W^2\mid\mathcal G]$ satisfies $\|J-\tau^2\|_2\le C_R\sqrt X$. Since $A_0^2\le J$, $\E A_0^4\le\tau^2\E A_0^2+\|A_0^2\|_2\|J-\tau^2\|_2$. Solving this inequality and subtracting $A_0^2$ gives~\eqref{eq:environment}.

\section{Revealing a Schedule One Position at a Time}\label{app:layers}

Conditional on $\mathcal G$, the layers carry independent uniform permutations. A \emph{path} consists of the positions of one fold read in layer order. In this appendix expectations are conditional on $\mathcal G$ unless explicitly stated otherwise. We control the fluctuation in accumulated conditional variance on every deterministic interval. A term proportional to the number of layers would destroy uniformity in $s$.

\subsection{Three tools for disjoint sets of positions}\label{app:disjoint}

If $Y_i$ use disjoint position sets in each of several independent permutations, then for nonnegative functions $f_i$,
\begin{equation}\label{eq:read}
 \E\prod_i f_i(Y_i)\le\prod_i\big(\E f_i(Y_i)^2\big)^{1/2}.
\end{equation}
This is the weight-$1/2$ case of the product inequality in Appendix~\ref{app:finitebound}, applied successively in each layer. It remains valid on the unused positions given specified entries. For centered $|Y_i|\le M$ with $\sum_i\E Y_i^2\le D$, expansion for $|t|\le c/M$ gives $\log\E e^{t\sum_iY_i}\le CDt^2$. Integrating the resulting two-sided tail gives
\begin{equation}\label{eq:bern}
 \|\textstyle\sum_iY_i\|_p\le C(\sqrt{pD}+pM),\qquad p\ge2.
\end{equation}
For centered versions of nonnegative variables satisfying $\E Y_i^k\le k!C_0^k b_i$ before centering, expansion gives the same bound with $D=\sum b_i,M=1$ and constants depending on $C_0$.

For disjoint inputs and finite-dimensional Hilbert-valued $Y_i$, we also have
\begin{equation}\label{eq:hilbert}
 \Big\|\Big\|\sum_i(Y_i-\E Y_i)\Big\|\Big\|_p\le C_p
 \left[\Big(\sum_i\E\|Y_i\|^2\Big)^{1/2}+
       \Big(\sum_i\E\|Y_i\|^{2p}\Big)^{1/(2p)}\right].
\end{equation}
For scalars truncate at the second term $M$, ignoring the trivial case $M=0$. Apply~\eqref{eq:bern} to the truncated part. The count $H_l$ of values with $2^lM<|Y_i|\le2^{l+1}M$ has expectation at most $2^{-2pl}$ for $l\ge0$. Equation~\eqref{eq:read} yields $\E(e^{H_l}-1)\le\exp(C\E H_l)-1\le C'\E H_l$. Hence $\|H_l\|_p\le C_p 2^{-2l}$, summable after multiplication by $2^{l+1}M$. For vectors apply the scalar bound to projections on an independent standard Gaussian vector. Take its $L^p$ norm, using Minkowski in $L^{p/2}$ for the first term and the $2p$ norm for the second. A Gaussian projection has $p$ norm proportional to the length, independently of dimension.

Finally select each path of one round with probability $1/4$, independently, to obtain $J$. Let $P_J$ condition on those paths and $T=\E_J P_J$. On centered functions $\|T\|_{2\to2}\le1/2$. Indeed, randomly color these paths with four colors. For a fixed coloring the projections $P_a$ observing the four respective classes satisfy
\[
 \|\textstyle\sum_a P_a F\|_2^2\le2\sum_a\|P_a F\|_2^2
 =2\langle F,\textstyle\sum_a P_a F\rangle
\]
by differentiating~\eqref{eq:read} on exponentials at zero. Average and divide by four. With $\Pi$ the expectation operator, $T^l-\Pi$ has norms at most $2^{-l}$ on $L^2$ and 2 on $L^\infty$. Interpolating, then summing $(T^l-\Pi)(1-T)F$ over $l\ge0$, gives
\begin{equation}\label{eq:select}
 \|F-\E F\|_p\le Cp\,\|(1-P_J)F\|_{L^p(\pi,J)} .
\end{equation}
The same selected paths must be used in every layer.

\subsection{Coarse increments and their conditional variance}\label{app:coarse}

On path $v$ let $d_{v,l}(z)$ be the increment of the conditional mean of $h_v$ on entering layer $l$ with label $z$, given previous inputs to the path. A skipped layer has zero increment. The functions have mean zero in $z$ and absolute value at most 5, by separating $f$ and $V$. Their norm and inner product below use the uniform label in that layer. After any path prefix the remaining variance is bounded by $C_R$. Indeed, the remaining individual sum has variance at most
$\sum_l m_l^{-1}\sum_{i\text{ in layer }l}a_i^2\le16R$
and $f$ has range one.

Take deterministic weights $0\le w_l\le1$. Put
\[
 D_{v,l}=\sqrt{w_l m_l/(m_l-1)}\,d_{v,l},\quad
 B_{v,J}=\sum_{l\in J}\|D_{v,l}\|^2,\quad
 B_v=\sum_l\|D_{v,l}\|^2,\quad
 \lambda=\sum_v\E B_v .
\]
The remaining conditional expected sum of squared increments is bounded by $C_R$, by martingale orthogonality. In the expansion of $B_v^k$ order the $k$ indices and condition from the last successively, including possible equal indices since the norm is predictable. This yields
\[
 \E B_v\le C_R,\qquad \E B_v^k\le k!C_R^k\E B_v,\qquad
 \|\textstyle\sum_v B_v-\lambda\|_p\le C_{R,p}(1+\sqrt\lambda)
\]
where the last step uses~\eqref{eq:bern} separately within each round.

For two different rounds index their folds by $i,j$ and write $J_{ij}$ for the layers where the two paths use the same position. Set
\[
 H_{ij}=\sum_{l\in J_{ij}}\langle D_{i,l},D_{j,l}\rangle,\quad
 F=\sum_{ij}H_{ij},\qquad C_i=\sum_j B_{j,J_{ij}} .
\]
The analogous $C_j$ uses the opposite side. The $J_{ij}$ partition each path's visited layers as the other endpoint varies. We need
\begin{equation}\label{eq:rowenergy}
 \left(\sum_j|H_{ij}|\right)^2\le B_i C_i,\qquad
 \|\textstyle\sum_i B_i C_i\|_p\le C_{R,p}(1+\lambda).
\end{equation}
The first inequality is Cauchy--Schwarz. The vectors $(B_{j,J_{ij}})_i$ have length at most $B_j$ and disjoint inputs over $j$. By~\eqref{eq:hilbert}, the Euclidean length of $C-\E C$ has $2p$ norm $O_{R,p}(1+\sqrt\lambda)$. The same holds for the length of $(B_i)_i$, using vectors supported on coordinate $i$ and $\sum_i(\E B_i)^2\le C_R\lambda$. For the uncentered part $\sum_i B_i\E C_i$ use $\sum_i\E C_i\le\lambda$ and bounded individual $p$ norms. The column estimates follow by symmetry.

Use~\eqref{eq:select} on the second round. With $F_j=\sum_i H_{ij}$ and $\delta_j=\ind_{\{j\in J\}}$,
\[
 (1-P_J)F/4=(1-P_J)\sum_{j\in J}F_j-
                (1-P_J)\sum_j(\delta_j-1/4)F_j .
\]
Before projection, the last sum conditional on the paths has $p$ norm at most $C\sqrt p(\sum_jF_j^2)^{1/2}$ over the independent selectors. The projection costs a factor at most two. For the first sum fix $J$ and condition on the selected columns. The row quantities $Y_i=\sum_{j\in J}H_{ij}$ read disjoint remaining positions. Apply~\eqref{eq:hilbert} conditionally, then take norms using $\sum_iY_i^2\le\sum_i B_i C_i$ and $\sum_i|Y_i|^{2p}\le(\sum_i Y_i^2)^p$. Thus
$\|F-\E F\|_p\le C_{R,p}(1+\sqrt\lambda)$.

Let $V_l$ be the conditional variance of the sum of all increments on layer $l$ given earlier layers. Different positions in that layer have covariance equal to $-1/(m_l-1)$ times the inner product of their centered functions. Therefore, with $Z_v=\bigoplus_l m_l^{-1/2}D_{v,l}$,
\begin{equation}\label{eq:weighted}
 \sum_l w_l V_l=\sum_v B_v+2\sum_{\rm round\ pairs}F-\|\textstyle\sum_v Z_v\|^2,\qquad
 0\le\sum_l w_l V_l\le R\sum_v B_v .
\end{equation}
The upper bound follows by squaring the sum of at most $R$ functions at a position. For the correction write $\sum_v Z_v=z+T_0$, with $z$ its mean. Since $\|Z_v\|^2\le C_R B_v/K$, we have $\|z\|\le C_R\sqrt\lambda$ and, by~\eqref{eq:hilbert} within rounds, $\|\|T_0\|\|_{2p}\le C_{R,p}(1+\sqrt\lambda)/\sqrt K$. Expanding the square and using $\lambda\le C_RK$ bounds its centered $p$ norm by $C_{R,p}(1+\sqrt\lambda)$. This retains the possibly nonzero mean vector. Combining these estimates gives
\begin{equation}\label{eq:coarse}
 \|\textstyle\sum_l w_l(V_l-\E V_l)\|_p\le C_{R,p}(1+\sqrt\lambda).
\end{equation}

\subsection{Fine increments and a deterministic variance clock}\label{app:fine}

Given previous layers, the total next increment is a permutation sum of a matrix $b_{iz}$ with row means zero. Each entry is a sum of at most $R$ functions $d_{v,l}(z)$. Draw an independent uniform order of rows in each layer, revealing that order one step at a time. With $m$ rows and columns left, pick a uniform remaining row and a uniform remaining label independently, and match them. Drop the final forced match. The Doob increment $\xi_j$ in the conditional mean of $W$ at this step is $m b^*_{iz}/(m-1)$, where $b^*$ is the remaining submatrix with row and column means removed and the grand mean added back. This follows by subtracting the two successive expected remaining sums. In particular $|\xi_j|\le C_R$.

Write $\E_{j-1}$ for conditioning on the history including $\mathcal G$, and put
\[
 W_j=A_0+\sum_{i\le j}\xi_i,\quad v_j=\E_{j-1}\xi_j^2,\quad c_j=\E_{j-1}\xi_j^3,\quad
 a_j^*=\E v_j,\quad t_j=\sum_{i\le j}a_i^*,\quad U_j=\sum_{i\le j}(v_i-a_i^*).
\]
The last index is $J_*=\sum_l(m_l-1)$, with $W_{J_*}=W$ and $t_{J_*}=N$. The $a_j^*$ are deterministic given the layer sets. Given the remaining submatrix,
\[
 v_j=q_m=\frac{\sum_{i,z}(b^*_{iz})^2}{(m-1)^2}
 =\tfrac14\E_{i\ne i',\,z\ne z'}(b_{iz}-b_{i'z}-b_{iz'}+b_{i'z'})^2.
\]
Given the earlier layers, the remaining row and column sets are independent uniform subsets. Thus $\E[q_m\mid\text{earlier layers}]=q_{m_l}=q$ and $(m_l-1)q=V_l$. For an integer $p\ge2$,
\[
 \|q_m-q\|_{p\mid\text{earlier layers}}\le C_{R,p}
       \{\sqrt{q/m}+(mq)^{1/p}/m\}.
\]
Indeed $q_m$ is the conditional mean of the average of $\lfloor m/2\rfloor$ squared four-entry differences divided by four obtained from disjoint random row and column pairs. Before conditioning on the remaining sets, these are disjoint-input functions of two random permutations, bounded and nonnegative with mean $q$. For $mq\ge1$ use~\eqref{eq:bern}. For $mq<1$ the sum $Z$ has $\E(e^{c_R Z}-1)\le C_R mq$ by~\eqref{eq:read}, giving the other term.

For a deterministic interval $I$ let $k_l$ count its steps in layer $l$, $w_l=k_l/(m_l-1)$, $U_l'=w_l V_l$ and denote the corresponding $\lambda$ by $\lambda_I$. The sum $T_l$ of $q_m-q$ over that fragment has mean zero given the earlier layers. Summing $m^{-1/2}$ and $m^{-1+1/p}$ over $k_l$ consecutive values gives
\[
 \|T_l\|_{p\mid\text{earlier layers}}\le C_{R,p}\big(\sqrt{U_l'}+(U_l')^{1/p}\big),
 \qquad \E[T_l^2\mid\text{earlier layers}]\le C_R U_l'.
\]
For any martingale differences $Z_l$,
\[
 \|\textstyle\sum_l Z_l\|_p
 \le Cp\left[\|\textstyle\sum_l\E_{l-1}Z_l^2\|_{p/2}^{1/2}
        +(\textstyle\sum_l \E|Z_l|^p)^{1/p}\right].
\]
To see this, expand $|x+y|^p$ through its linear term. Bound the remainder by $Cp^2|x|^{p-2}y^2$ for $|y|\le|x|/p$ and $(Cp)^p|y|^p$ otherwise. Apply to successive partial sums. The linear terms integrate to zero and H\"older's and Doob's inequalities bound the quadratic contribution by $Cp^2\|\sum Z_l\|_p^{p-2}\|\sum\E_{l-1}Z_l^2\|_{p/2}$. Solving yields the assertion.

Apply this to $T_l$, using $\sum_l(U_l')^{p/2}\le(\sum_l U_l')^{p/2}$ and~\eqref{eq:weighted}. Together with~\eqref{eq:coarse} this proves
\begin{equation}\label{eq:interval}
 \left\|\sum_{j\in I}(v_j-a_j^*)\right\|_p\le C_{R,p}(1+\sqrt{\lambda_I}),\qquad
 \sum_{j\in I}a_j^*\le R\lambda_I .
\end{equation}
Keeping $(U_l')^{1/p}$ here is essential when there are many layers with tiny variances. The times $\lambda_I$ are additive and each step contributes at most $C_R$, since a layer visits $R m_l$ paths. No reverse comparison with $\sum_{I}a_j^*$ is imposed.

\paragraph{Returning to the original probability space.}
Let $\Lambda$ be the total time. Orthogonality on each path gives $\Lambda\le2\E[\sum_S h_S^2\mid\mathcal G]$. In the unconditional law $\sum_S h_S^2$ has mean $RK\beta$ and variance at most $C_R X$. This follows from the fourth moment estimate of Appendix~\ref{app:hmoment} and the product inequality with weights $1/(2R)$ differentiated twice at zero on centered exponentials. Hence by~\eqref{eq:environment} and~\eqref{eq:tauscale}, for $\tau$ large, the event
\begin{equation}\label{eq:good}
 \mathcal C=\{|A_0|\le\tau,\ \tau^2/2\le N\le2\tau^2,\ \Lambda\le C_R X\}
 \quad\text{satisfies}\quad\Prob(\mathcal C^c)\le C_R/\tau^2 .
\end{equation}
On this event $\Lambda\asymp_R\tau^2$. Recursively split intervals just past half of their deterministic time, stopping below four times the maximum step length plus four. Each child then has between $1/4$ and $3/4$ of the parent's time and length in time at least one. For $p\ge4$,~\eqref{eq:interval} bounds the conditional $p$ norm of the largest full-interval deviation at depth $l$ by $C_{R,p}\sqrt\Lambda(3/4)^{l(1/2-1/p)}$. A prefix uses at most one full interval per depth. For the last fragment use the whole leaf sum of $v_j+a_j^*$, of bounded conditional $p$ norm. There are $O(\Lambda)$ leaves. Summing the geometric series, and applying the preceding martingale inequality to the $\xi_j$ followed by Doob's inequality, gives
\begin{equation}\label{eq:maxfine}
 \|\max_j |U_j|\|_{p\mid\mathcal G}+\|\max_j |W_j|\|_{p\mid\mathcal G}\le C_{R,p}\tau,\qquad
 \|\textstyle\sum_j v_j\|_{p\mid\mathcal G}\le C_{R,p}\tau^2 .
\end{equation}
For this last application $\sum_j\E[|\xi_j|^p\mid\mathcal G]\le C_R^{p-2} N$. We will only need fixed moments here.

\section{Cancellation under Within-Layer Swaps}\label{app:switches}

There is a difference between controlling the characteristic function and controlling it after multiplication by a random variance correction. We prove the latter, with the norm of the entire correction on the right.

Let $\mathcal O$ denote independent auxiliary randomness, including the revealing orders. Let $\calP_d$ be the linear span of functions that may read $\mathcal G,\mathcal O$ and at most $d$ complete paths from any rounds. We use the unconditional law. For fixed $R,d$, sufficiently large $K$ and $|u|\le1/(4R)$,
\begin{equation}\label{eq:damping}
 \big|\E Y e^{iuW}\big|\le C_{R,d}\|Y\|_2\exp(-c_{R,d}u^2 X)
 \qquad(Y\in\calP_d).
\end{equation}

\subsection{Constructing the swaps}

Use $m=d+1$ groups. We will exchange labels only within layers. A switch consists of swapping pairs of positions simultaneously on a chosen set of layers. The sets of positions used by different switches will be disjoint. Each fold must see switches from at most one group.

\paragraph{Common cells.}
Start at each first-round fold $j$, with selected rounds $I=\{1\}$ and cell $D=j$. At every step $D$ is the intersection of a designated fold in each selected round. Call an ordered pair of distinct positions in $D$ eligible if they are in different folds in every remaining round. Stop if at least half of all pairs qualify. Otherwise, with $w=|D|$, the sum of $t(t-1)$ over intersection sizes $t$ of $D$ with remaining folds is at least $w(w-1)/2$. Some intersection has size at least $1+(w-1)/(2R)$ and at least two. Add its round and intersect $D$ with this fold. After at most $R-1$ steps $D_j$ has at least $c_Rs$ positions and $c_Rs^2$ eligible pairs.

Keep a common $I$ occurring for at least $c_R K$ starting folds. Each designated fold is used at most $1/c_R$ times since the cells are disjoint. Greedily keep $c'_R K$ cells with all designated folds distinct within each selected round. Call folds in rounds outside $I$ external.

\paragraph{Pairing the cells.}
For layers $l,t$, let $r_{lt}$ count retained cells with an eligible pair in these layers. The sum of $r_{lt}$ is at least $c_R K s^2$, so $\sum r_{lt}^2\ge c'_R K^2s^2$ since there are at most $(2Rs)^2$ layer pairs. In choosing a second such cell for a given one, require that all external folds touched by their layer-$l$ positions are disjoint as a list of folds from those touched in layer $t$. Beyond the cell itself at most $2R$ partners are excluded, since a layer meets a fold at most once. Thus at least $r_{lt}(r_{lt}-1-2R)$ ordered pairs qualify. Match cells uniformly in pairs, leaving one random cell out if necessary. Each pair is selected with probability at least $1/K$. We can therefore fix a pairing with at least $c_R K s^2$ qualifying combinations of cell pair and ordered layer pair.

\paragraph{Separating switches.}
Assign each cell pair to one of $m$ groups independently and uniformly. Color each position and each external fold independently with a uniform color $(a,\pm)$, $1\le a\le m$. For a pair in group $a$, put a common layer into $A_j$ if both positions and all external folds they touch have color $(a,+)$, and into $B_j$ for color $(a,-)$. Here $j$ indexes pairs. Write $b_j=|A_j|$, $c_j=|B_j|$. For any group the probability of receiving a qualifying combination with its first layer in $A_j$ and second in $B_j$ is at least $m^{-1}(2m)^{-4(R-|I|+1)}$. Changing a pair's group affects at most $s^2$ combinations, an external fold color at most $2s^2$, and a position color at most $2s$. Summing squared changes gives variance $O_{R,d}(Ks^4)$ by successive conditioning. Chebyshev's inequality and a union bound now allow a choice with
\begin{equation}\label{eq:groups}
 \sum_{j\text{ in group }a} b_jc_j\ge c_{R,d}K s^2\qquad(1\le a\le m).
\end{equation}
Fix it before assigning labels. For each pair swap its two positions in all layers in $A_j$ as one switch $T_A$, and likewise on $B_j$ as $T_B$. Ignore pairs with $b_jc_j=0$. Each designated fold sees only its cell pair. Each external fold sees only one group and one switch sign.

\subsection{The size of the mixed differences}

For a pair let $Q_r$ sum the two designated $h$-scores in selected round $r$. Put $Q=\sum_{r\in I}Q_r$ and $Z_j=[(1-T_A)(1-T_B)Q/4]^2$. The individual sums cancel under swaps in each round, so $f$ can replace $h$ in this expression and $0\le Z_j\le4R^2$. Each $Z_j$ is unchanged by every switch. The operator $(1-T_A)(1-T_B)/4$ is an orthogonal projection. Thus $\E Z_j=\E[Q(1-T_A)(1-T_B)Q]/4$.

Let $C_q=\E h_Sh_T$ for intersection size $q$. Retain just $L=k$ in the degree-$k$ representation of Appendix~\ref{app:spectrum}. For nonnegative weights $\beta_k$ summing to $\beta$,
\[
 C_q=\sum_{k=2}^s\beta_k L_k(q)+e_q,\qquad L_k(q)=(q)_k/(s)_k,\qquad
 |e_q|\le\beta/(K-1).
\]
For the same round on both sides, writing $b=b_j,c=c_j$, the contribution to $\E Z_j$ is
\[
 \tfrac12(C_s+C_0-C_b-C_{s-b}-C_c-C_{s-c}+C_{b+c}+C_{s-b-c})
 \ \ge\ \beta\{bc/[s(s-1)]-4/(K-1)\}.
\]
Indeed $L_k(b)+L_k(s-b)$ is the probability that a uniform $k$-set lies entirely inside or outside a specified $b$-set. The alternating combination counts sets meeting both exchanged parts with weight one or two. Just the first two draws hitting different parts have probability $2bc/[s(s-1)]$.

For distinct rounds, the intersection size $v$ between two designated endpoints changes to $v\pm b,v\pm c,v\pm(b+c)$ when the second endpoint is switched. Both signs are negative for endpoints of the same cell and positive for opposite cells. Each $L_k$ is discretely convex, so the mixed difference is nonnegative. The resulting total negative error is at most $C_R\beta/(K-1)$ per pair. Equation~\eqref{eq:groups} implies $\sum_{j\in a}\E Z_j\ge c_{R,d}X$ for large $K$. Each position is read by at most $R$ of the $Z_j$. Apply the permutation product inequality with weight $1/(2R)$ to negative exponentials. For fixed small $\eta>0$,
\[
 \E e^{-\eta\sum_{j\in a} Z_j}\le
 \prod_{j\in a}(\E e^{-2R\eta Z_j})^{1/(2R)}
 \le \exp(-c_R\textstyle\sum_{j\in a}\E Z_j).
\]
The last step uses boundedness and nonnegativity. Except on a set of probability at most $m e^{-c_{R,d} X}$ each group therefore has $\sum Z_j\ge c'_{R,d} X$.

\subsection{A group left unused by the weight}

Condition on the orbit of these switches and on $\mathcal O$. Distinct labels and disjoint switches make all signs independent and fair on this orbit. The sets $\mathcal G$ remain fixed. The variable $W$ is a constant plus a sum of group functions $W_a$. Within one group the expansion in its switch signs is
\[
 W_a=L_+(\epsilon)+L_-(\eta)+\sum_{j\in a}\alpha_j\epsilon_j\eta_j,\qquad
 \alpha_j^2=Z_j.
\]
Only designated endpoints can see both signs. As an operator under uniform signs, the kernel $\exp(iu\alpha xy)$ is diagonal in the constant and sign basis with entries $\cos(u\alpha)$ and $i\sin(u\alpha)$. Tensoring these operators and using the unit moduli of the two outside factors bounds the absolute group mean by
$\prod_j\max(|\cos(u\alpha_j)|,|\sin(u\alpha_j)|)\le\exp(-cu^2\sum_j Z_j)$, since $|u\alpha_j|\le1/2$.

On the orbit expand $Y$ orthogonally by applying, in each group, either expectation or identity minus expectation. Components involving more than $d$ groups vanish by linearity. Each surviving component misses a group, whose phase can be averaged separately. Cauchy--Schwarz over the at most $2^m$ components bounds the conditional absolute expectation by
\[
 2^{m/2}\E[|Y|^2\mid\text{orbit},\mathcal O]^{1/2}
 \max_a|\E[e^{iuW_a}\mid\text{orbit},\mathcal O]|.
\]
Integrate this inequality, using Cauchy--Schwarz on the exceptional set above, to prove~\eqref{eq:damping}. In particular the estimate does not charge the sum of the norms in an expansion of $Y$.

\section{A Threshold-Weighted Normal Approximation}\label{app:fourier}

We finish the proof of Theorem~\ref{thm:normal}. We use $C,c$ for constants depending at most on $R$. Write $m=J_*$ and keep the notation of Appendix~\ref{app:fine}. If $\tau$ is bounded, the trivial error bound for $|y|\le 1$, and the second moment bound on the smaller tail at $|y|>1$, give the claim at $y=RK(x-\mu)/(B\tau)$. Since $\tau^2\le C_R K$ this also disposes of bounded $K$. Assume henceforth that $\tau$ is sufficiently large.

\subsection{Moving the error to the end of the martingale}\label{app:terminal}

First check which weights can use~\eqref{eq:damping}. The quantities $A_0,N,a_j^*,\ind_{\mathcal C}$ belong to $\calP_0$, and $W$ to $\calP_1$. For a remaining submatrix with $r$ rows, the remaining row set $I$ is determined by $\mathcal O$. A label's availability $I_z$ is one minus the sum of its indicators at earlier steps of this layer and is in $\calP_1$. Each $b_{iz}$ is a sum of functions of individual paths. Centering on the remaining submatrix adds factors $I_z$ in the row and grand means, so that $b^*_{iz}\in\calP_2$. The expression extends to unavailable columns. It follows that
\[
 \E_{j-1}\xi_j^k=\left(\frac r{r-1}\right)^k r^{-2}
   \sum_{i\in I,z} I_z(b^*_{iz})^k\in\calP_{2k+1},\qquad k=2,3.
\]
The entire row order is used here to describe a random variable on the final space. The conditional expectation itself still averages over the next row. Consequently $v_j\in\calP_5$ and $c_j\in\calP_7$.

Let $u=t/\tau$, $|t|\le T=\tau/(4R)$, $z=|t|$, and set
\[
 F_j=e^{iuW_j-u^2(N-t_j)/2},\qquad
 \eta_j=e^{u^2a_j^*/2}\E_{j-1}e^{iu\xi_j}-1,\qquad H_j=\sum_{l\le j}\eta_l.
\]
Then $H_j$ is known at time $j-1$ and $\E_{j-1}(F_j-F_{j-1})=\eta_j F_{j-1}$. Write $\E_{\mathcal C}Y=\E[\ind_{\mathcal C}Y]$. Twice summing by parts, using $2H_j\eta_j=H_j^2-H_{j-1}^2+\eta_j^2$, gives
\begin{align}
 \E_{\mathcal C}(F_m-F_0)
 &=\E_{\mathcal C}\left[H_m F_m-\sum_j H_j\eta_j F_{j-1}\right]\nn\\
 &=\E_{\mathcal C}\left[(H_m-H_m^2/2)F_m+
       \tfrac12\sum_j(H_j^2\eta_j-\eta_j^2)F_{j-1}\right]. \label{eq:twoip}
\end{align}
Only the leading term needs cancellation, and it multiplies the final phase $e^{iuW}$. We have no need for a switch argument on each prefix.

Dots denote derivatives in $t$. Since $\xi_j$ is bounded, $\E_{j-1}\xi_j^4\le C v_j$. Taylor expansion, also after differentiation, gives
\[
 \eta_j=-\tfrac12 u^2(v_j-a_j^*)-\tfrac i6 u^3 c_j+R_j,\qquad
 |R_j|+z|\dot R_j|\le C |u|^4(v_j+a_j^*).
\]
For example, the cross term $u^4 a_j^*v_j$ and $u^4(a_j^*)^2$ obey this bound since $a_j^*$ is bounded. Conditional on layer sets in $\mathcal C$,~\eqref{eq:maxfine} at $p=12$ yields
\begin{align*}
 \|\max_j|H_j|\|_p+z\|\max_j|\dot H_j|\|_p &\le C(z^2+z^3)/\tau,\\
 \|\textstyle\sum_j (|\eta_j|+z|\dot\eta_j|)\|_p &\le C z^2,\\
 \|\textstyle\sum_j (|\eta_j|^2+z|\eta_j\dot\eta_j|)\|_p &\le C z^4/\tau^2,\qquad
 \|\max_j|\dot F_j|\|_p\le C(1+z).
\end{align*}
For the first line sum the quadratic terms as $-u^2U_j/2$, using $|\sum_{l\le j}c_l|\le C\sum_l v_l$. The third uses the pointwise bound $|\eta_j|+z|\dot\eta_j|\le C u^2$ and $|\dot F_j|\le |W_j|/\tau+z N/\tau^2$.

Set $H_*=-u^2U_m/2-iu^3\sum_j c_j/6$. Inserting these estimates in~\eqref{eq:twoip} gives
\begin{equation}\label{eq:cfexp}
 \E_{\mathcal C}(F_m-F_0)=\E_{\mathcal C}[H_*e^{iuW}]+L(t),\qquad
 |L(t)|+z|\dot L(t)|\le C\tau^{-2} z^4(1+z)^6.
\end{equation}
Indeed $H_m-H_*=\sum R_j$, and $\sum|H_j^2\eta_j F_{j-1}|\le\max|H_j|^2\sum|\eta_j|$. Apply H\"older's inequality, replacing one factor at a time by its derivative. The other quadratic terms obey the same bound. Now $\ind_{\mathcal C}H_*$ and its derivative are in $\calP_7$, and multiplying by $W/\tau$ takes at most one more path. Apply~\eqref{eq:damping} to these weights and use~\eqref{eq:tauscale} and~\eqref{eq:maxfine} for their norms. With $J(t)=\E_{\mathcal C}[H_*e^{iuW}]$ this proves
\begin{align}
 |J(t)|+z|\dot J(t)|&\le C\tau^{-1}z^2(1+z)^2 e^{-cz^2},\nn\\
 |\E_{\mathcal C}e^{iuW}|+|\partial_t\E_{\mathcal C}e^{iuW}|&\le C e^{-cz^2}. \label{eq:finalcf}
\end{align}
The second line uses just $\ind_{\mathcal C}$ and $\ind_{\mathcal C}W/\tau$.

\subsection{Smoothing at a moving threshold}

On $\mathcal C^c$ replace $W/\tau$ by an independent standard normal $Z$. Let $G$ be the resulting distribution function, $\Delta=G-\Phi$ and
\[
 d(t)=t^{-1}\E_{\mathcal C}[e^{itW/\tau}-e^{-t^2/2}]
\]
with continuous extension at zero. We claim
\begin{equation}\label{eq:fourint}
 \int_{-T}^T (|d(t)|+|\dot d(t)|)\,dt\le C/\tau .
\end{equation}
For $D_0=\E_{\mathcal C}(F_0-e^{-t^2/2})$, first note that~\eqref{eq:environment} gives
$\E_{\mathcal C}(|A_0|/\tau+|N/\tau^2-1|)\le C/\tau$. On $\mathcal C$, the parameters $a=A_0/\tau$ and $b=N/\tau^2$ obey $|a|\le1$, $1/2\le b\le2$. Use the mean value theorem in these parameters on $e^{ita-bt^2/2}$ and its first two derivatives in $t$. All three differences in expectation are at most $C\tau^{-1}(1+z)^6 e^{-z^2/4}$. For $z\le1$ use $D_0(t)/t=\int_0^1 D_0'(vt)\,dv$, also after differentiation. This bounds the part due to $D_0$. Up to $T_0=\sqrt{L_0\log\tau}$, apply~\eqref{eq:cfexp} and the first line of~\eqref{eq:finalcf}. The remainder contributes at most $C\tau^{-2}(1+T_0)^{11}\le C'/\tau$. Beyond $T_0$ apply the second line directly to the full difference, choosing $L_0$ large. This proves~\eqref{eq:fourint}.

Take the probability density $k(y)$ proportional to $(\sin(y/4)/(y/4))^4$, and $k_T(y)=Tk(Ty)$. The density has finite second moment and its transform, a fourfold convolution of interval indicators up to normalization, vanishes outside $[-1,1]$. Since both laws have first moments, $\Delta$ is integrable and its transform equals $d$ up to a factor of modulus one. In Fourier inversion the transform $d(t)\widehat k(t/T)$ and its derivative have integrals in absolute value bounded by $C/\tau$, with zero endpoint terms. Integrating by parts gives
\[
             \sup_y(1+|y|)|(\Delta*k_T)(y)|\le C/\tau.
\]

For completeness let $M=\sup_y(1+|y|)|\Delta(y)|$, finite by the first moments. Draw $Y$ with density $k$ and fix $a>0$. On $Y\le a$, put $v=(a-Y)/T\ge0$. Monotonicity implies $\Delta(y+v)\ge\Delta(y)-[\Phi(y+v)-\Phi(y)]$. The bracket times $1+|y|$ is at most $Cv(1+v)$ because $(1+|y|)\Phi'(y)$ is bounded. On $Y>a$ use $(1+|y|)|\Delta(y+v)|\le M(1+|v|)$. Averaging at $y+a/T$ yields
\[
 \Prob(Y\le a)(1+|y|)\Delta(y)\le C_a/\tau+
 M\E[(1+|a-Y|)\ind_{\{Y>a\}}].
\]
Symmetry gives the other sign by smoothing at $y-a/T$. Take $a$ large enough that the two coefficients are respectively greater than $3/4$ and less than $1/4$. Thus $M\le C/\tau$.

Undoing the replacement changes the weighted error by at most
$2\Prob(\mathcal C^c)+\E[(|W|/\tau+|Z|)\ind_{\mathcal C^c}]\le C/\tau$ by~\eqref{eq:good} and Cauchy--Schwarz, using the right tail for $y\ge0$ and the left tail otherwise. Take left limits for strict inequalities. Finally cap the error at one and substitute $\tau=RK\sigma_A/B$. This proves~\eqref{eq:cdf}.

\section{One Fixed Table Against the Entire Minimizing Set}\label{app:witness}

We prove Lemma~\ref{lem:witness}. All constants will be uniform in $s\ge3$ and may depend on the fixed $R\ge2$. There are two sources of randomness in the proof. An auxiliary choice of signs produces a table. For each \emph{fixed} table, the reversal probability averages only over the uniform assignment. The last step selects a single table before that assignment.

\subsection{A parity difference between schedules}\label{app:parity}

Put $\delta=1/(100R^3)$. For now take an even $r$ with $r_0\le r\le\delta K/2$, where $r_0$ is a sufficiently large constant. Color $r$ participants red, $\ell=\lfloor\delta K/r\rfloor$ green, and the rest neutral. A test set is \emph{active} if it has an odd number of red and no green participants. Let $a$ be the fraction of the $M=\binom{Ks}{s}$ sets that are active. Let $L_i$ count active folds in round $i$ and $C_i$ count red--green pairs in a common fold. Then
\begin{align*}
 .98r\le Ka=\E L_i\le r,\qquad
 \lambda=\E C_i=\frac{r\ell(s-1)}{Ks-1}\in[\delta/3,\delta],\qquad
 \E(C_i)_2\le\delta\lambda.
\end{align*}
Indeed, a red participant shares a fold with another colored participant with probability at most $r/K+\delta/r$. Conditional on one pair being together, another distinct pair is together with probability at most $1/K$, using $(s-2)/(Ks-2)$ for a shared participant and at most $(s-1)/(Ks-3)$ otherwise. When $C_i=0$ the parity of $L_i$ is that of $r$, and when $C_i=1$ it changes. Thus for $E_i=\{L_i\text{ odd}\}$,
\[
 \lambda(1-\delta)\le u:=\Prob(E_i)\le\lambda,\qquad
 L=\sum_i L_i\le Rr,\quad \nu=\E L=RKa,\quad \Var L=O_R(r).
\]
For the variance, ignoring green participants first, reveal the red positions one at a time. Exchanging two choices changes the odd count by at most two, giving variance at most $4r$ per round. Restoring green changes each count by at most $C_i$, whose second moment is bounded. Sum standard deviations across rounds.

Let $\cH_R$ consist of schedules for which the intersection matrix of each pair of rounds, after relabeling, is $(s-1)I+P$ for a permutation matrix $P$ with zero diagonal. To attain all these conditions at once, keep $s-1$ positions in each fold and move the last position cyclically by $0,\ldots,R-1$ places in successive rounds. Let $\calI$ consist of independent uniform rounds, and $\calI_0$ be the same law conditioned on no duplicate fold. The change in total variation is at most $\binom R2 K^2/M=O_R(K^{-1})$. The latter law is a mixture over legal schedules, so $p^*\le p_{\calI_0}$ for every table.

Call a row \emph{standard} if its nonzero entries are $s-1,1$. Let $\cG$ consist of all legal schedules with at least $K/2$ standard rows in the intersection matrix of \emph{some} pair of rounds. It includes $\cH_R$. Call this pair rounds 1 and 2. If $T$ counts red--green pairs together in both, then
\[
 \E T=\lambda\frac{\sum_{ij}(x_{ij})_2}{Ks(s-1)}
       \ge \lambda\frac{s-2}{2s}\ge\lambda/6.
\]
On $\{C_1=C_2=T=1\}$ both $E_1,E_2$ occur. Elsewhere $T\le(C_1)_2+(C_2)_2$, so $\Prob(E_1\cap E_2)\ge\lambda(1/6-2\delta)$. For $J_0=\sum_i\ind_{E_i}$, $\ind_{\{J_0\text{ odd}\}}\le J_0-2\ind_{E_1\cap E_2}$. Under $\calI$ exactly one $E_i$ occurs with probability $Ru(1-u)^{R-1}$. Hence for large $K$
\begin{equation}\label{eq:parity}
 \inf_{A\in\cG}\Prob_A(L\text{ even})-\Prob_{\calI_0}(L\text{ even})
 \ge 2\lambda(1/6-2\delta)-R(R-1)\lambda^2-O_R(1/K)\ge\delta/12.
\end{equation}

\subsection{Forcing every variance minimizer}\label{app:force}

Match active sets along edges joining sets with intersection $s-1$. For $s\ge4$ take any maximal matching. Unmatched sets share no $(s-1)$-face, so their number is at most $\binom{Ks}{s-1}/s=M/(Ks-s+1)\le aM/2$. For $s=3$, match separately for each single red label by matching the neutral pairs that share one endpoint. At most $O(K)$ pairwise disjoint pairs per red label remain. Match three-red triples separately along shared pairs, leaving $O(r^2)$ unmatched. Thus $O(rK)$ of $\Theta(rK^2)$ active triples remain unmatched. In a matched pair the two differing participants always have the same color.

Assign opposite fair signs to the endpoints of each matched edge and a fair sign to each unmatched active set. All these coins are independent. Write $Y(S)$ for the resulting value, zero on inactive sets. Choose a positive even integer $h$ and put
\[
 g(S)=b-Y(S),\qquad b=\frac{h-1/2}{RK},\qquad
 W_Y=\sum_{\text{selected }S}Y(S),\qquad p_A=\Prob_A(W_Y\ge h).
\]
Here $B=2$. No schedule can tie and a reversal implies $-D_A/B\ge1/(4RK)$. The table average $\bar Y$ has mean zero and variance at most $a/M$ over the coins. With probability tending to one, $|\bar Y|\le1/(4RK)$, so
\begin{equation}\label{eq:shift}
       (h-3/4)/(2RK)\le\rho\le(h-1/4)/(2RK).
\end{equation}

For $0\le t<s$ let $d_t=\binom st\binom{Ks-s}{s-t}$ and $F_t=(Md_t)^{-1}\sum_{|S\cap T|=t}Y(S)Y(T)$, using ordered pairs. Write $d=d_{s-1}=s^2(K-1)$. For large $K$, $d_t\ge d$ by log concavity in $s-t$ and the endpoint bound $\binom{(K-1)s}s\ge(K-1)^s$. The only nonzero expectation is
\[
 -a/d\le\E_Y F_{s-1}\le-a/(2d),\qquad
 \Var_Y F_t\le 8a/(M d_t).
\]
The first assertion counts matched edges. For the second, distinct unordered products of independent coins are orthogonal, each occurs at most eight times, and at most $aMd_t$ ordered terms are nonzero. Taking $\epsilon=K^{-1/4}/16$ gives
\[
 \Prob_Y\left(\max_{t<s}|F_t-\E_YF_t|>\epsilon a/(sd)\right)
 \le \frac{8s^3d}{\epsilon^2 M a}=O\big(1/(r\sqrt K)\big)
\]
since $M\ge K^s$ and $\sup_{s\ge3}s^5 K^{3-s}$ is bounded for large $K$.

For a fixed table, the schedule-dependent part of $\E_A W_Y^2$ is twice the sum of $F_{x_{ij}}$ over all entries of all pairwise intersection matrices. Subtract $KF_0$ per row. There are at most $s$ nonempty cells per row, so on the high probability event just proved each row cost differs from its sign expectation by at most $2\epsilon a/d$. The only row type containing $s-1$ is $(s-1,1,0,\ldots,0)$ up to ordering. Its expected cost is lower by at least $a/(2d)$ than that of any other type, which preserves strict optimality. The column margins force the large cells into a permutation and the remaining ones into a derangement. Since all row optima are simultaneously attainable, on the intersection of this event with~\eqref{eq:shift} we have
\begin{equation}\label{eq:allmin}
 \calV=\cH_R,\qquad
 \Var_A W_Y=RKa+O_R\left(Ka/d+K^2\epsilon a/(sd)+1\right),\qquad
 \sigma_v/B\asymp_R\sqrt r/K.
\end{equation}
The variance estimate counts at most $\binom R2 K$ large cells, includes the same-round terms with intersection zero, and subtracts $(RK\bar Y)^2$. We take $r_0$ large.

\paragraph{Sensitivity to approximate minimization.}
Let $\calV_\eta=\{A:\sigma_A^2\le(1+\eta)\sigma_v^2\}$ within the full family. Each nonstandard row adds at least $2(a/(2d)-4\epsilon a/d)\ge a/(2d)$ to $\Var_A W_Y$ above the minimum, including the factor two for the two orientations. By~\eqref{eq:allmin}, $\min_A\Var_A W_Y\le2RKa$ for large $r_0,K$. Variance ratios are unchanged by passing to $D_A$. Thus the number of nonstandard rows for $A\in\calV_\eta$ is at most
\[
  4RK\eta d\ \le\ \tfrac12\binom R2 K
  \qquad\text{if}\qquad \eta\le (R-1)/(16d).
\]
Some pair of rounds then has at least half its rows standard, giving $\calV_\eta\subseteq\cG$. Conversely each row cost after subtracting $KF_0$ is $O(a/d)$, so $\max_A(\sigma_A^2/\sigma_v^2-1)=O_R(1/d)$. Any fixed positive allowance eventually admits every schedule on this particular table.

\subsection{Moving from parity to reversals}\label{app:lattice}

For a given assignment let $J$ count matched pairs selected in full. Their signs cancel. Since all folds are distinct, over the coins $W_Y$ is distributed as a sum $Z_{L'}$ of $L'=L-2J$ independent fair signs. The number of opportunities for a match is at most $\binom R2 K$, each with probability at most $1/d$. Thus $\E_A J=O_R(1)$, and $J^2\le RrJ$ gives
\[
       \E_A L'=\nu+O_R(1),\qquad \E_A(L'-\nu)^2=O_R(r).
\]
In particular $\Prob_A(L'<r)=O_R(1/r)$ since $\nu\ge1.96r$.

Write $\phi=\Phi'$ and $\bar\Phi=1-\Phi$. For $r\le j\le Rr$ and $0<h\le H\sqrt r$, $h$ even and $H$ fixed, we have
\[
 \Prob(Z_j\ge h)=\bar\Phi(h/\sqrt j)+
      \ind_{\{j\text{ even}\}}\phi(h/\sqrt j)/\sqrt j+O_H(1/r).
\]
Indeed, Stirling's formula gives $2^{-j}\binom j{(j+k)/2}=2\phi(k/\sqrt j)/\sqrt j+O_H(j^{-3/2})$ on the compatible lattice for $|k|\le h+1$. By symmetry the tail is $(1-\Prob(|Z_j|<h))/2$. Replace the central sum by a midpoint integral with mesh $2/\sqrt j$, incurring error $O_H(1/j)$. Its right endpoint is $(h-1)/\sqrt j$ for even $j$ and $h/\sqrt j$ for odd $j$, giving the positive sign. The first two derivatives of the smooth tail in $j$ are $O_H(1/r)$ and $O_H(1/r^2)$. The derivative of the smooth factor in the parity term is $O_H(r^{-3/2})$. Expand at $\nu$ and use the moment estimates on $L'$ and its parity equality with $L$. Discarding $L'<r$ costs $O_{R,H}(1/r)$, including the lost linear term. We obtain
\begin{equation}\label{eq:signmean}
 \E_Y p_A=\bar\Phi(h/\sqrt\nu)+
     \Prob_A(L\text{ even})\,\phi(h/\sqrt\nu)/\sqrt\nu+O_{R,H}(1/r).
\end{equation}
The same holds for $\calI_0$. By~\eqref{eq:parity} every $A\in\cG$ has a gap of at least $c_{R,H}/\sqrt r-O_{R,H}(1/r)$ in expectation over the coins.

\subsection{Choosing the same signs for all schedules}\label{app:read}

We will control \emph{all} schedules, including those admitted by a variance allowance. Encoding each position by its fold in each round gives at most $K^{RKs}$ possibilities.

For a fixed schedule, its risk is a weighted average of reversal indicators indexed by assignments. Each coin affects indicators of total weight at most $\gamma=2RK/M$, the sum of the inclusion probabilities for at most two sets. This is the weighted setting of read-$k$ tail inequalities \citep{readk}. For independent inputs, indicators $f_i$ with weights $w_i$ satisfying this constraint obey
\[
  \E\prod_i F_i^{w_i/\gamma}\le\prod_i(\E F_i)^{w_i/\gamma}
\]
for nonnegative $F_i$ depending on the same inputs as $f_i$. This follows by applying H\"older's inequality to one input at a time, adding a constant when the exponents sum to less than one. Use $F_i=\exp(t\gamma(f_i-\E f_i))$ and the bound $\log \E F_i\le t^2\gamma^2/8$, and optimize in $t$. This gives
\begin{equation}\label{eq:readrisk}
  \Prob_Y(|p_A-\E_Y p_A|>x)\le 2\exp(-x^2 M/(RK)).
\end{equation}
The bound also applies to $\calI_0$. For $x=\varepsilon/\sqrt r$ with $\varepsilon>0$ fixed, the exponent in absolute value is at least $c_{R,\varepsilon}K^{s-2}$. For $s\ge4$ this dominates $RKs\log K$ uniformly since $sK^{3-s}\le4/K$. For $s=3$ the exponent may be only of order $K$.

\subsection{Simultaneous concentration for triples}\label{app:three}

We sharpen the argument when $s=3$. The extra factor will come from changing two opposite signs together. Their effects on a threshold event nearly cancel if adjacent masses \emph{on the same parity lattice} are close.

\paragraph{Local exchanges.}
Join positions that ever share a fold. This graph has degree at most $2R$. Consider two centers with disjoint closed neighborhoods. Specify one neighbor of the first center to be red and all other positions in these neighborhoods neutral. Fill the positions uniformly without replacement subject to these roles. Call the exchange of the two center labels a hit if the two totals of incident scores $Y$ before and after the exchange differ by exactly two in absolute value. Up to renaming, the local configurations and the choice of red neighbor form a finite list depending only on $R$.

For each configuration, the mean hit probability over the coins is at least $b_R>0$ for large $K$. Only triples containing both the red neighbor and the first center contribute. There are between one and $R$ such triples. The active sets before and after the exchange are all different. The two centers are not neighbors and the incident folds of one center are distinct. Two of these sets can be matched only if they share a pair. Given one of them, among the $\Theta(K)$ possible neutral labels for the other at most one completes its match. With probability $1-O_R(1/K)$ all their signs are independent, in which case changing one sign and keeping the other corresponding signs gives a hit with probability bounded below.

Changing one active sign changes the hit fraction by at most $C_R/(rK^2)$ since a relevant triple is uniform among $\Theta(rK^2)$ one-red triples. There are $O(rK^2)$ coins, each affecting at most two entries. Bounded differences and a union bound over the finite list show that except with probability $C_R e^{-c_RrK^2}$ every fraction is at least $b_R/2$. Call these tables good. Changing at most $\zeta_R rK^2$ active signs of a good table leaves all fractions at least $b_R/4$ for some $\zeta_R>0$. Call a table with the latter bounds \emph{usable} if it still has signs on active triples and zeros elsewhere. Pairing need no longer hold.

\paragraph{A conditional bound on lattice masses.}
Fix a usable table and a legal schedule. Specify the labels at any $D\le D_R=6R+3$ positions, leaving a uniform bijection on the rest. Drop any fully specified folds chosen using only the revealed information. For the remaining sum $Z$, conditionally on each such specification, we claim
\begin{equation}\label{eq:twostep}
 \sup_z\Prob(Z=z)\le C_R/\sqrt r,\qquad
 \sup_z|\Prob(Z=z+2)-\Prob(Z=z)|\le C_R/r.
\end{equation}
Avoid the specified positions and their neighbors, then greedily choose centers, removing each radius-two ball. Degree at most $2R$ gives $\Theta_R(K)$ pairs of centers with all closed neighborhoods disjoint. A pair occupies at most $4R+2$ positions including neighbors. Designate a neighbor of the first center. Its chance to be red with every other position in this pair of neighborhoods neutral is at least $c_Rr/K$. Given that pattern, excluding the specified labels changes the unrestricted local law in total variation by at most $D_R/r+O_R(D_R/K)$, by the probability of drawing an excluded label. For large $r_0,K$ the conditional hit probability is therefore at least $b_R/8$.

Let $H_0$ count pairs with the pattern and a hit. Then $\E H_0\ge c'_Rr$. To compare two pairs, draw their neighborhoods independently from the remaining labels, without replacement within each pair. \emph{Before} imposing either pattern, the probability of a collision is at most $(4R+2)^2/(3K-D)$. Conditioning on no collision gives the true joint law. Thus joint success is at most the product of the two success probabilities divided by $1-O_R(1/K)$. Consequently $\Var H_0\le \E H_0+O_R((\E H_0)^2/K)$ and $\Prob(H_0<c''_Rr)=O_R(1/r)$.

Reveal everything except the order of the two labels within each center pair. Hits are invariant under these exchanges, the orders are independent fair choices, and a fold sees at most one center. After also revealing the orders of nonhits, $Z$ is a constant plus a sum of $H_0$ independent fair two-point variables of spacing two. Fourier inversion bounds each point mass by $(2\pi)^{-1}\int_{-\pi}^{\pi}|\cos t|^{H_0}\,dt$. The difference two units apart gains a factor $2|\sin t|$ in the integral. These bounds are $O((1+H_0)^{-1/2})$ and $O((1+H_0)^{-1})$. Averaging proves~\eqref{eq:twostep}.

\paragraph{Influence of a matched pair.}
Since a triple cannot be repeated, changing one entry $Y(S)$ from $-1$ to $+1$ changes the risk by exactly
\[
 \frac{RK}{M}\Prob_A\big(W_{\ne S}\in\{h-1,h\}\mid S\text{ selected}\big),
\]
where $W_{\ne S}$ omits its contribution. Conditional on selection, choose the slot uniformly, fill it by a random ordering of $S$ and permute the remaining labels. The first part of~\eqref{eq:twostep} bounds an unmatched coin's influence by $C_R K/(M\sqrt r)$.

For a matched pair $S,S'$ differing in like-colored labels $x,y$, change $(-,+)$ to $(+,+)$ and then to $(+,-)$. The two changes have opposite signs. We evaluate both conditional probabilities on the intermediate table, since in each case the changing entry is omitted. Use the same uniform slot for the two events and exchange $x,y$ globally. This bijection carries the assignment conditional on $S$ in that slot to the one conditional on $S'$ there.

Fix the two positions of $x,y$ and expose the labels of the slot and all folds meeting either position, at most $6R+3$ positions in all. Given this local information $\mathcal L$, the other positions still have a uniform assignment. Delete every fold touching the two positions. The two omitted sums then have the form $Z+a$ and $Z+a'$, with the \emph{same} remaining sum $Z$ and $\mathcal L$-measurable integer offsets. A changed fold has the same activity before and after the exchange, so its change is zero or $\pm2$. Hence $a'-a=2d'$ with $|d'|\le2R$. For a usable intermediate table, telescoping~\eqref{eq:twostep} gives
\[
 \sum_{z\in\{h-1,h\}}
 \left|\Prob(Z=z-a\mid\mathcal L)-\Prob(Z=z-a'\mid\mathcal L)\right|
 \le 2|d'|C_R/r .
\]
Average over the exposed labels and multiply by $RK/M$. This gives influence at most $C_RK/(Mr)$ for a matched coin.

\paragraph{Extending to all coin outcomes.}
Give matched and unmatched coins these respective influence bounds as weights in a Hamming distance $d_H$. Between good tables differing in at most $\zeta_R rK^2$ entries, change the differing coins one at a time. Even the intermediate $(+,+)$ tables differ from the starting table only on entries where the endpoints differ. They are therefore usable, although they need not satisfy the pairing rule. Summing the individual bounds gives a risk difference at most $d_H$. For greater distances at least $\zeta_R rK^2/2$ coins differ, so by increasing the constants the distance is at least one. Extend the risk from good tables to all tables by taking the infimum over good $Y'$ of $p_A(Y')+d_H(Y,Y')$, clipped to $[0,1]$. The extension equals the risk on good tables and its mean differs by at most the bad-table probability. The sum of squared weights is at most
\[
 C_R\left(rK^2\frac{K^2}{M^2r^2}+rK\frac{K^2}{M^2r}\right)\le C'_R/(rK^2).
\]
The bounded differences inequality therefore gives
$\Prob_Y(|p_A-\E_Yp_A|>\varepsilon/\sqrt r)\le C_{R,\varepsilon}e^{-c_{R,\varepsilon}K^2}$ for fixed $\varepsilon>0$. The same weights work for $\calI_0$. Summing over that mixture and at most $K^{3RK}$ schedules gives failure probability $o(1)$.

\subsection{Choosing the signal}\label{app:choice}

Write $w=K\rho_0$. Take $r$ the greatest even integer at most $\min\{\delta K/2,\max\{r_0,(1+w)^2\}\}$ and $h$ the smallest even integer at least $\max\{2Rw+1,\sqrt r\}$. For large $K$ and $w\le C\sqrt K$, $h\le H\sqrt r$ for an $H$ depending only on $C,R$. Fix the concentration tolerance $\varepsilon$ below a quarter of the leading coefficient in~\eqref{eq:parity} and~\eqref{eq:signmean}. Next choose $r_0$ even and large enough to absorb the $O_{R,H}(1/r)$ remainder and satisfy the earlier conditions. Finally take $K$ large. Fix one table on the intersection of the simultaneous concentration event with~\eqref{eq:shift}--\eqref{eq:allmin}. Every $A\in\cG$ then has risk above $p_{\calI_0}\ge p^*$ by at least $c_{C,R}/\sqrt r$. As $\sqrt r\asymp_{C,R}1+w$, this proves Lemma~\ref{lem:witness} for all of $\calV_\eta$ when $\eta\le(R-1)/(16d)$.

\paragraph{Upper bound with the same allowance.}
If $\sigma_v=0$ the admissible variances remain zero. Otherwise the derivative of $\Phi(-\mu/\sigma)$ with respect to $\log\sigma$ is $z\phi(z)\le1/\sqrt{2\pi e}$ for $z=\mu/\sigma$. The risk minimizer has standard deviation at least $\sigma_v$. Repeating the proof of Corollary~\ref{cor:price} for any member of $\calV_\eta$ therefore adds at most $\log(1+\eta)/(2\sqrt{2\pi e})$ to~\eqref{eq:price}. Under the stated allowance this is $O_R(1/K)$, proving both conclusions of Theorem~\ref{thm:boundary} with $\calV_\eta$ in~\eqref{eq:deltas}.

\section{Two Rounds Beyond the Central Range}\label{app:window}

This appendix and Appendix~\ref{app:rate} refine the risk comparison independently. Neither is needed for Theorems~\ref{thm:normal} and~\ref{thm:boundary}. Here we keep fold size arbitrary. In Appendix~\ref{app:rate} we specialize the size to identify a limiting rate at a fixed relative lead.

\begin{theorem}[Two-round moderate deviations]\label{thm:moderate}
For $R=2$, $s\ge3$, all schedules with distinct folds and any fixed $C_0>0$, uniformly for $1\le w_0=K\rho_0^2\le C_0 K^{1/11}$,
\begin{equation}\label{eq:mod}
    U_-\asymp_{C_0} U_+ \asymp_{C_0} K^{-1/2}e^{-4w_0}.
\end{equation}
The upper bound holds on each table with $w=K\rho^2$ in this range, using $w$ in place of $w_0$.
\end{theorem}

The exponent $1/11$ describes a sufficient range of the proof. We do not claim a change of behavior at its endpoint. A comparison of two normal tails up to separate errors of order $(1+w)e^{-4w}/\sqrt K$ would lose the factor $1+w$. To avoid this loss we keep a skewness correction in both tails and show that the schedule-dependent part can be absorbed by the increase in variance.

\subsection{A common conditional experiment}\label{app:shared}

Use the perfect matching layers in Appendix~\ref{app:layerinitial}. The layer sets $\mathcal G$ have the same law for any schedule. Couple a variance minimizer $v$ and a competitor $a$ by using the same sets and generating their assignments separately within layers. As in Appendix~\ref{app:projection} let $W=2K(D_A-\mu)/B$, $X=K\beta$. Conditional on these sets every path draws one label independently from each layer, so $A_0=\E[W\mid\mathcal G]$ is common. Write $S=-(W-A_0)$, $d=2K\rho=2\sqrt{Kw}$, $N=\E[S^2\mid\mathcal G]$, $\kappa=\E[S^3\mid\mathcal G]$. We compare the conditional tails at $S>d+A_0$.

In this appendix path expansions use the product law \emph{given} the layer sets. Decompose $-f$ by writing identity as average plus centering in each independent coordinate. Remove the constant and one-coordinate terms and call the residual $g^\circ=\sum_{|H|\ge2}g_H$. Each $g_H$ reads $H$ and has zero mean in each of its arguments. The removed centered terms sum to zero on each side (one round) and $S$ is the sum of the residuals. All fixed moments of $g^\circ$ are bounded uniformly, since the removed one-coordinate terms on a single path are independent, centered and bounded with variance sum at most $1/4$. Put
\[
 u_H=\E[g_H^2\mid\mathcal G],\quad b=\sum_{|H|\ge2}u_H\le1/4,\quad n_0=2Kb,\quad
 P=\sum_{ij}\sum_{\substack{|H|\ge2\\H\subseteq J_{ij}}}u_H,\qquad 0\le P\le Kb.
\]
Here $J_{ij}$ is the set of layers where left path $i$ and right path $j$ meet. With $\gamma=-1/(K-1)$ the correlation multiplier on support $H$ for two paths is $\gamma^k$ if they differ in $k$ positions of $H$. For a given path, at most two opposite paths have $k=1$ (one of the first two positions must agree), and all other noncoincident terms have $k\ge2$. Summing the absolute corrections gives
\begin{equation}\label{eq:condvar}
              N=n_0+2P+O(b).
\end{equation}
The quantities $b,n_0$ are common. The nonnegative $P$ can depend on the schedule.

For a variance minimizer, $\E P_v\le C\beta$. Indeed, by~\eqref{eq:spectral} one round's residual sum has variance $K\beta+O(\beta)$. Conditioning two independent rounds on no repeated fold costs a factor $1+O(1/K)$ in a second moment and gives a legal mixture. Thus $\E N_v\le\tau_v^2\le2K\beta+O(\beta)$. To see that $\E b\ge\beta-O(\beta/K)$, decompose $h$ instead, writing $c_H$ for all conditional squared norms, including the constant. The higher degrees are unchanged in squared norm. Draw two paths, retaining the first input independently in each layer with probability $z$ and otherwise redrawing from that layer. The product average is
\[
 \sum_H z^{|H|}\E c_H=\E C_Q,\qquad
 C_q=\langle h,P_q h\rangle,\quad Q\sim{\rm Bin}\big(s,z+(1-z)/K\big).
\]
At $z=1/K$,~\eqref{eq:spectral} bounds this by $C\beta/K^2$. The omitted constant and first degrees thus have expected total at most $C\beta/K$. Substitute in~\eqref{eq:condvar}.

\paragraph{Exceptional layer sets.}
Let $L=\max(w,\log K)$ and fix $D>10$. We show that outside an event of probability $O(e^{-DL})$,
\begin{equation}\label{eq:typical}
                |A_0|\le d/L,\qquad N_v\le (1/2+1/L)K.
\end{equation}
For the first inequality, split each layer into corresponding groups of sizes $b_j\in[b_*,2b_*]$, where $b_*=\lceil C_D L^3/w\rceil$. In group $j$, let $Y_j$ be $b_j$ times the average of $h$ on a transversal taking one person independently from each layer within that group. Then $A_0=2\E[\sum_jY_j\mid\mathcal G]$. The $Y_j$ are centered. Two independent transversals in a group meet on a $\mathrm{Bin}(s,1/b_j)$ number of coordinates, so~\eqref{eq:spectral} gives $\E Y_j^2\le C$. Also
\[
 |Y_j|\le 2b_*+\left|\sum_{\text{people in group }j}a_i\right|.
\]
The latter sum samples $sb_j$ labels without replacement. The elementary symmetric mean bound from Appendix~\ref{app:hmoment}, $|a_i|\le2$ and $\sum a_i^2\le2K$ give exponential moments at most $e^{C b_*t^2}$ for $|t|\le c$. Thus $\Prob(|Y_j|>x)\le C e^{-cx}$ for $x>C_1b_*$. Using the second moment below this cutoff and integrating the tail above it gives $\E|Y_j|^k\le k!C^k b_*^{k-2}$ for $k\ge2$. Jensen and the disjoint-position product inequality on the original permutation give $\log\E e^{tA_0}\le CKt^2/b_*$ for $|t|\le c/b_*$. Take $t=b_*d/(2CLK)$ with either sign. Then $|t|b_*=O_D(L^5/(\sqrt K w^{3/2}))=o(1)$ and the exponent in absolute value is at least $c b_* w/L^2$. Choose $C_D$ large.

For the variance bound put $0<\alpha<1$. In each left row choose intersection cells independently with probability $\alpha$, then color the chosen layers independently red or blue. Average the energy on supports contained in the selected union and meeting both colors. Summed over rows, this average $G$ satisfies
\[
       \alpha P_v/2\le G\le \alpha P_v+\alpha^2 K/4.
\]
A support within one cell contributes with probability between $\alpha/2$ and $\alpha$. A split support needs at least two cells. To concentrate $G$, let $M(D')$ be the mean product of two $f$ values with inputs identical on $D'$ and independently sampled elsewhere given $\mathcal G$. For color sets $A,B'$ the desired sum is $M(A\cup B')-M(A)-M(B')+M(\varnothing)$ by orthogonality. Forcing the inputs outside $D'$ to differ changes each mean by at most $1/(K-1)$ by the multipliers above. Realize the modified products on the actual permutation using row $i$ and the next row cyclically for the differing inputs, averaging only the colors and selections. The resulting sum $Z$ of $K$ terms bounded by four satisfies $|\E[Z\mid\mathcal G]-G|\le4K/(K-1)$. Each position enters at most two terms. The product inequality with weight $1/4$ and Jensen give a centered exponential moment bound $e^{CKt^2}$ for $\E[Z\mid\mathcal G]$. Set $\alpha=\eta$. On $P_v>\eta K$ this conditional expectation exceeds its mean by at least $\eta^2 K/4-C\eta-8K/(K-1)$ since $\E P_v\le C$. Consequently $\Prob(P_v>\eta K)\le e^{-c\eta^4K}$ when $\eta^2 K$ is large. Taking $\eta=1/(4L)$ in~\eqref{eq:condvar} proves~\eqref{eq:typical}, as $K/L^4\gg L$.

\subsection{Comparing the third moments}\label{app:skew}

Now condition on $\mathcal G$. Write $S=U+V$ for the left and right residual sums and put $\kappa_0=\E U^3+\E V^3$. This is common to both schedules. We will also show $|\kappa|+|\kappa_0|\le CK$ in Appendix~\ref{app:momentcost}. Here we prove, for every $\epsilon>0$,
\begin{equation}\label{eq:skew}
 |\kappa-\kappa_0|\le C_\epsilon K^\epsilon(1+\sqrt{KP}+P).
\end{equation}
Fix one right path $j$ with labels $Z$. The sets $A_i=J_{ij}$ partition the layers. Let $X_i$ be the left inputs, $p_j=\sum_i\sum_{H\subseteq A_i,\,|H|\ge2}u_H$ and $m_i=\E[g^\circ(X_i)\mid Z]$. Conditional on $Z$, the remaining labels in each layer are still assigned without replacement. Then
\[
 m_i=\sum_{|H|\ge2}\gamma^{|H\setminus A_i|}g_H(Z),\qquad
 \E\Big(\sum_i m_i\Big)^2+\sum_i\E m_i^2\le C(p_j+K^{-2}).
\]
For a given support at most one row contains it and at most two miss exactly one coordinate, giving the bound by orthogonality. Expand $(g^\circ)^2$ in the same way and pair with $g^\circ(Z)$, which has no terms of orders zero and one. Contained supports contribute at most $C\sqrt{p_j}$ by the fourth moment, and the other coefficient sums are $O(1/K)$. Thus
\begin{equation}\label{eq:mixedmain}
 \left|\E g^\circ(Z)\sum_i g^\circ(X_i)^2\right|\le C(\sqrt{p_j}+1/K).
\end{equation}

We need to control the sum of off-diagonal conditional covariances $\mathcal C(Z)$. Use common auxiliary coordinates $Y_l$, independent given $Z$, uniform on the labels of layer $l$ other than $Z_l$. Decompose each left residual on this product space, setting coordinates of $A_i$ to $Z$. Call its nonconstant components $d_{i,D}$, zero if $D$ meets $A_i$. Norms inside the following identity are over $Y$ given $Z$. Two unfixed rows use distinct images in each common free layer. Hence
\[
 \mathcal C(Z)=\sum_{D\ne\varnothing}\left(-\frac1{K-2}\right)^{|D|}
 \left(\|\textstyle\sum_i d_{i,D}\|^2-\textstyle\sum_i\|d_{i,D}\|^2\right).
\]
Terms of size at least three are $O(1/K)$ in $L^1$ by $\sum_{i,D}\E\|d_{i,D}\|^2\le Kb$. We show that what remains is a constant up to an $O(1/K)$ error in $L^1$.

For $D\subseteq H$ form $B_{H,D}$ from $g_H$ by evaluating on $Z$ off $D$ and applying $\operatorname{ev}_{Y_l}-\gamma\operatorname{ev}_{Z_l}$ on each coordinate in $D$. For $D\cap A_i=\varnothing$,
\[
 d_{i,D}=\sum_{H\supseteq D}\gamma^{|H\setminus(A_i\cup D)|} B_{H,D}.
\]
The $B_{H,D}$ for distinct $H$ are orthogonal under the joint law of $(Z,Y)$ by centering in a differing coordinate. Conditional projection gives $\E\|B_{H,D}\|^2\le u_H$. For $m=1,2$, $h=|H|>m$ and $t_i=|H\setminus A_i|$, the Euclidean norm over $D\subset H$ of size $m$ of the sums over $i$ of absolute coefficients is at most
\[
             \sum_{i:t_i\ge m}\binom{t_i}m^{1/2}|\gamma|^{t_i-m}\le C.
\]
The $t_i=h$ terms are bounded using $K|\gamma|\le2$ and $h\ge m+1$. Among the at most $h$ remaining rows, at most one has $t_i<h/2$, and the rest give at most $h^{1+m/2}|\gamma|^{\max(0,h/2-m)}$.

For $m=1$ both squared norms summed over supports therefore have expectation $O(b)$ before the $1/(K-2)$ factor. For $m=2$ the subtracted term contributes $O(1/K)$. The coefficient for $H=D$ differs from $K$ by at most two. Thus
$\E\sum_{|D|=2}\|\sum_i d_{i,D}-K B_{D,D}\|^2\le C b$.
Cauchy--Schwarz on the difference of squares gives
\[
 \E\left|\mathcal C(Z)-\frac{K^2}{(K-2)^2}\sum_{|D|=2}\|B_{D,D}\|^2\right|\le C/K.
\]
Replacing each squared norm by $u_D$ costs $O(u_D/K)$ in $L^1$. Indeed, the conditional projection removes mean square at most $2\gamma^2 u_D$ on average by conditioning out one coordinate at a time. Before projection the two-coordinate conditional density relative to independent uniform inputs is $(K/(K-1))^2$ on the two permitted coordinates and zero otherwise. At each fixed input its mean absolute deviation from one over $Z$ is $2[1-(1-1/K)^2]$. This proves the asserted approximation by a constant.

Expand $\E[U^2\mid Z]$ into the diagonal sum, $(\sum_i m_i)^2-\sum_i m_i^2$ and $\mathcal C(Z)$. Multiply by $g^\circ(Z)$ and average. The constant drops out. Use~\eqref{eq:mixedmain} for the first term. On $|g^\circ(Z)|\le K^\epsilon$ use the $L^1$ estimates for the rest. On the complement each term has norm at most $CK^2$ in $L^2$, whereas the truncated residual has $L^2$ norm $O_\epsilon(K^{-4})$ by sufficiently high fixed moments. We get
$|\E U^2g^\circ(Z)|\le C_\epsilon K^\epsilon(\sqrt{p_j}+p_j+1/K)$.
Sum using $\sum_jp_j=P$, exchange left and right, and expand $(U+V)^3$ to obtain~\eqref{eq:skew}.

\subsection{One layer under complex weights}\label{app:complexone}

Here and through Appendix~\ref{app:tailcomparison} expectations within a layer calculation still condition on $\mathcal G$. We need an expansion that is accurate relative to an exponentially small tail. Its remainders must be proportional to the energy in a layer, since $s$ is unbounded.

First take a matrix $(b_{ix})$ with zero row means and entries of modulus at most four, real. Write $Y=\sum_i b_{i,\pi(i)}$ for a uniform permutation of $K$ columns, $\bar b_x=K^{-1}\sum_i b_{ix}$, $b^*_{ix}=b_{ix}-\bar b_x$, $e_i=K^{-1}\sum_x b_{ix}^2$, $E_b=\sum_i e_i$. Expansion by coincident indices using the zero row and column sums of $b^*$ gives
\[
 v=\E Y^2=\frac{\sum_{ix}(b^*_{ix})^2}{K-1},\qquad
 c_3=\E Y^3=\frac{K\sum_{ix}(b^*_{ix})^3}{(K-1)(K-2)},\qquad |c_3|\le C v.
\]
For the cubic identity the coefficients of the sum of cubes for one, two and three distinct rows are respectively $1/K$, $3/[K(K-1)]$, $4/[K(K-1)(K-2)]$.

Let $m(z)=\E e^{zY}$. For an absolute $z_0>0$ and $|z|\le z_0$ we will use
\begin{align}
 \log m(z)&=z^2v/2+z^3c_3/6+O(|z|^4 E_b),\label{eq:logone}\\
 D_I(z)=\frac{\E[e^{zY}\mid\pi|_I]}{m(z)}
 &=1+z\E[Y\mid\pi|_I]+z^2R_I(z),\qquad
 |R_I|\le C,\quad \E|R_I|^2\le C\Big(\sum_{i\in I}e_i+E_b/K\Big), \label{eq:ratio}
\end{align}
where $I$ is any set of one or two rows and $\E R_I=0$.

The nonvanishing of permanents near the all-ones matrix is classical \citep[Theorem~1.3]{permanent}. We include the weaker estimate needed for the marginal ratios. Choose $2z_0$ so entries of $(e^{zb_{ix}})$ differ from one by at most $1/100$ throughout that disk. In any square matrix of this kind the permanent is nonzero and changing one row or column within the disk changes its ratio to the original by at most $1/10$ from one. Induct on the order, starting with the empty permanent one. Expand along the changed row. The minors differ by at most one column after reordering. Divide by one minor. Each resulting ratio is within $1/10$ of one, so the sum has modulus at least the order times $0.9-0.011$ and the change has modulus at most the order times $0.022$. Transpose for columns. In particular, under normalized complex weights, a specified row has a specified image with weight of modulus at most $C/K$. Apply the same estimate in minors for any bounded number of specified images, with a constant depending only on that number.

For two lists $u,v$ of distinct images on $I$, move $u$ to $v$ by at most two image swaps. Conditional permutations correspond bijectively. First specify the rows holding the other images involved, so that the change of $Y$ is constant on each subevent. The marginal bound just proved and $|e^w-1|\le|w|e^{|w|}$ give
\[
 |D_I(z;u)-D_I(z;v)|\le C|z|\sum_{x\in u\cup v}
       \left(\sum_{i\in I}|b_{ix}|+K^{-1}\sum_h|b_{hx}|\right).
\]
This step bounds the weight of each subevent before taking absolute values. Averaging the square on independent uniform lists gives $\|D_I-1\|_2^2\le C|z|^2(\sum_{i\in I} e_i+E_b/K)$. Cauchy's estimate on $|z|=2z_0$ gives~\eqref{eq:ratio}, including the pointwise estimate. Similarly
\[
 |(\log m)'(z)|=\left|\sum_i\E b_{i,\pi(i)}(D_{\{i\}}-1)\right|
 \le C|z|\sum_i \sqrt{e_i(e_i+E_b/K)}\le C'|z|E_b .
\]
Use the branch vanishing at zero and apply Cauchy's estimate again for~\eqref{eq:logone}.

\subsection{The cost of retaining the third term}\label{app:momentcost}

Reveal entire layers, with expectation $\E_l$ conditional on layers through $l$, in addition to the fixed sets. Denote the Doob differences of $g^\circ$ on a path $v$ by $d_{v,l}(x)$, and the realized differences by $D_{v,l}$. They are bounded by two, centered in the current label and centered over past inputs at each fixed label. The last property follows from removing one-coordinate projections. The current layer matches left $i$ with right $k_l(i)$. Its total increment $Y_l$ has matrix
$b_{ix,l}=d_{i,l}(x)+d_{k_l(i),l}(x)$.
The left and right indices always denote separate paths even if numbered alike. Write $v_l,c_l$ for its conditional second and third moments. In this appendix we use unscaled energies
\[
 B_i=\sum_l\|d_{i,l}\|^2,\quad C_i=\sum_l\|d_{k_l(i),l}\|^2,\quad
 H_{ij}=\sum_{l:k_l(i)=j}\langle d_{i,l},d_{j,l}\rangle,\qquad
 \mathcal B=\sum_l E_{b_l}\le 2\sum_v B_v,
\]
with symmetric definitions on the right. Norms of functions of a label are under the uniform law in that layer. Put
\[
 Q=K\sum_l\|\bar b_{\cdot,l}\|^2,\quad
 F=\frac K{K-1}\left(\sum_v B_v+2\sum_{ij}H_{ij}\right),\quad
 V_*=\sum_l v_l=F-\frac K{K-1}Q,\quad C_3=\sum_l c_l.
\]
Thus $\E V_*=N$. In this subsection take $\log K\le p\le C_*K^{1/11}$ for any fixed $C_*$. Bounds are uniform in $\mathcal G$, $s$ and the schedule, and the starting value of $K$ may depend on $C_*$. We can increase that fixed multiple when invoking an earlier estimate at $2p$ or $4p$. We indicate separately where fixed orders suffice.

\paragraph{Energy estimates.}
As in Appendix~\ref{app:coarse}, $\E B_v^k\le k!C^k b$ by successive conditioning. For fixed $i$, sum the $k$th moments of $B_{j,J_{ij}}=\sum_{l\in J_{ij}}\|d_{j,l}\|^2$ over $j$. Each is bounded by $\E[B_{j,J_{ij}} B_j^{k-1}]$, whose sum is $\E B_v^k$ by identical path marginals and the partition of the layers. Equation~\eqref{eq:read} gives $\E e^{c C_i}\le e^{Cb}$ and likewise on the other side. The same reasoning and Cauchy--Schwarz give $\E e^{t\mathcal B}\le e^{Ct Kb}$ for $0\le t\le c$. For $L_v=(B_v+C_v)/2$ we have
\[
 \|\sum_v L_v^2\|_p\le Cp(Kb+p),\qquad
 \sum_j|H_{ij}|\le L_i,\qquad \sum_i|H_{ij}|\le L_j .
\]
For the first inequality use $\sum L_v^2\le(\sum L_v)^{1-1/(2p)}(\sum L_v^{2p+1})^{1/(2p)}$, H\"older, the factorial moment bounds and $\|\sum L_v\|_{2p}\le C(Kb+p)$ from~\eqref{eq:bern}.

Here~\eqref{eq:select} holds with an absolute constant in place of $Cp$. To see this, color the right paths independently in four colors. Call the two smallest groups $A,B'$ and their complement $C'$. In each layer any permutation $h$ of the right indices is $u^{-1}vw$ with $u,w$ fixing $A$ pointwise and $v$ fixing $B'$ pointwise. Choose $u$ to move $h(A)\setminus A$ into $C'$, extend $(uh)|_A$ to $v$ and put $w=v^{-1}uh$. This works since $|C'|\ge |A|$. For a fixed product of permutations fixing $A$, the $L^p$ difference in any function $Z$ before and after composition is at most $2\|(1-P_A)Z\|_p$, by invariance of $P_A Z$. Apply this to the three factors. Average first over independent uniform $h$ in the layers, then over the coloring, bounding the two group norms by the sum over all four. Jensen gives
\begin{equation}\label{eq:sharpselect}
       \|Z-\E Z\|_p\le16\|(1-P_J)Z\|_{p,\pi,J}.
\end{equation}

Consequently $\|\sum_{ij}(H_{ij}-\E H_{ij})\|_p\le Cp\sqrt{K+p}$. In the selector identity of Appendix~\ref{app:coarse} the error from sampling columns has norm at most $C\sqrt p\|(\sum_j L_j^2)^{1/2}\|_p$. For the selected part condition on selected columns, truncate each remaining row sum at $\sqrt{K+p}$ and apply~\eqref{eq:bern} using the conditional average of $\sum_i L_i^2$ as variance bound. The discarded part is bounded before centering by $\sum_i L_i^2/\sqrt{K+p}$. Both estimates have the stated order.

For $Q$, take a fixed projection of the direct sum of the $d_{v,l}$ on one side. For each vertex the projected scalar $Z_v$ is centered with common $4p$ norm $d_0$. Truncation at $\sqrt K d_0$ and~\eqref{eq:bern} give $\|\sum Z_v\|_{2p}\le Cp\sqrt K d_0$, since each discarded term has $2p$ norm at most $d_0/\sqrt K$. Integrate over an independent standard Gaussian projection as in~\eqref{eq:hilbert}, using $\|\sqrt{B_v}\|_{4p}\le C\sqrt p$. Summing the two sides and squaring after division by $\sqrt K$ proves $\|Q\|_p\le Cp^3$. In particular
\begin{equation}\label{eq:vig}
 \|V_*-N\|_p\le Cp\sqrt K,\qquad
 \|C_3-\E C_3\|_p\le Cp^{3/2}\sqrt K,\qquad
 \kappa=\E C_3+3\E[S V_*],\qquad |\kappa|+|\kappa_0|\le CK.
\end{equation}
For the second estimate, omitting the column means in the cubic formula costs at most $C(\sqrt{\mathcal B Q}+Q)$. Group the remaining terms by path pairs. Their absolute row and column sums are bounded by $C L_v$. The argument just given for $H_{ij}$ applies. The third identity follows by expanding a martingale cube. For the last estimate use $|C_3|\le C V_*$ and Cauchy--Schwarz with the first bound at $p=2$, where the energy estimates hold as well. The same proof with just one side gives the bound on $\kappa_0$.

\paragraph{Two projection estimates.}
Let $\psi_{i,l}$ be bounded complex martingale differences, indexed by at most $K^2$ choices of $i$, with $\E\exp(c\sum_l\E_{l-1}|\psi_{i,l}|^2)\le C$. Deterministic deletions and bounded deterministic multipliers are allowed. For terminal values $T_i$ and $p\ge\log K$,
\begin{equation}\label{eq:dual}
 \left\|\sum_{i,l}\E_{l-1}(T_i\psi_{i,l})\right\|_p
       \le C p^2\|\textstyle\sum_i|T_i|\|_{2p}.
\end{equation}
Indeed every transform of a single difference sequence by predictable coefficients bounded by one in modulus has a uniformly bounded exponential moment at a small positive multiple of its absolute value. This follows by applying the conditional quadratic exponential bound to bounded centered real differences, multiplying the resulting supermartingale factors and using Cauchy--Schwarz with the assumed exponential moment. Apply to both signs of the real and imaginary parts. Test the left side against $H$ with $\|H\|_{p'}\le1$, $p'=p/(p-1)$. By conditioning and duality it suffices to bound
$\|\max_i|\sum_l(\E_{l-1}H)\psi_{i,l}|\|_{q'}$ for $q'=2p/(2p-1)$. For $u\ge1$ discard coefficients larger than $u^{1-\delta}$ in modulus, $\delta=1/(4p)$. Doob's weak inequality bounds the probability of a change by $u^{-(1-\delta)p'}$. For the truncated maximum the chance of exceeding $C_*p u$ is at most $CK^2\exp(-cC_* p u^\delta)\le C u^{-4}$ by $u^\delta\ge1+\delta\log u$ and sufficiently large $C_*$. Since $(1-\delta)p'-q'\ge1/(5p)$, integration gives the required $O(p^2)$ bound.

For any Hilbert-valued $Z$ and $\Delta_l Z=\E_l Z-\E_{l-1}Z$,
\begin{equation}\label{eq:predsquare}
 \|\textstyle\sum_l\E_{l-1}\|\Delta_l Z\|^2\|_p
         \le p\,\|\|Z\|\|_{2p}^2.
\end{equation}
Let $A_l$ be the partial sum inside the norm. In $A_s^p\le p\sum_l A_l^{p-1}(A_l-A_{l-1})$ take expectations. The increment can be replaced by $\|\E_l Z\|^2-\|\E_{l-1}Z\|^2$. Summation by parts with increasing weights leaves at most $p\E A_s^{p-1}\|Z\|^2$, giving~\eqref{eq:predsquare}.

We also use the following conditional version of the row estimate. For $K$ functions on disjoint remaining rows with unconditional $2p$ norms at most $M_0$, the sum after conditional centering has unconditional $p$ norm at most $C\sqrt{pK}M_0$. Truncate at $\sqrt{K/p}M_0$, apply~\eqref{eq:bern} using the sum of conditional second moments, and take norms. Each discarded term has $p$ norm at most $\sqrt{p/K}M_0$. This argument allows conditioning on an arbitrary deterministic subset of opposite paths.

\paragraph{The covariance of the variance term with a layer.}
Use $F=\sum_{ij}T_{ij}$ with $T_{ij}=K[2H_{ij}+\ind_{\{i=j\}}(B_i+B_j)]/(K-1)$, where equality here refers to the numbering of opposite sides. Absolute row and column sums have $2p$ norms at most $Cp$. We prove
\begin{equation}\label{eq:gammabound}
 \Gamma=\sum_l\E_{l-1}[F Y_l],\qquad
 \E\Gamma=\E[SF],\qquad
 \|\Gamma-\E\Gamma\|_p\le C p^{7/2}\sqrt K .
\end{equation}
For $T_{ij}$ condition at layer $l$ on the images $x_r$ at the distinct rows $I=\{i,k_l^{-1}(j)\}$, $a=|I|$. Later layers are independent. The conditional mean of $Y_l$, suppressing the layer index, equals
\begin{equation}\label{eq:twoimages}
  \sum_{r\in I}b_{r,x_r}-\frac K{K-a}\sum_{r\in I}\bar b_{x_r}
       +\frac1{K-a}\sum_{r,t\in I}b_{r,x_t}.
\end{equation}
Each unobserved row has mean the negative sum on used images divided by $K-a$, which gives both correction terms. Replace $K/(K-a)$ by one and drop the final sum. The error times $K$ is a bounded martingale difference with conditional second moment at most $C(\sum_{r\in I}e_{r,l}+E_{b_l}/K)$. Summing these bounds over layers costs at most $C(B_i+C_i+B_j+C_j+\mathcal B/K)$, with bounded exponential moment. Thus~\eqref{eq:dual} applied to all $T_{ij}$ makes the total error $O(p^3)$ in $L^p$ after division by $K$.

For the column means sum separately over each of the two paths, subtracting duplicates when $k_l(i)=j$. Put $T_{i*}=\sum_j T_{ij}$ and $Z_i=(T_{ij})_j$. The left contribution has absolute value at most
\[
       \sqrt Q\,\big(\sum_{i,l}\E_{l-1}|\Delta_l T_{i*}|^2\big)^{1/2},
\]
by centering the column mean and using Cauchy--Schwarz. For duplicates replace $T_{i*}$ by the vector $Z_i$ in this bound, since only one deterministic component is used per layer. Equation~\eqref{eq:predsquare} gives $O(p^3\sqrt K)$ in $L^p$ for each contribution, including the right side.

The first sum of~\eqref{eq:twoimages} contains the increments $D_{i,l}$ and $D_{j,l}$ once each. The term $\sum_l\E_{l-1}[T_{ij}D_{i,l}]$ reads just paths $i,j$. By~\eqref{eq:dual}, sums on each fixed row or column with any deterministic selection of terms have $2p$ norm $O(p^3)$. Apply the selector argument preceding~\eqref{eq:vig} with~\eqref{eq:sharpselect}. Sampling error uses the column square sum and factor $C\sqrt p$. For selected columns condition on them, using the conditional row estimate just proved. Both terms are $O(p^{7/2}\sqrt K)$ after centering. The same reasoning applies to $D_{j,l}$.

When the two rows in $I$ differ, an extra opposite path contributes. For one orientation write
\[
 S_{jk}=\sum_{i,l:k_l(i)=k}\E_{l-1}[T_{ij}D_{k,l}],\qquad j\ne k,\qquad S_{jj}=0.
\]
Each summand reads left $i$ and right $j,k$. The following bounds justify using selectors on \emph{both} right paths.
\begin{enumerate}
\item For fixed $j$ and deterministic $|a_k|\le1$, $\|\sum_k a_k S_{jk}\|_{2p}\le Cp^3$ by~\eqref{eq:dual} on column $j$. The predictable energy for index $i$ is bounded by $C_i$. For fixed $i$ the sum of its contributions over any deterministic subset of $(j,k)$ obeys the same bound.
\item For $S_{*k}=\sum_j S_{jk}$, Cauchy--Schwarz gives
$|S_{*k}|^2\le B_k\sum_l\E_{l-1}|\Delta_l(T_{i*}-T_{ik})|^2$ with $i=k_l^{-1}(k)$ in each term. Sum over $k$ and take out $\max_k B_k$. The remaining sum is bounded by twice the sum over $i$ of the predictable energies for $T_{i*}$ and $Z_i$. By~\eqref{eq:predsquare} this has $p$ norm at most $CKp^3$. Since $\|\max_k B_k\|_p\le CpK^{1/p}\le C'p$, the $L^p$ norm of the square root of the column sum of squares is at most $Cp^2\sqrt K$.
\item For independent selectors $\delta_j$ of mean $\theta=1/4$,
$\|\sum_{jk}(\delta_j\delta_k-\theta^2)S_{jk}\|_p\le Cp^{7/2}\sqrt K$.
The linear terms follow from the first two bounds. For the quadratic term independently color the right vertices with two fair colors. Retain first-color to second-color pairs and multiply their average by four. Fix the colors, paths and second-color indicators. The independent centered first-color sum costs $C\sqrt p$ times the row square norm. Apply the first bound with the fixed second-color coefficients, then integrate those indicators and colors. This uses only one factor $\sqrt p$.
\end{enumerate}
\paragraph{Centering after selecting both right paths.}
Keep the layer sets $\mathcal G$ fixed. Let $J=\{j:\delta_j=1\}$, $Z=\sum_{j\ne k} S_{jk}$ and $Z_J=\sum_{j,k\in J}S_{jk}$. Since $S_{jj}=0$, the selection probability is $\theta^2$ for every contributing pair. Write $E_J=Z_J-\theta^2 Z$ and let $P_J$ denote conditional expectation given $J$ and the labels on its paths. Then
\[
 \theta^2(1-P_J)Z=(1-P_J)Z_J-(1-P_J)E_J .
\]
The second term costs at most $2\|E_J\|_p$ in the joint norm over permutations and selectors, controlled by item 3. We bound the first in two stages.

First fix the \emph{indices} in $J$, keeping all path values random. Write $Z_J=\sum_i U_i$, where
\[
 U_i=\sum_{j\in J}\sum_{l:\,k_l(i)\in J\setminus\{j\}}
             \E_{l-1}[T_{ij}D_{k_l(i),l}] .
\]
Fix only the indices $J$. The restrictions on $l$ are deterministic, and each difference sequence has predictable energy at most $C_i$. Thus~\eqref{eq:dual} at $2p$ gives $\|U_i\|_{2p}\le Cp^2\|\sum_j|T_{ij}|\|_{4p}\le Cp^3$ by the row energy estimates.

Now expose the selected labels. The inner expectation integrates the current and future inputs of $i,j,k_l(i)$, leaving only the unused positions of left row $i$ random in $U_i$. These sets are disjoint as $i$ varies, with uniform permutations of the remaining labels in each layer. Apply the conditional row bound following~\eqref{eq:predsquare} to $U_i-P_JU_i$ and integrate over the exposed labels. This gives $\|(1-P_J)Z_J\|_{p,\pi}\le Cp^{7/2}\sqrt K$ without requiring the moment estimate on $U_i$ at every label history. Average over $J$, apply~\eqref{eq:sharpselect} and interchange the rounds for the other orientation to prove~\eqref{eq:gammabound}.

\subsection{Expansion with the real exponential weight}\label{app:transform}

All expectations below use the original uniform orderings conditional on $\mathcal G$. The constants may depend on the window constant $C_0$ and the fixed frequency cutoffs, uniformly in the fold size and the schedule. We track the \emph{real} exponential factor separately because the next step divides by that factor when comparing small tails. A bound in terms of $|z|$ in the exponent could grow too quickly as the imaginary part increases. For fixed constants in the ranges below, $z\in\mathbb C$ and $a=\operatorname{Re}z$, we have
\begin{align}
 \left|\E e^{zS}- e^{z^2N/2}(1+z^3\kappa/6)\right|
     &\le C e^{a^2N/2}\eta_K,\label{eq:lowfreq}\\
 \eta_K&=
 \begin{cases}
  L^5/K & w\ge\log K,\quad |z|\le C\sqrt{L/K},\\
  K^{-3/4}& w<\log K,\quad |z|\le C L^2/\sqrt K,\quad a^2N\le C L.
 \end{cases}\nn
\end{align}
In both cases $1\le w\le C_0K^{1/11}$. We give the details because absolute errors under a complex tilt alone do not suffice.

For small real $t$, $\log\E e^{tS}\le Ct^2N$. In fact, on each side the $K$ residuals read disjoint positions and $\E|g^\circ|^k\le k!C^k b$ for $k\ge2$. To see the latter, the sum of removed single-coordinate projections is a sum of bounded, centered, independent variables with total variance at most $1/4$. Stop this sum on first reaching magnitude ten. On a hit its overshoot is at most one, and the conditional remaining sum has bounded exponential moments and probability at least $15/16$ of magnitude at most eight. Since the centered original score has magnitude at most one, the hit probability is $O(b)$. The proof in Appendix~\ref{app:hmoment} now applies. Use~\eqref{eq:read} within each side and Cauchy--Schwarz between sides, and recall $Kb\le C N$ from~\eqref{eq:condvar}.

Define $m_l(z)=\E_{l-1}e^{zY_l}$ and $D(z)=\prod_l e^{zY_l}/m_l(z)$. Its partial products are a complex martingale of mean one. For real $a$, $0\le D(a)\le e^{aS}$, so $\|D(a)\|_2\le e^{CL}$. Interpolate with its unit first norm to get $\|D(a)\|_{p/(p-1)}\le C$ at $p=\lceil 2L\rceil$. By~\eqref{eq:logone},
$|D(z)|\le e^{aS+C|z|^2\mathcal B}$, hence $\|D(z)\|_2\le\exp(C L_*)$ for $L_*=L$ in the first case and $L_*=L^4$ in the second. Here we used the exponential moment of $\mathcal B$ and Cauchy--Schwarz.

Keep $p=\lceil2L\rceil$ for the tilt errors. Choose $D'$ large after the frequency cutoffs. Apply~\eqref{eq:vig} at $q=\lceil D'L_*\rceil$, enlarging $C_*$ to cover $q,4p$ since $L_*\in\{w,(\log K)^4\}$. Markov's inequality and the exponential bound for $\mathcal B$ give $\mathcal B\le CK$ and $|V_*-N|\le C_{D'}L_*\sqrt K$ except with probability $O(e^{-D'L_*})$. On this event
\[
 R(z)=\sum_l\log m_l(z)-z^2 N/2
       =z^2(V_*-N)/2+z^3 C_3/6+O(|z|^4\mathcal B)
\]
has modulus at most $C L^2/\sqrt K$ in the first case and $C L^8/\sqrt K$ in the second, since $|C_3|\le C V_*$. The same estimates hold at $a$. Therefore
$|e^{z^2N/2}D(z)|\le C e^{a^2N/2} D(a)$ on this event. For the variables $T$ below the fourth norms are at most polynomial in $K$, so H\"older and the exceptional probability give
\begin{equation}\label{eq:tiltedchange}
 |e^{z^2N/2}\E D(z)T|\le C e^{a^2N/2}\|T\|_p+O(K^{-10}).
\end{equation}
Expand $e^{R(z)}$ to first order on the good event. Its quadratic error and the fourth-order layer remainders after division by $e^{a^2N/2}$ total $O(L^4/K)$ or $O(L^{16}/K)$, respectively, since $\E D(a)=1$. Restore the full-space linear terms using the same exceptional bound, and control the discarded part of $e^{zS}$ by its second norm. The expansion becomes
\[
 e^{z^2N/2}\left[1+\frac{z^2}2\E D(z)(V_*-N)+\frac{z^3}6\E D(z)C_3\right]
\]
up to the stated errors.

In the quadratic term replace $V_*-N$ by $F-\E F$ using~\eqref{eq:tiltedchange} and $\|Q\|_p\le Cp^3$. Write $D_l(z)$ for the partial product through layer $l$, starting from $D_0(z)=1$. For one term $T_{ij}$ fix the past and condition on the images in $I=I(i,j,l)$ from~\eqref{eq:twoimages}. The current input of $T_{ij}$ uses only these images, and its later inputs are independent of the rest of the current permutation. Thus integrating the future layers and then the unused part of this layer gives
\[
 \E[(D_l-D_{l-1})T_{ij}]
   =\E\left[D_{l-1}\E_{l-1}\{T_{ij}(D_I(z)-1)\}\right],
\]
where $D_I(z)$ is the one-layer marginal ratio in~\eqref{eq:ratio}. Its linear term uses $\E[Y_l\mid\text{past},\pi|_I]$, which gives $\E_{l-1}(T_{ij}Y_l)$ upon multiplication and averaging by the same independence. Both coefficients inside the resulting outer expectation are measurable with respect to the past. We can therefore replace $D_{l-1}$ there by $D(z)$ by the martingale property. Telescoping gives exactly
\[
 \E D(z)(F-\E F)=z\E D(z)\Gamma+z^2\E D(z)T_z,\quad
 T_z=\sum_{ij,l}\E_{l-1}[T_{ij}R_{I(i,j,l)}(z)] .
\]
The bound in~\eqref{eq:ratio} summed over layers has the same exponential moment control as the error in~\eqref{eq:twoimages}. By~\eqref{eq:dual}, $\|T_z\|_p\le CK p^3$. Replace $\Gamma,C_3$ by their original expectations using~\eqref{eq:tiltedchange},~\eqref{eq:gammabound} and~\eqref{eq:vig}. Since $\|Q\|_2\le C$, $\E\Gamma=\E[S V_*]+O(\sqrt K)$. The errors in these replacements after division by $e^{a^2N/2}$ are bounded by
\[
 C\left(|z|^2p^3+|z|^3p^{7/2}\sqrt K+|z|^4 Kp^3\right)+O(K^{-10}).
\]
This is $O(L^5/K)$ in the first case and $O(K^{-3/4})$ in the second, where $L=\log K$. The surviving cubic coefficient is $\kappa/6$ by~\eqref{eq:vig}, proving~\eqref{eq:lowfreq}.

\subsection{From transforms to two conditional tails}\label{app:tailcomparison}

We return to the coupled schedules. Write $d'=d+A_0$ and $y=d'/\sqrt N$ for either one. By the moment bound in Appendix~\ref{app:hmoment} and the permutation product inequality,
$\log \E e^{-tW}\le Ct^2 X$ for $|t|\le c$ under the original uniform assignment. Thus if $X\le c_1 K w/L$, optimizing $t$ gives a reversal probability at most $\exp[-c\min(d^2/X,d)]\le e^{-DL}$, by taking $c_1$ small. Zero variance is immediate. Likewise given~\eqref{eq:typical}, if $n_0\le c_2 K w/L$, use $N_v\le2n_0+C$ and the real exponential estimate for $S$ to bound the conditional risk of the variance minimizer alone by $e^{-DL}$. For an upper bound on the difference, this suffices. Thus we work with
\begin{equation}\label{eq:freqregime}
 X\ge c K w/L,\qquad c K w/L\le n_0,N_a,N_v\le C K,\qquad
 c\sqrt w\le y\le C\sqrt L,\qquad |A_0|\le d/L,\qquad N_v\le(1/2+1/L)K.
\end{equation}

\paragraph{Away from zero frequency.}
For each schedule use the switches of Appendix~\ref{app:switches} with one group on the perfect matching layers. The proof there only requires order $s$ layers, at most one slot per fold in each, and $K$ sufficiently large. Write $D_*=\sum_j\alpha_j^2$ on a switch orbit. Since $\Prob(D_*<cX)\le e^{-c'X}$, the conditional probability is at most $e^{-c'X/2}$ except on a set of layer sets of probability $e^{-c'X/2}$. For the two schedules together this exceptional probability is $O(e^{-DL})$.

Set the real tilt to $a_*=y/\sqrt N$. We measure frequency on the standardized scale $t=u\sqrt N$. Choose $t_0=C_5\sqrt L$ when $w\ge\log K$ and $t_0=C_5 L$ otherwise. Below $t_0$ we will use~\eqref{eq:lowfreq}. Above it the swaps must absorb both the tilt and the contribution of the exceptional orbits. Taking $C_5$ large enough, for $t_0\le |u|\sqrt N\le\sqrt N/8$ we have
\begin{equation}\label{eq:highfreq}
 e^{-y^2/2}\left|\E[e^{(a_*+iu)S}\mid\mathcal G]\right|\le C e^{-DL}.
\end{equation}
Indeed, on the orbit write $S=L_+(\epsilon)+L_-(\eta)+\sum_j\alpha_j\epsilon_j\eta_j$ with $L_+$ the conditional average given the first signs and $L_-$ the conditional average given the second signs minus the orbit mean. For $z=a_*+iu$ the two entries of each diagonalized operator are $\cosh(z\alpha_j)$ and $\sinh(z\alpha_j)$. Their squared moduli are respectively $\cos^2(u\alpha_j)+\sinh^2(a_*\alpha_j)$ and $\sin^2(u\alpha_j)+\sinh^2(a_*\alpha_j)$. Since $|u\alpha_j|\le1/2$ the product of norms is bounded by $\exp[(-cu^2+C a_*^2)D_*]$. The two outside functions cost a factor
$(\E_{\rm orb} e^{2a_*L_+}\E_{\rm orb}e^{2a_*L_-})^{1/2}$,
whose conditional second norm is at most $e^{C y^2}$ by Jensen, Cauchy--Schwarz and the real exponential estimate for $S$ at fixed multiples of $\pm a_*$. Choosing $C_5$ large absorbs $C a_*^2$ into $cu^2/2$. Average over orbits to get at most $e^{C y^2}(e^{-c u^2 X}+e^{-c'X/4})$. In~\eqref{eq:freqregime}, $X/N$ is bounded below by a constant or by $c/L$ in the two respective cases. This proves~\eqref{eq:highfreq}.

\paragraph{Tilting and inversion.}
Let $U=S/\sqrt N$ and $\alpha=\kappa/(6N^{3/2})$. Compare the positive measure $e^{yv-y^2/2}\,d\Prob_U(v)$ with the signed measure of density
\[
                 e^{yv-y^2/2}\phi(v)[1+\alpha(v^3-3v)].
\]
Their transforms are $e^{-y^2/2}\E e^{(y+it)U}$ and $e^{iyt-t^2/2}[1+\alpha(y+it)^3]$. For $|t|\le t_0$ their difference $D(t)$ is $O(\eta_K)$ by~\eqref{eq:lowfreq}, since $z=(y+it)/\sqrt N$ lies in the indicated range. For $|t|\le1$ the same bound holds on a complex circle of radius $L^{-1/2}$ in $t$ about each point. The change in real exponential weight is bounded by $e^{C(1+y)/\sqrt L}$. Cauchy's estimate gives $|D'(t)|\le C\sqrt L\,\eta_K$ there on the real axis.

Match total masses by adding $D(0)$ times the normal law of mean $y$ and variance one to the signed measure. Its density stays bounded as $|\alpha|(1+y^3)=o(1)$. The new transform difference $\widetilde D$ vanishes at zero. Splitting the integral at $1,t_0$ and applying the derivative estimate, the direct estimate and~\eqref{eq:highfreq}, respectively, gives, for $T=\sqrt N/8$,
\[
 \int_{-T}^T|\widetilde D(t)/t|\,dt
 \le C\big[(\sqrt L+\log(e+L))\eta_K+e^{-DL}\log K\big]=O_{C_0}(K^{-1/2}).
\]
The mass correction has transform derivative $O(\sqrt L\,\eta_K)$ on $[-1,1]$. Beyond $t_0$ the Gaussian polynomial is $O(e^{-DL})$ for large $C_5$. The leading cost $\sqrt L\,\eta_K$ equals $L^{11/2}/K$ for $w\ge\log K$ and $\sqrt{\log K}\,K^{-3/4}$ otherwise. Both are $O_{C_0}(K^{-1/2})$ for $w\le C_0 K^{1/11}$, explaining the endpoint.

The cumulative difference $H$ is integrable, and the kernel in Appendix~\ref{app:fourier} gives $\|H*k_T\|_\infty\le C/\sqrt K$. Positivity of the first measure and bounded density of the second imply $H(x+v)\ge H(x)-Cv$ and $H(x-v)\le H(x)+Cv$ for $v\ge0$. Smooth at $x\pm a/T$ for a fixed $a$ with one-sided kernel tail below $1/4$. As in Appendix~\ref{app:fourier}, the remaining tail term can be absorbed, giving $\|H\|_\infty\le C(K^{-1/2}+T^{-1})$. Undo the mass correction and integrate $\ind_{\{v>y\}}e^{-y(v-y)}$, whose total variation is at most two. Multiplying by $e^{-y^2/2}$ and integrating the Gaussian cubic term by parts gives
\begin{equation}\label{eq:skewtail}
 \Prob(U>y\mid\mathcal G)=\bar\Phi(y)+
     \frac{\kappa}{6N^{3/2}}(y^2-1)\phi(y)+O_{C_0}(e^{-y^2/2}/\sqrt N).
\end{equation}
Left limits give the same estimate with a closed endpoint.

\subsection{Subtracting the two tails}

The two conditional tails share the threshold $d'$ and the baseline cubic term $\kappa_0$. We first compare them as functions of variance with that cubic term fixed. We then pay for the difference from $\kappa_0$ only when the actual variances are close. A larger increase in variance makes the competing Gaussian tail large enough to absorb the correction. On the common layer sets define
\[
 y(u)=d'/\sqrt u,\qquad
 H(u)=\bar\Phi(y(u))+\frac{\kappa_0}{6u^{3/2}}(y(u)^2-1)\phi(y(u)).
\]
Over $cK w/L\le u\le CK$ the first derivative of the leading term is $y(u)\phi(y(u))/(2u)>0$. The derivative of the correction divided by it is at most $C K u^{-3/2}(1+y(u)^4)/y(u)=o(1)$ in modulus. Indeed for $w<\log K$ the numerator costs only powers of $\log K$ after extracting $K^{-1/2}$, and otherwise $L=w\le C_0K^{1/11}$. Hence $H$ increases. For $u\le(1/2+2/L)K$ and fixed $j\ge0$,
\[
 (K/u)^j\phi(y(u))\le C_j e^{-4w},\qquad
 |H'(u)|\le C\sqrt L\,e^{-4w}/K
\]
in this interval. The exponent is at most $-2(1-1/L)^2w K/u$, and $w/L\le1$.

If $P\le K^{3/4}$ then $N\le(1/2+2/L)K$ by~\eqref{eq:condvar}. In~\eqref{eq:skew} take $\epsilon=1/40$. The difference in cubic moments is $O(K^{9/10})$, so replacing $\kappa$ by $\kappa_0$ in~\eqref{eq:skewtail} costs at most $C L K^{-3/5}e^{-4w}\le C K^{-1/2}e^{-4w}$. The remainder obeys the same final bound using $j=1/2$. For a minimizer use $|N_v-n_0|\le 2P_v+C$ and the derivative bound. When $P_v>K^{3/4}$,~\eqref{eq:typical} still permits the direct upper bound $C e^{-4w}$ from~\eqref{eq:skewtail}. Thus in the retained region
\[
 p_v(\mathcal G)\le H(n_0)+C e^{-4w}
      [K^{-1/2}+(1+P_v)\sqrt L/K+\ind_{\{P_v>K^{3/4}\}}].
\]

For the competitor, if $P_a\le K^{3/4}$, monotonicity and $N_a\ge n_0-C$ give $p_a(\mathcal G)\ge H(n_0)-C K^{-1/2}e^{-4w}$. Otherwise $N_a\ge n_0+K^{3/4}$. On $[N_a-K^{3/4},N_a]$ the change in $y(u)^2$ is $O(L^2 K^{-1/4})=o(1)$. Integration gives an increase in the Gaussian tail from $n_0$ to $N_a$ of at least $cK^{-1/4}\phi(y(N_a))$. The two cubic corrections and the error together cost at most $C L^{5/2}K^{-1/2}\phi(y(N_a))$, which this increase absorbs. Thus $p_a(\mathcal G)\ge H(n_0)$ in this case.

Integrating the difference uses $\E P_v\le C$ and $\Prob(P_v>K^{3/4})\le C K^{-3/4}$. All exceptional sets and discarded positive differences cost $O(e^{-DL})$. This proves the single-table upper bound of Theorem~\ref{thm:moderate}. For the supremum apply it with window constant $4C_0+2$ to all actual $w$ up to $(4C_0+2)K^{1/11}$. Above this use $p_v\le e^{-w}$. Both give the desired bound at $w_0$.

\subsection{A matching construction when the tail is small}\label{app:saturation}

Return to the colors of Appendix~\ref{app:parity}, taking $R=2$ and $r=2\lfloor\sqrt K/2\rfloor$. Reverse the definition of activity. Only a fold with odd red count and no green label is now inactive. This preserves parity of the total. Use $L'$ for the active count \emph{before} matched cancellations in this subsection, and $\nu=\E L'$. Then
\[
   2K-2r\le L'\le 2K,\qquad \nu=2K-O(\sqrt K),\qquad
   \Var L'=O(\sqrt K).
\]
Equation~\eqref{eq:parity} still holds with $L'$ in place of $L$. Take a maximal matching along $(s-1)$-faces for all $s\ge3$ and use the sign rule of Appendix~\ref{app:force} with $h=2\lceil 2K\rho_0\rceil+2$. The active fraction now tends to one. The uncovered fraction is still at most $1/(Ks-s+1)$ by maximality. The mean and $F_t$ estimates in that appendix give, with probability tending to one,
\[
  \rho_0<\rho\le\rho_0+1/K,\qquad \calV=\cH_2,\qquad
  \Var_A W_Y=2K(1+o(1)).
\]

\paragraph{A local tail recurrence.}
For the sum $Z_m$ of independent fair signs put
$b_j=\Prob(Z_{2j}=h)$, $F_j=\Prob(Z_{2j}\ge h)-b_j/2$, $D_j=F_j-F_{j-1}$. Adding one sign and taking ratios of binomial coefficients gives
\begin{align*}
 \Prob(Z_m\ge h)&=F_{\lfloor m/2\rfloor}+
    \tfrac12\ind_{\{m\text{ even}\}} b_{\lfloor m/2\rfloor},\\
 D_j&=\frac h{4j}b_j,\qquad
 \frac{b_{j+1}}{b_j}=\frac{(2j+2)(2j+1)}{(2j+2)^2-h^2},\qquad
 D_{j+1}-D_j=D_j\,\frac{h^2-6j-4}{(2j+2)^2-h^2},
\end{align*}
using the ratios only on attainable points. Let $j_0=\lfloor\nu/2\rfloor$, $b_*=b_{j_0}$ and $u=h/K$. Stirling's formula gives
\[
 \log b_*=-\tfrac12\log K-h^2/(4j_0)+O(1+h^4/K^3),\qquad
 b_*\asymp_{C_0}K^{-1/2}e^{-4w_0}.
\]
Replacing $j_0$ by $K$ costs $O(h^2/K^{3/2})$ and $h$ by $4K\rho_0$ costs $O((h+1)/K)$ in the exponent. Both are bounded. For $|j-j_0|\le2\sqrt K$, the ratios differ from one by $O(u^2)$ and $u^2\sqrt K=O(1)$. Hence $b_j\asymp b_*$,
$|b_j-b_*|\le Cb_*u^2|j-j_0|$, $|D_j|\le Cb_*u$ and $|D_{j+1}-D_j|\le Cb_*u^3$.
For $k=\lfloor L'/2\rfloor-j_0$ we have $\E k=O(1)$, $\E k^2=O(\sqrt K)$. Expand $F_{j_0+k}$ around $j_0$ with linear term $D_{j_0}k$ and remainder bounded by $C b_* u^3(k^2+|k|)$. Thus
\begin{equation}\label{eq:idealtail}
 \E_A\Prob(Z_{L'}\ge h\mid L')=
 F_{j_0}+\tfrac12 b_*\Prob_A(L'\text{ even})+
 O\big(b_*(u+u^3\sqrt K+u^2 K^{1/4})\big).
\end{equation}
The error is $o(b_*)$ uniformly. This calculation holds for every legal schedule, hence directly for their mixture $\calI_0$.

With $J$ fully selected matched pairs, the actual sign sum has $m=L'-2J$ terms, $\E_A J=O(1)$. On $J\le K/4$, $\lfloor m/2\rfloor\ge K/2$ for large $K$. On the entire interval from this index to $K$, $b_j$ is nondecreasing since $h^2\ge16K$, and is at most $C b_*$. The recurrence bounds the tail change by $C J b_* u$ without changing parity. All tails for $m\le2K$ are bounded by $C b_*/u$, since $F_j$ increases and the successive mass ratio in the even upper tail at $2K$ is at most $(2K-h)/(2K+h+2)$. The contribution of $J>K/4$ is therefore $O(b_*/(Ku))=o(b_*)$. It follows that both full and truncated mean risks agree with~\eqref{eq:idealtail} within $o(b_*)$, where the truncation counts only $J\le K/4$.

\paragraph{Relative concentration over all minimizers.}
Let $P_A(Y)$ be the truncated risk. Equation~\eqref{eq:readrisk} alone is inadequate when $b_*$ is exponentially small. For a polynomial of independent signs $\omega_i$, writing $\chi_I=\prod_{i\in I}\omega_i$, use the even-integer case of Boolean hypercontractivity \citep{odonnell},
\[
 \Big\|\sum_I c_I\chi_I\Big\|_p^2\le\sum_I(p-1)^{|I|}c_I^2.
\]
Indeed for $p=2k$ the one-sign bound follows from $\binom{2k}{2j}\le\binom kj(2k-1)^j$ by expansion. Induct on the signs by the $L^k$ triangle inequality.

At each retained assignment there are $m\asymp K$ surviving independent coins. Reorienting them makes the event symmetric. Its probability is at most $P_0=\min(1,C b_*/u)$ with $\log(1/P_0)\le C h^2/K$. Each degree-$j$ coefficient of its indicator, $j\ge1$, is at most
\[
                      P_0[C(u^2+j/K)]^{j/2}
\]
in absolute value. To see this, sum all $\binom mj$ reoriented coefficients, use H\"older and the displayed hypercontractive bound on the sum of monomials, and divide by $\binom mj$. Take the smallest even $p\ge\max(2,2\log(1/P_0)/j)$ and use $\binom mj\ge(m/j)^j$.

Draw two assignments independently from the schedule or mixture. Let $J'$ count coins read by both. Given the first, a shared coin requires hitting one of at most $4K$ specified sets. In the second assignment the marginal of each round is uniform, so $\E J'\le8K^2/M=O(1/K)$. The chance that $l$ prescribed slots in one round all hit is at most
$(4K)^l(s!)^l/(Ks)_{sl}\le[4K(e/K)^s]^l\le(C/K^2)^l$
by the geometric mean of the largest $sl$ factors of $(Ks)!$. If $H_i$ counts hits in round $i$, then $\E(1+y)^{H_i}\le e^{Cy/K}$ for $y\ge0$. Use $J'\le H_1+H_2$ and Cauchy--Schwarz to get $\E(1+y)^{J'}\le e^{C(2y+y^2)/K}$. Taking $y=\sqrt{Kj}$ gives $\E\binom{J'}j\le(C/\sqrt{Kj})^j$.

Coefficients of $P_A$ are averages of assignment coefficients. Squaring them involves only coins read by both assignments. With $p=2\lceil\sqrt K\log K\rceil$, hypercontractivity yields
\[
 \frac{\|P_A-\E_Y P_A\|_p^2}{b_*^2}
 \le C u^{-2}\sum_{j=1}^{2K}[Cp(u^2+j/K)]^j\E\binom{J'}j
 \le K^{-1/2+o(1)}.
\]
The first term is $O(p/K)$. For $j\ge2$ the base inside the power after combining the bounds is at most $C\log K(u^2+j/K)/\sqrt j=O(\log K/\sqrt K)$ since $K^{-1}\le u^2\le C K^{-1/2}$. Its first two factors times $u^{-2}$ are at most $C(j+1)\log^2 K/\sqrt K$. Sum the remaining geometric bound.

Markov's inequality at $K^{-1/8} b_*$ gives failure probability at most $\exp(-c\sqrt K\log^2 K)$. In $\cH_2$ only the cycle lengths of the derangement distinguish schedules up to relabeling. Their number is at most $(K+1)^{2\lceil\sqrt K\rceil+1}$ by recording small multiplicities and large lengths separately. Thus all these estimates hold simultaneously, including for $\calI_0$. Its discarded nonnegative risk has expectation $o(b_*)$ and is $o(b_*)$ with probability tending to one by Markov's inequality. For minimizers only the retained lower bound is needed. Intersect with the variance and mean events and fix the signs. Equations~\eqref{eq:parity} and~\eqref{eq:idealtail} give $\Delta_-\ge(\delta/14-o(1))b_*$. This proves Theorem~\ref{thm:moderate}.

\section{An Exact Exponential Rate at a Fixed Lead}\label{app:rate}

The last refinement addresses a different order of limits. Fix the relative lead and specialize to $s=6K$. This size admits both equal intersections and half-fold intersections without rounding. All optimization in this appendix is within the indicated candidate family, including when the half-fold cap is imposed.

For $0<r<1$ define
\begin{align}
 I(r)&=\min_{0<q\le1-r}\KL(q+r\|q),\label{eq:vajda}\\
 \KL(p\|q)&=p\log(p/q)+(1-p)\log((1-p)/(1-q)).\nn
\end{align}
Logs are natural and endpoint terms use continuous extension. This binary relative entropy optimization is classical in the study of sharp divergence inequalities \citep{reid}. The question here is whether a schedule minimizing variance attains the corresponding rate under sampling without replacement.

\begin{theorem}[Best variance minimizer at a fixed lead]\label{thm:rate}
For $R=2$, $s=6K$, $r\in(0,1)$ fixed, in each of the full distinct-fold family and the family with overlap at most $s/2$,
\[
      \lim_{K\to\infty}-\frac1K\log U_-(K,6K,2,r)=2I(r).
\]
The same limit holds when the supremum requires $\rho=r$ exactly.
\end{theorem}

The proof selects a deterministic variance minimizer before participants are assigned. It need not control other minimizers. Appendix~\ref{app:short} gives an example where this distinction changes the exponent. We prove a logarithmic limit here, with no claim about a general prefactor.

\subsection{Reduction to rearranging a minimum-cost row}\label{app:rowrate}

Put $Y(T)=(\max g-g(T))/B\in[0,1]$, $q=\E Y$ for a uniform test set, $f_0=Y-q$. A reversal at $\rho\ge r$ requires the total of $Y$ over the $2K$ slots to exceed $2K(q+r)$. Let $q^\circ$ minimize~\eqref{eq:vajda}. It is interior because the objective diverges at zero and its left derivative tends to positive infinity at $1-r$. Stationarity gives
\[
 t=\log\frac{(q^\circ+r)(1-q^\circ)}{q^\circ(1-q^\circ-r)}
   =\frac r{q^\circ(1-q^\circ)}.
\]
The convex function $q\mapsto t(q+r)-\log(1-q+qe^t)$ is stationary at $q^\circ$, with value $I(r)$. The chord inequality gives
\[
 e^{tY}\le(1-q+qe^t)b(T),\qquad b(T)=1+\frac{e^t-1}{1-q+qe^t}\,f_0(T),\quad e^{-t}\le b\le e^t,\quad \E b=1 .
\]
By exponential Markov it suffices to find a variance minimizer $X$ with
\begin{equation}\label{eq:prodgoal}
               \log \E_X \prod_{i=1}^{2K} b(T_i)\le o(K).
\end{equation}
Here $X$ denotes an intersection matrix and the expectation uses the original uniform assignment.

Decompose $f_0=f_1+z$ into the additive part and its residual as in Appendix~\ref{app:spectrum}. Define $\gamma(a)$ as the mean product of two $z$ values at intersection $a$. The schedule-dependent variance term is proportional to $\sum_{ij}\gamma(x_{ij})$. Choose a minimizing integer row multiset $x_1\ge\cdots\ge x_K\ge0$ subject to its sum $s$ and the cap. Cyclic shifts attain the row minimum simultaneously and give the column margins. Thus any rearrangement with these row multisets and the correct column margins minimizes variance. We treat the cases $x_1/s\to0$ and $x_1/s\to p>0$ along subsequences.

\subsection{Entropy of small disjoint position sets}\label{app:entropy}

Write $D(\nu\|\mu)$ for relative entropy of distributions on finite spaces. We use its chain rule and convexity, obtained respectively by factoring the likelihood ratio and applying Jensen to $x\log x$. For probability vectors $a,u$ with $a\le C u$,
\begin{equation}\label{eq:chi}
 D(a\|u)\le \|a-u\|_u^2:=\sum_{i:u_i>0}(a_i-u_i)^2/u_i\le2C D(a\|u).
\end{equation}
These follow from $\log x\le x-1$ and $x\log x-x+1\ge(x-1)^2/(2C)$ on $[0,C]$.

Let $\mu_0$ be uniform on permutations of $N$ labels and let a positive law $\nu$ have probability ratios bounded by $C$ under any transposition. Partition positions into disjoint groups, each of fraction at most $p$. For group $B'$ let $H_{B'}$ be the entropy of its unordered label set relative to the uniform set law. Then
\begin{equation}\label{eq:groupsentropy}
       D(\nu\|\mu_0)\ge(1-C' p^{1/3})\sum_{B'}H_{B'},
\end{equation}
where $C'$ depends only on $C$.

Reveal the labels in independent random position order. For a specified group first disclose only the binary word of group memberships of that order. For each fixed word, the labels observed have relative entropy exactly $H_{B'}$, since the two parts are shuffled independently after choosing the set. Let $A_{B'}$ be the expected sum of the chain-rule contributions at the group's own steps. Revealing the actual position order as well can only increase each expected contribution by convexity, as the reference next label is still uniform among the remaining ones. Each step is charged once, so $\sum A_{B'}\le D(\nu\|\mu_0)$.

With $k$ positions remaining and $m$ in the group, let $\pi_i$ be the posterior probability of remaining label $i$ belonging to the group. The suffix of the word provides no information on membership beyond the counts. If $0<m<k$, the next label given an inside or outside step has law $a_i=\pi_i/m$ or $b_i=(1-\pi_i)/(k-m)$. For the remaining uniform law $u$, a swap of unobserved labels gives $a\le C u$. Since $b-u=-m(a-u)/(k-m)$,~\eqref{eq:chi} implies
$D(b\|u)\le2C(m/(k-m))^2D(a\|u)$.
Averaging over the next bit, when $m/k\le h\le1/2$ the outside cost is at most $4Ch$ times the inside cost, with zero outside cost at $m=0$.

For $m/k>h$ fix the word. The expected cost at a step cannot exceed $H_{B'}$, the sum for that word. Over words, for $j=\lceil hk\rceil$ the chance of this event is at most $\E\binom mj\le\binom kj p^j\le(ep/h)^j$. Summing over $k$ costs at most $C_1p/h^2$ when $ep/h\le1/2$. Hence $H_{B'}-A_{B'}\le4Ch A_{B'}+C_1pH_{B'}/h^2$. Choose $h=p^{1/3}$ for small $p$, and enlarge the constant otherwise. This proves~\eqref{eq:groupsentropy}.

\subsection{A product bound for dispersed cells}\label{app:smallcell}

Set $P=X/s$, $\delta=\max P_{ij}$ and $\eta=\|P-\mathbf1\mathbf1^\top/K\|_{\rm op}$. In this subsection we show that~\eqref{eq:prodgoal} holds whenever $\eta=o(1)$, which implies $\delta\le\eta+1/K=o(1)$. We allow different factors $b_v$ at different slots, all with mean one and within $[e^{-t},e^t]$.

First consider a law $\nu^\circ$ invariant under permutations within each row, with bounded transposition ratios and $D(\nu^\circ\|\mu_0)\le CK$. If $\bar\nu_j$ is its unordered column marginal and $U$ the uniform fold law, then for $\delta\le1/2$,
\begin{equation}\label{eq:columns}
 \sum_j D(\bar\nu_j\|U)\le C'K\left(\eta^2+\delta^2+\frac{\log(2s)}s\right).
\end{equation}
To prove this, after revealing labels at any fixed positions leaving $h_i\ge\lfloor s/2\rfloor$ unobserved in each row, write $H=\sum_i h_i$, $p_i$ for the conditional law of a remaining position in row $i$, and $u$ for the uniform remaining label law. Then
\[
        u=\sum_i(h_i/H)p_i,\qquad \E\sum_i\|p_i-u\|_u^2\le C'K/s .
\]
Indeed the conditional law still has bounded swap ratios, hence $p_i\le Cu$. Apply~\eqref{eq:groupsentropy} to singleton groups on the unobserved positions and average the conditional entropy, bounded by the initial entropy by the chain rule. Now use~\eqref{eq:chi}.

Reveal column $j$ in uniform random order. Its ordered labels alone have entropy relative to uniform equal to $D(\bar\nu_j\|U)$. Revealing earlier positions can only increase the expected step cost. Keep the next position hidden. With $k$ target positions left, $m_i$ in row $i$, put $v_i=m_i/k$, so $h_i=s-x_{ij}+m_i$. The next label has law $\sum_i v_i p_i$.

\paragraph{Supplementary exposure.}
For this step only, retain $h_*=\lfloor s/2\rfloor$ of the remaining positions in each row and expose the rest. Choose these positions from the position prefix alone, without labels or the unseen order. Let $E$ be the union of positions exposed in both stages, $r_i$ a retained position in row $i$, and $\E_-$ expectation given the original history. Extend all vectors by zero off their supports. Row symmetry gives $p'_i=\mathcal L_{\nu^\circ}(\pi(r_i)\mid\pi|_E)$ and iterated expectation gives $\E_-p_i'=p_i$. The uniform law on the remaining labels is $u'=K^{-1}\sum_i p_i'$ since retained counts agree. Set $\bar p=K^{-1}\sum_i p_i=\E_-u'$. Since $u=\sum_i(h_i/H)p_i$ and $|h_i/H-1/K|\le C\delta/K$, Cauchy--Schwarz gives
\[
 \|\bar p-u\|_u^2\le (C\delta^2/K)\sum_i\|p_i-u\|_u^2.
\]
For the other part use $\sum_i v_i(p_i-\bar p)=\E_-\sum_i v_i(p_i'-u')$. The squared norm is convex and $u'/u=H/(Kh_*)\le3$ on the support of $u'$. Splitting the difference at $\bar p$ and using~\eqref{eq:chi} yields
\[
 D\left(\sum_i v_i p_i\middle\|u\right)\le
 6\E_-\left\|\sum_i v_i(p_i'-u')\right\|_{u'}^2+
     \frac{C\delta^2}{K}\sum_i\|p_i-u\|_u^2 .
\]
This bounds the original mixture. A supplementary position could be next in the unseen order, so we do not recompute the next-label law after this exposure.

\paragraph{Common marginal law.}
Let $\mathcal P$ record the position prefix and the supplementary positions, with no labels. Given $\pi|_E$, the split of $E$ between the two stages no longer matters for $p'_i,u'$. A rowwise permutation carries any retained configuration to any other, transporting exposed labels with it. Invariance of $\nu^\circ$ therefore gives $W=((p_i'-u')_{i=1}^K,u')$ the same marginal law $\Lambda$ for every fixed $\mathcal P$, across columns and steps. Thus for integrable $\Psi$,
\[
 \E_{\mathcal P,\,\mathrm{labels}}\Psi(v(\mathcal P),W)
   =\E_{\mathcal P}\int \Psi(v(\mathcal P),w)\,d\Lambda(w).
\]
Equality of laws holds after integrating over the exposed labels. Conditional vectors at particular label histories can differ.

We may now hold $w=((w_i)_i,u')$ fixed inside the integral. The $k$ remaining target positions form a uniform sample without replacement from the column, so $v_i$ is the sampled fraction from row $i$. The sample-mean variance formula gives
\[
  \E_v\|\textstyle\sum_i v_i w_i\|_{u'}^2\le
   \|\textstyle\sum_i P_{ij} w_i\|_{u'}^2+k^{-1}\sum_i P_{ij}\|w_i\|_{u'}^2.
\]
Sum over columns. Since $\sum_i w_i=0$, the first term costs at most $\eta^2\sum_i\|w_i\|_{u'}^2$ by the operator norm of $P-\mathbf1\mathbf1^\top/K$. The second costs $k^{-1}\sum_i\|w_i\|_{u'}^2$ by the row sums of $P$. Integrating against $\Lambda$ and applying the singleton estimate costs $O(K/s)$ times these two coefficients. The original vector term costs $O(\delta^2 K/s)$ across columns at each step. Summing over $k=1,\ldots,s$ gives~\eqref{eq:columns}, with the logarithm coming from the harmonic sum.

Tilt the uniform law by the product of the $b_v$ and call the new law $\nu$. Its swap ratio is at most $e^{8t}$ and its entropy at most $4Kt$. Generate $\nu^\circ$ by reordering uniformly within rows after drawing the ordered list $\mathcal R$ of row sets from $\nu$. The swap bound persists by averaging, and its entropy equals that of $\mathcal R$. Given $\mathcal R$ its law is the uniform reference conditional law. Let $A_i$ be the marginal entropy of row set $i$. Let $B_j$ be the entropy of column $j$ given $\mathcal R$, relative to the uniform conditional law, averaged over $\mathcal R$ from $\nu$.

Split the entropy of $\nu$ at $\mathcal R$. Apply~\eqref{eq:groupsentropy} to rows for the first term. For the second term reveal successive within-row permutations. After earlier rows are known the current one still has the swap bound. Apply~\eqref{eq:groupsentropy} within the row to cells of fraction at most $\delta$. For a particular cell, keeping from earlier rows only their sets in the target column can only reduce the expected entropy by convexity, since the reference marginal is unchanged. Summing along rows gives exactly $B_j$, because given $\mathcal R$ a column set determines its cells. Therefore
\[
 D(\nu\|\mu_0)\ge (1-C_t\delta^{1/3})(\textstyle\sum_i A_i+\sum_j B_j).
\]
The sum is $O_t(K)$ for small $\delta$. Apply $\E_\nu h-D(\nu\|\mu_0)\le\log\E_{\mu_0} e^h$ separately to each row and conditionally to each column, then use concavity of the log on the latter terms. The identity for the tilted law yields
\[
 \log\E_{\mu_0}\prod_v b_v(T_v)
 \le\sum_{i\ {\rm row}}\log\E_U b_i+
       \sum_{j\ {\rm column}}\log\E_{\bar\nu_j} b_j+O_t(K\delta^{1/3}).
\]
Replacing $\bar\nu_j$ by $U$ costs at most $C_t\sqrt{D(\bar\nu_j\|U)}$ per term, by the total variation bound obtained by projecting to a binary event and using the curvature of binary divergence. Sum using Cauchy--Schwarz and~\eqref{eq:columns}. The result is $o(K)$.

\paragraph{Arranging a dispersed row.}
We prove that for $w_i=x_i/s$ decreasing with $\max_i w_i\to0$, disjoint permutation matrices $\Pi_i$ can be chosen so that $\sum_i w_i\Pi_i$ has norm $o(1)$ on the zero-sum subspace. This ensures $\eta=o(1)$ and realizes each row multiset exactly.

First fix $\epsilon>0$. A fixed number $D$ of disjoint matchings suffices to make the norm of their unweighted average at most $\epsilon$ for all large $K$. To see this, take $d=32$ independent uniform matchings. With probability tending to one, each row set of size $1\le j\le K/2$ has more than $3j/2$ neighboring columns. Indeed, setting $l=\lfloor 3j/2\rfloor$ and $x=j/K$, the failure bound for this size is
\[
 \binom Kj\binom Kl(l/K)^{dj}
     \le [e^{5/2}(3/2)^d x^{d-5/2}]^j.
\]
The bracket is uniformly below one and tends to zero for fixed $j$. The matchings are disjoint with probability bounded below. Given $b<d$ disjoint matchings, the next matching's number of hits has falling factorial moment of fixed order $h$ equal to $b^h+o(1)$, by counting $(bK)^h+O_{b,h}(K^{h-1})$ ordered nonincident tuples and dividing by $(K)_h$. Finite inclusion-exclusion bounds then give avoidance probability tending uniformly to $e^{-b}$.

For such a simple graph let $P_0$ be its normalized matrix, $G=P_0P_0^\top$. For a row set $A$ of size at most $K/2$, column neighbor counts $m_j$ give $\sum_{i\in A,l\notin A}G_{il}=\sum_j m_j(d-m_j)/d^2\ge |A|/(2d)$, by counting $d-m_j$ for each touched column. Integrate over level sets of $u_i^2$ for nonnegative $u$ supported on at most half the rows. Then $\sum G_{il}|u_i^2-u_l^2|\ge d^{-1}\sum u_i^2$. Cauchy--Schwarz and $\sum G_{il}(u_i+u_l)^2\le4\sum u_i^2$ imply $\sum G_{il}(u_i-u_l)^2\ge(4d^2)^{-1}\sum u_i^2$. For a zero-sum vector subtract a median and apply to the positive and negative parts. The squared distance sum dominates the sum for both parts, while their squared norms sum to at least the original norm squared. The zero-sum operator norm of $P_0$ is thus at most $\kappa_*=\sqrt{1-1/(8d^2)}<1$.

Multiply a fixed number $j$ of these matrices, inserting permutations between them. At each step ensure no two intermediate vertices share both a predecessor in the earlier product and a successor in the next matrix. The two conflict graphs on intermediate vertices have bounded degrees $d^{2j-2},d^2$. To remove a common edge swap the name of one endpoint in the second graph with a vertex outside both neighborhoods and outside both two-step mixed neighborhoods. This removes the edge without creating another, and only boundedly many vertices are excluded. Repetition gives the desired permutation. Thus every nonzero product entry equals $d^{-j}$. Regular bipartite factorization now gives $D=d^j$ disjoint matchings with average norm at most $\kappa_*^j\le\epsilon$ on the zero-sum space for a suitable fixed $j$.

Use these graphs in blocks of $D$ for the first $k=D\lfloor K^{1/3}/D\rfloor$ weights. Each graph can avoid the earlier ones by column permutations. To remove a conflicting column incidence, swap with a column outside the at most $2Dk$ choices forbidden by the earlier row and column incidences. This reduces conflicts without changing the norm. Averaging weights inside blocks costs at most $D\max_i w_i$ to undo by monotonicity. Factor the unused regular graph into the remaining matchings. Their average $P_1$ has zero-sum norm at most $k/(K-k)$ by subtracting used matchings from the all-ones matrix.

Order the remaining matchings uniformly. The expected norm of the first $l$ centered matrices summed is at most $C\sqrt l\log(2K)$. For this bound draw $l$ times with replacement, then complete the distinct draws to a uniform $l$-subset. Given the completed set the original sum has the subset sum as conditional mean by symmetry. Thus convexity reduces the bound to independent draws. Replace each centered matrix $A$ by its symmetric dilation with off-diagonal blocks $A,A^\top$. In the expected trace of the $2h$th power of the sum, $h=\lceil\log(2K)\rceil$, any draw appearing only once vanishes. At most $h$ distinct indices remain. The bound $2K\,2^{2h}h l^h h^{2h}$ follows by counting them and using norm at most two. Take the $2h$th root. With $a_l=w_{k+l}$ followed by zero, summation by parts bounds the expected centered tail norm by
\[
 C\log(2K)\sum_l(a_l-a_{l+1})\sqrt l
 \le C\log(2K)\sqrt{a_1\sum_l a_l}\le C\log(2K)/\sqrt k .
\]
Some ordering attains this bound. Take $K\to\infty$ first and then $\epsilon\downarrow0$, proving the claim.

\subsection{A large cell in an optimal row}\label{app:largecell}

Suppose $x_1/s\to p>0$. For a centered fold function $h$ define $L_h(a)$ as the second norm of its conditional mean given a uniform $a$-subset of the fold. With the degree decomposition of Appendix~\ref{app:spectrum},
\begin{equation}\label{eq:retain}
 L_h(a)^2=\sum_{j=1}^s
       \frac{(a)_j(n-s)_j}{(s)_j(n-a)_j}\|h_j\|_2^2 .
\end{equation}
Indeed, keep $a$ labels and complete the fold uniformly. This operator is the conditional averaging map composed with its adjoint. On a $j$-label containment indicator the top coefficient of completion is $(n-s)_j/(n-a)_j$ by inclusion-exclusion on avoiding those labels, multiplied by $(a)_j/(s)_j$ from retention. Self-adjointness gives the formula.

For $z$ in Appendix~\ref{app:rowrate}, these coefficients for $j\ge2$ are at most $(a)_j/(s)_j$. In the overlap eigenvalue of Appendix~\ref{app:spectrum} this is the contribution from $L=j$. The negative terms cost at most $2a/[s(K-1)]+1/(K-1)^2$. Since the all-six row is feasible,~\eqref{eq:spectral} gives
\[
       \sum_\ell L_z(x_\ell)^2\le\sum_\ell\gamma(x_\ell)+O(1/K)
       \le K\gamma(6)+O(1/K)=O(1/K).
\]
For $a=x_1-c$ with any integer $0\le c\le12$, monotonicity gives $L_z(a)=o(1)$. Each fixed degree $j\ge2$ has limiting coefficient $p^j>0$ at $a$, so its energy vanishes. At $a'=s-a$ the high degrees beyond $J$ contribute at most $(1-p/2)^J$ for large $K$. Thus $L_z(a')=o(1)$ as well, even when $p=1$.

The additive projection also has to be small. Write $f_1(S)=\sum_{i\in S} w_i$, where $\sum w_i=0$, $|w_i|\le2$ and the mean squared weight is $O(1/K)$ by Appendix~\ref{app:spectrum}. Given a retained $a$-subset with sum $Z$, the conditional average of $f_0$ is $(n-s)Z/(n-a)+o_{L^2}(1)$ and has modulus at most one. Couple $Z$ with a sum $Z'$ from $a$ independent draws by replacing each collision with an unused uniform label. The expected number of replacements is $\binom a2/n=O(1)$, and at each collision the old and new labels are marginally uniform. Thus $\E|Z-Z'|=O(K^{-1/2})$ and $\Prob(|Z'|>3)=o(1)$. For any fixed $v>0$ the bounds on individual weights give $\E e^{\pm2vZ'}\le e^{O_v(1)}$, so $\E e^{\pm vZ'}\le e^{3v}+o_v(1)$. For independent uniform individual weights $w,w'$,
\[
 6v+o_v(1)\ge\log(\E e^{vZ'}\E e^{-vZ'})
   =a\log \E\cosh(v(w-w'))\ge a\log(1+v^2\E w^2).
\]
First take a limit superior to get $\limsup a\E w^2\le6/v$ and then let $v\to\infty$. Hence $\|f_1\|_2^2\le s\E w^2=o(1)$. We have proved
\begin{equation}\label{eq:bothpacks}
                 L_{f_0}(a)+L_{f_0}(a')=o(1).
\end{equation}

\paragraph{Rearrange only the excess of the largest cell.}
The row mean is six, so at least $7K/13$ entries are at most twelve. Some $c\in\{0,\ldots,12\}$ occurs at least $K/26$ times. Set $a=x_1-c$, $a'=s-a$. Replace one $x_1$ by $c$ and form a circulant base matrix $X_0$ of margins $a'$. Partition the indices into 100 consecutive intervals as equal as possible. All offsets within one interval belong to a common set of at most $2\lceil K/100\rceil-1\le K/26$ cyclic offsets for large $K$. Use value $c$ on those offsets, filling the rest arbitrarily with the remaining row multiset. Then
\[
                     X=X_0+a\Pi
\]
has the original optimal row multiset for every permutation matrix $\Pi$ within the intervals. Thus all these schedules are feasible minimizers.

Assign all labels uniformly to the base positions and $K$ additional packets of size $a$. Match these packets independently to rows and columns by two uniform within-interval permutations. This induces the stated uniform $\Pi$. Write $B_i,B_i'$ for the base row and column sets and $A_i$ for the packets. Given the labels put $H(B)=\E_\lambda\prod_i b(B_i\cup A_{\lambda(i)})$ for a uniform within-interval matching. The two base margins have identical marginal laws together with the packets. Cauchy--Schwarz gives
\[
 \E_\Pi\E_X\prod_{i=1}^{2K}b(T_i)=\E[H(B)H(B')]
   \le\E H(B)^2=\E_\tau\E\prod_{i=1}^K b(B_i\cup A_i)b(B_i\cup A_{\tau(i)}),
\]
where $\tau$ is the relative permutation of two independent matchings after renaming the packets. Fixed points on this right side occur only in an upper bound.

\paragraph{A product on short paths.}
View the last product as edges between packet vertices $A_i,B_i$. The cycles of $\tau$ give even cycles, including parallel edges at a fixed point. Cut one edge per cycle, then every $(L+1)$st edge on the remaining paths, for fixed integer $L$. Replacing each removed factor by $e^t$ costs a factor at most $\exp(t C(\tau)+2Kt/(L+1))$ where $C(\tau)$ counts cycles. All remaining paths are vertex-disjoint and of length at most $L$.

On one such path the expected product equals $1+o_{L,r}(1)$ uniformly. First integrate out all labels outside this path. In the resulting marginal remove a leaf with $\ell$ labels whose neighbor has $u=s-\ell$ labels. Given the neighbor, the conditional mean of $f_0$ on the leaf edge has second norm $L_{f_0}(u)=o(1)$ by~\eqref{eq:bothpacks}. Knowing the other vertices on this path additionally excludes a uniform $m$-set, $m\le Ls$, among $N=n-u$ remaining labels. For disjoint uniform $\ell$- and $m$-sets, conditioning a centered function of the former on the latter contracts its second norm by at most
\[
                \sqrt{\frac{\ell m}{(N-\ell)(N-m)}}=O_L(1/K).
\]
Indeed the two conditional maps on containment indicators have highest coefficients $(-1)^j(\ell)_j/(N-m)_j$ and $(-1)^j(m)_j/(N-\ell)_j$ by inclusion-exclusion. Compose as in~\eqref{eq:retain}. Degrees above $m$ vanish and the largest nonconstant product occurs at $j=1$. For $m=0$ the factor is zero. Thus the conditional mean given all other vertices is $o(1)$ in first norm, averaged over their labels. Since the other factors are bounded by $e^{tL}$ together, replacing the leaf factor by one costs $o_{L,r}(1)$. The remaining marginal is still uniform. Iterate at most $L$ times.

For many paths first reveal the unordered union of labels in each path. Their internal assignments are then independent. Replace each product by its conditional expectation $Z_i$ given its union, between $e^{-tL}$ and $e^{tL}$. Include isolated vertices with factor one. Each group occupies fraction at most $(L+1)/K$. Tilt by $\prod_i Z_i$. Its swap ratios are at most $e^{4tL}$ and its entropy is $O_{t,L}(K)$. Equation~\eqref{eq:groupsentropy} and the entropy variational inequality on each group give $\log\E\prod Z_i\le\sum_i\log\E Z_i+o_{t,L}(K)=o_{t,L}(K)$. This keeps the dependence between the label sets of different paths.

For a uniform permutation on $j$ points the cycle count $C_j$ satisfies $\E e^{t C_j}=\prod_{h=1}^j[1+(e^t-1)/h]$ by inserting the next point uniformly after an earlier point or as a new cycle. Over 100 intervals the log cost is $O_t(\log K)$. The normalized log of the product expectation averaged over $\Pi$ therefore has limit superior at most $2t/(L+1)$. Select a deterministic minimizer no worse than the average. In each case take $K\to\infty$ first, then let the dispersion tolerance decrease to zero or $L\to\infty$. Together with the small-cell case this proves~\eqref{eq:prodgoal} uniformly. Otherwise one could choose violating tables and extract a subsequence with $x_1/s$ convergent, contradicting one of the two cases. This gives the upper bound $U_-\le e^{-2KI(r)+o(K)}$.
\subsection{A lower bound with exact relative lead}\label{app:ratelower}

We use a binary table with a small extra cost on folds containing two or more marked labels. The binary part places exponentially little mass at the decision threshold. The extra cost allocates a different fraction of this mass to errors under different schedules. All signs and frequencies below refer to the same table for both caps.

\paragraph{Collisions in two rounds.}
Set $\lambda=\log 2$, mark $m=\lfloor\sqrt{2\lambda K}\rfloor$ participants, let $Q_T$ indicate that $T$ contains at least two marks and $M$ count triggered folds in both rounds. For an intersection matrix $X$ define
\[
 w_X=\frac{\sum_{ij}(x_{ij})_2}{K(s)_2},\qquad
 Y_y=P_{2(\lambda-y)}+2P'_y,\quad 0\le y\le\lambda ,
\]
where $P$ and $P'$ are independent Poisson variables with the indicated means. Here $w_X$ is the chance that two marks meeting in the first round meet again. Along any sequence with $w_X\to w$ we have
\begin{equation}\label{eq:collision}
 M\ \Rightarrow\ Y_{\lambda w},\qquad a=\E M=2\lambda+o(1),\qquad
 \Var_X M=2\lambda(1+w_X)+o(1).
\end{equation}
The mean $a$ is exactly common to the schedules.

To see this, first place the marks independently with replacement. Conditioning on distinct positions restores the desired law at total variation cost $O(m^2/n)=O(1/K)$. The probability of three marks sharing a fold is $O(m^3/K^2)=o(1)$. Count pairs meeting only in round one, only in round two, or in both. The corresponding probabilities for a specified pair are $(1-w')/K,(1-w')/K,w'/K$ with $w'=w_X+(1-w_X)/s$. In any fixed mixed factorial moment, disjoint pairs give the product of the indicated limiting means $\lambda(1-w),\lambda(1-w),\lambda w$. A connected component on $v\ge3$ marks contributes $O_v(m^v K^{1-v})=o(1)$ since a spanning tree requires each new endpoint to meet its parent in at least one round, with probability at most $2/K$. The factorial moments thus give independent Poisson limits. For the trigger count $M_1$ in one round under replacement, distinct triggered folds have disjoint witness pairs. Hence $\E(M_1)_l\le[m^2/(2K)]^l$. Expanding in factorial moments, applying Cauchy--Schwarz between rounds and conditioning on no repeated position gives
\[
          \E z^M\le(1+O(K^{-1}))\exp[m^2(z^2-1)/(2K)]\qquad(z\ge1).
\]
This justifies passage to moments and uniform truncations with fixed exponential weights. Uniformity over matrices follows by extracting a subsequence on which $w_X$ converges. By convexity the minimum $5/(s-1)$ occurs at the all-six matrix. The maxima for the full and half-cap families are attained by cyclic rows with nonzero entries $(s-1,1)$ and $(s/2,s/2)$, respectively, and tend to one and $1/2$.

\paragraph{A table and a common shift.}
Take a fixed large integer $h\ge2$ depending only on $r$. With $q^\circ$ from Appendix~\ref{app:rowrate}, set
\[
 d=\left\lceil 2K(q^\circ+r)+\frac{(1-q^\circ)a-1/2}{h}\right\rceil,\qquad
       2K(q+r)+(1-q)a/h=d+1/(2h).
\]
This defines $q=q^\circ+O(1/K)$ and $d/(2K)=q^\circ+r+O(1/K)$, both bounded away from zero and one. Assign independent Bernoulli variables $H_T$ of mean $q$ to the $M_*=\binom ns$ test sets. Define
\[
 Z_T=H_T+(1-H_T)Q_T/h,\qquad b_0=(d+1/(2h))/(2K),\qquad g_0(T)=b_0-Z_T .
\]
For an assignment write $H=\sum H_T$, $M_0=\sum Q_T(1-H_T)$ over its folds. The joint mean of $D$ under table generation and assignment is $r$, and
\[
       2K D=d-H+(1/2-M_0)/h,\qquad |D|\ge1/(4hK).
\]
There is a single table for which, simultaneously for all legal schedules in both families, the first two moments and reversal probability for $g_0$ differ from their joint values by at most $M_*^{-1/4}$. Indeed, changing one entry affects assignments of mass at most $2K/M_*$. Bounded differences give failure probability at most $2\exp(-c\sqrt{M_*}/K^2)$ per quantity. Since $M_*\ge K^{6K}$, this suffices for the at most $K^{2n}$ labeled schedules. Values zero and one of $Z_T$ both occur with probability tending to one since nearly all sets are untriggered. Fix such a table. Replace $b_0$ by $r+M_*^{-1}\sum_T Z_T$, changing it by at most $M_*^{-1/4}$. Now $B=1$, $\mu=r$, variances are unchanged and every ranking sign is preserved with $|D|\ge1/(8hK)$.

\paragraph{Locating the minimizing matrices.}
Under joint sampling, condition on the assignment. Because the folds are distinct, the $H_T$ values in the sum are independent. The law of total variance and the simultaneous approximation give
\[
 (2K)^2\Var_X D=q(1-q)[2K+(-2/h+1/h^2)a]
     +\frac{(1-q)^2}{h^2}\Var_X M+O(K^2 M_*^{-1/4}).
\]
By~\eqref{eq:collision} and the all-six competitor every variance minimizer satisfies $w_X=o(1)$. This is all that is needed. In fact the all-six matrix is forced for large $K$. To see it let $J(u)$ be the probability of both folds triggering at overlap $u$. Increase overlap by replacing one position of the second fold outside the first by one inside the first. Averaging over the two orientations of the exchanged labels gives a product of first differences of the trigger, times $m(n-m)/(n)_2$. Repeat with a disjoint pair of positions. For $0\le u\le s-2$ this gives
\[
 J(u+2)-2J(u+1)+J(u)
 =\frac{(m)_2(n-m)_2}{(n)_4}\E[\nabla^2 F(T_1)\nabla^2 F(T_2)]\ge c K^{-3},
\]
where $F(t)=\ind_{\{t\ge2\}}$, $\nabla F(t)=F(t+1)-F(t)$ and the $T_i$ count the remaining marks in two $(s-2)$-sets with overlap $u$, among $n-4$ positions and $m-2$ marks. Indeed $\nabla^2 F(t)=\ind_{\{t=0\}}-\ind_{\{t=1\}}$ and either remaining set contains a mark with probability $O(m/K)$. The varying part of $\Var_X M$ is $2\sum_{ij}J(x_{ij})$. The mean of the two adjacent slopes at six defines a supporting line with slack at least $cK^{-3}/2$ at any other integer. This exceeds the table approximation error.

\paragraph{The risk difference at the lattice edge.}
In the joint model $H$ has law $\mathrm{Bin}(2K,q)$ independently of the placement of marks. Write $\pi_k=\Prob(H=k)$, $R_j=\pi_{d-j}/\pi_d$ (zero for $j>d$), $T_K=\Prob(H>d)$ and $p=1-d/(2K)$. The ratios obey $R_j\le G^j$ with $G$ depending only on $r$, uniformly for $h\ge2$ and large $K$, by successive binomial mass ratios. Stirling's formula gives $\pi_d\asymp_r K^{-1/2}e^{-2KI(r)}$, since both parameters are within $O(1/K)$ of the interior pair. If $H>d$ there is a reversal. Given $H=d-j$ the event is $M_0\ge hj+1$. The zeros form a uniform subset of slots, independent of the assignment. On a bounded number $M$ of triggered folds, independent retention with probability $p$ differs in total variation by at most $\binom M2/(2K)+Mj/(2K)$ via coupling to sampling with replacement.

Let $Y_{y,p}$ retain each unit in $Y_y$ independently with probability $p$. In the joint model choose $z>1$ with $z^h>G$. Independence of $H$ and the placement gives
\[
 \sum_{j\ge J} R_j\Prob(M_0\ge hj+1\mid H=d-j)
 \le z^{-1}\E z^M (G/z^h)^J/(1-G/z^h),
\]
omitting indices with zero mass. The same estimate holds with $Y_y$ in place of $M$ and thinning instead of sampling without replacement. The exponential moment bound in the proof of~\eqref{eq:collision} makes these tails vanish uniformly as $J\to\infty$. For bounded $j$, truncate $M$ first and use the coupling above. Transferring only the resulting \emph{unconditional} risk to the fixed table gives uniformly
\[
 p_X=T_K+\pi_d[A_K(\lambda w_X)+o(1)],\qquad
 A_K(y)=\sum_{j\ge0} R_j\Prob(Y_{y,p}\ge hj+1).
\]
The fixed-table approximation is $o(\pi_d)$. The generating function of $Y_{y,p}$ is $\exp[2\lambda p(z-1)+yp^2(z-1)^2]$, so
\[
 A_K'(y)=p^2\sum_{j\ge0}R_j
       [\Prob(Y_{y,p}=hj-1)-\Prob(Y_{y,p}=hj)].
\]
The bracket for $j=0$ is at most $-e^{-2\lambda}$. The remaining positive terms excluding $p^2$ sum to at most $2^{1-h}G\,\E 2^{Y_{y,p}}\le 2^{1-h}G e^{3\lambda}$ for $2^h\ge G$, because the indices $hj-1$ are distinct. Choose $h$ so this is at most $e^{-2\lambda}/2$. Then $A_K'\le-c_r$ since $p$ stays positive. Compare the all-six matrix with the concentrated cyclic row in each family. The difference is at least $c'_r \pi_d$ for every variance minimizer, proving the lower bound and Theorem~\ref{thm:rate}.

\subsection{Why the choice among variance minimizers matters}\label{app:short}

Here we work in the full distinct-fold family only. At $r=1/7$ we exhibit two variance minimizers on the same table with different exponential rates. The worse one implies
\begin{equation}\label{eq:short}
  \limsup_{K\to\infty}-K^{-1}\log U_+(K,6K,2,1/7)
  \ \le\ \frac{\log 3}{7}-\frac12\log(7/6)<\frac4{49}\le2I(1/7).
\end{equation}
The final inequality follows by integrating the second derivative $1/[p(1-p)]\ge4$ of $\KL(p\|q)$ in $p$ from its minimum at $q$.

Give half of the $n=6K^2$ participants each sign. Put $h(T)=\prod_{i\in T}x_i$ for their signs $x_i$. The expected product $T_n(d)$ over a uniform $d$-subset vanishes for odd $d$ and equals $(-1)^j\binom{n/2}{j}/\binom n{2j}$ for $d=2j$, by taking coefficients in $(1-z^2)^{n/2}$. Absolute values agree at complementary sizes. For even sizes up to $n/2$ the successive absolute ratios are $(2j+1)/(n-2j-1)$. In particular $|T_n(d)|\le e^{-\Omega(K\log K)}$ when both $d,n-d\ge s-1$, by using the first $\lfloor(s-1)/2\rfloor$ ratios.

Let $d_*$ be the greatest integer at most $-4Kr-3$ congruent to $2K$ modulo four, and put $g=h+(-d_*-1)/(2K)$. The range is two and $\rho\ge r$ for large $K$. In each round the fold signs have product $\sigma=(-1)^K$, hence their total $H$ over two rounds is $2K$ modulo four. Reversal means $H\le d_*$ and a tie is impossible.

\paragraph{The optimal matrices.}
The product moment for two slots with intersection $u$ is $T_n(2s-2u)$. At $u=s-1$ it equals $-1/(n-1)$. At all other legal sizes its absolute value is at most $b=3/[(n-1)(n-3)]$. Thus a row containing $s-1$ has sum of product moments at most $-1/(n-1)+(K-1)b<-Kb$ for large $K$. All other rows have sum at least $-Kb$. All rows can simultaneously contain $s-1$, so this characterizes the minimizers. After relabeling columns, each diagonal cell has size $s-1$ and each row sends a singleton to another column. Write $\tau(i)$ for the source row of column $i$'s singleton. For first-round products $P_i$, singleton signs $W_i$ and second-round products $Q_i$,
\[
                           Q_i=P_i W_i W_{\tau(i)} .
\]
Every fixed-point-free permutation $\tau$ is feasible. None of these minimizers satisfies the half-fold cap for large $K$.

\paragraph{A comparison accurate on the exponential scale.}
Let $U_\sigma$ be the law of $K$ independent fair signs conditioned on product $\sigma$, and let $\nu$ be the actual law of $W$. For row and singleton index sets $A,L$,
\[
  \E\prod_{i\in A}P_i\prod_{j\in L}W_j
    =T_n(s|A|+|L|-2|A\cap L|).
\]
Unless $A$ is empty or full, both the argument and its complement are at least $s-1$. In the two exceptional cases the moment agrees exactly with $U_\sigma\otimes\nu$. Expanding point indicators as products of $(1\pm x_i)/2$ bounds the total variation error by $2^{2K}e^{-\Omega(K\log K)}$. If $w$ has $j$ negatives, then
\[
   \frac{\nu(w)}{2^{-K}}=\frac{2^K(n/2)_j(n/2)_{K-j}}{(n)_K}\in[2/3,12/11].
\]
After division by $n^K$, the numerator is at least $1-2K(K-1)/n$ and the denominator at least $1-K(K-1)/(2n)$. Both are at most one. Thus probabilities under the ideal law with $P\sim U_\sigma$ independent of fair independent $W_i$ transfer within constant factors and additive error $e^{-\Omega(K\log K)}$.

\paragraph{Long and short cycles.}
On one $K$-cycle the map $W\mapsto(W_iW_{\tau(i)})_i$ has exactly two preimages for each vector of product one. Hence $P,Q$ are independent copies of $U_\sigma$ under the ideal law. The exponent of the left tail per $K$ is $2\KL(1/2+r\|1/2)$. Conditioning on the two parities increases the unconditioned binomial tail by at most a factor of four. To bound the tail from below, let $a=K(1/2+r)$ and choose
\[
 m_*=(2K-d_*)/4,\qquad e=\ind_{\{m_*\not\equiv K\pmod 2\}},\qquad
 N_1=m_*-e,\qquad N_2=m_*+e .
\]
The congruence defining $d_*$ makes $m_*$ an integer, and $-4Kr-7<d_*\le-4Kr-3$ gives $3/4\le m_*-a<7/4$. Each $N_i$ has the parity of $K$ and lies within three of $a$, hence in $[0,K]$ for large $K$. Taking these numbers of negative signs yields $H=2K-2(N_1+N_2)=d_*$. For example, $K=34$ gives $(N_1,N_2)=(22,24)$. Since $N_i/K=1/2+r+O(1/K)$, Stirling's formula gives negative log probability $2K\KL(1/2+r\|1/2)+O(\log K)$ for this pair, proving the matching exponent.

Instead take transpositions, leaving one three-cycle if $K$ is odd. Reserve one cycle of length $\ell=2$ or $3$ to absorb the parity constraint. The other $(K-\ell)/2$ cycles give independent contributions $X=(1+W_iW_j)(P_i+P_j)$, with masses $1/8,3/4,1/8$ at $-4,0,4$. The reserved cycle changes the total by at most six. Writing $M(t)=3/4+\cosh(4t)/4$, the exponent is therefore
\[
                 J(r)=\tfrac12\sup_{t\ge0}\{8rt-\log M(t)\}.
\]
For the lower probability bound, round the counts under the tilted masses proportional to $\Prob(X=x)e^{-t_*x}$ at the optimizer $t_*$. Their mean is $-8r$. Moving a bounded number of zeros to $-4$ clears the bounded threshold correction, and Stirling's formula gives the claimed rate. The upper bound follows by exponential Markov. At $r=1/7$, $t_*=(\log3)/4$ and $M(t_*)=7/6$. The strict inequality in~\eqref{eq:short} follows from $\log3<11/10$ and $\log(7/6)>11/72$. Since the minimum risk is at most the long-cycle risk, subtracting it leaves the short-cycle exponent unchanged. This proves~\eqref{eq:short}.

\section{Exact Nine-Participant Example}\label{app:nine}

For a direct comparison with the nine-person study in Table~\ref{tab:har}, we keep $K=s=3$ and $R=4$ and construct a different classification task. The labels $0,\ldots,8$ index people in the data and positions in the schedules.

\begin{proposition}\label{prop:nine}
There are nine participants with five positive and five negative examples each and two fixed one-dimensional nearest-neighbor classifiers such that every four-round variance minimizer has $p=1/7$. A four-round schedule with larger variance has $p=0$. Neither comparison admits a tie.
\end{proposition}

\paragraph{Reduction to three marked positions.}
Call people $0,1,2$ distinguished. Put $r_T=|T\cap\{0,1,2\}|$. Write $c_{ij}$ for the number of meetings of positions $i,j$ and $m_T$ for the multiplicity of a triple. The example below realizes the following difference in the number correct on the 30 test records.
\[
 e_T=5\binom{r_T}{2}-12\ind_{\{r_T=3\}}-\ind_{\{3\in T\}}.
\]
The three distinguished people occupy a uniform set $J$ of three positions among 84 possibilities. Put $Z_J=\sum_{\{i,j\}\subset J}c_{ij}$. Since person 3 appears four times, the total correct-count difference is
\[
 S_J=5Z_J-12m_J-4,\qquad D=\tfrac5{18}S_J.
\]
Define $Q=\sum_{i<j}(c_{ij}-1)^2$ and $H=\sum_Tm_T(m_T-1)$. Expanding the variance over $J$ gives
\begin{equation}\label{eq:nine}
 \Var D=\left(\frac5{18}\right)^2
 \left(\frac{864}{49}+\frac{5Q+144H}{84}\right).
\end{equation}
The calculation below gives the counting identities. Pair balance sets $Q=H=0$, and any departure increases variance. At balance $Z_J=3$ always. Each of the 12 triples in the schedule gives $S_J=-1$, while the other 72 give $S_J=11$. The alternative schedule below has $S_J\ge1$ for all $J$.

The negative outcome occurs exactly when all three distinguished people are tested together at balance. Pair balance fixes their total pair count at three, leaving no way to offset the penalty for that triple. In the alternative design each tested triple contains at least one repeated pair. When the three people occupy a tested triple, $Z_J\ge4$ and $S_J\ge4$. When they do not, at least one pair still meets, giving $S_J\ge1$.

Both designs have mean $325/126$ percentage points. The deficit when balance loses is only $5/18$ points. The cost of picking the other learner, measured by its \emph{exhaustive} score, is $325/126$ points each time. The expected cost is thus $325/882$ points. A half-point band on the observed gap would make each of these defeats inconclusive.

\subsection{Data and classifier}

Each person has five negatives at $100,200,300,400,500$ in both columns, and five positives. In each column assign the positives in order to the groups below. Group $j$ gets coordinate $100j+1$ and unused positives get zero. Pair the columns by record within person and class.

\begin{center}
\begin{tabular}{@{}cll@{}}
\toprule
Group & Column 1 & Column 2\\
\midrule
1 & Four positives each from people $0,1,2$ & Two from 0 and three from 1\\
2 & One positive from person 3 & Two from 1 and three from 2\\
3 & None & Two from 2 and three from 0\\
\bottomrule
\end{tabular}
\end{center}

Fit one nearest-neighbor classifier per column, using absolute distance on the six training participants. Break distance ties by record order. Every negative and every zero-coordinate positive has an identical training example with the right label. A positive at $100j+1$ is correct if at least one member of its group remains in training. Otherwise a negative at $100j$ is closest. All nearest records in any tie have the same label. Therefore learner 2 makes five errors for each distinguished pair wholly held out. Learner 1 makes twelve errors if the distinguished triple is held out and one additional error if person 3 is held out. Subtracting errors in the reverse order gives $e_T$ above. The coordinates do not depend on the test assignment.

\subsection{Schedules and the sign of the gap}\label{app:nineplans}

Each three-digit word lists one position triple. Each row is a partition. All twelve triples in a column are distinct.
\begin{center}
\begin{tabular}{@{}cll@{}}
\toprule
Round & Pair balanced & Alternative\\
\midrule
1 & 012 \enspace 345 \enspace 678 & 012 \enspace 345 \enspace 678\\
2 & 036 \enspace 147 \enspace 258 & 013 \enspace 246 \enspace 578\\
3 & 048 \enspace 156 \enspace 237 & 014 \enspace 237 \enspace 568\\
4 & 057 \enspace 138 \enspace 246 & 015 \enspace 267 \enspace 348\\
\bottomrule
\end{tabular}
\end{center}

Each set $J$ occurs under $3!\,6!$ assignments. Tabulate $S_J=5Z_J-12m_J-4$ on these 84 sets, with $D=100S_J/(12\cdot30)=5S_J/18$. For the alternative, $Z_J\ge4$ on listed triples and $Z_J\ge1$ elsewhere.
\begin{center}
\begin{tabular}{@{}lrrrrrrrrrr@{}}
\toprule
$S_J$ & $-1$ & $1$ & $4$ & $6$ & $9$ & $11$ & $14$ & $16$ & $\Var D$ & $p$\\
\midrule
Pair balanced & 12 & 0 & 0 & 0 & 0 & 72 & 0 & 0 & $200/147$ & $1/7$\\
Alternative & 0 & 6 & 4 & 27 & 2 & 26 & 6 & 13 & $140975/95256$ & $0$\\
\bottomrule
\end{tabular}
\end{center}

\subsection{Global variance minimum}

Write $x_e=c_e-1$ for each pair $e$. Each position has eight partners counted with multiplicity, so $\sum_{e\ni i}x_e=0$ at every position $i$. In particular $\sum_e x_e=0$. Each pair appears in seven of the 84 possible triples, and two distinct incident pairs appear together in exactly one. Summing the squares of the nine zero row sums gives
$\sum_{e<f:\,|e\cap f|=1}x_ex_f=-Q$, where $<$ fixes any ordering of pairs. Consequently
\[
 \sum_J(Z_J-3)^2=7Q-2Q=5Q,\qquad
 \sum_J(Z_J-3)m_J=\sum_e x_e c_e=Q .
\]
Also $\E Z_J=3$, $\E m_J=12/84=1/7$ and
$\Var m_J=6/49+H/84$. Hence $\E D=(5/18)(15-12/7-4)=325/126$.
Using the covariance $Q/84$ in $5Z_J-12m_J-4$ gives the coefficient
$25\cdot5-2\cdot5\cdot12=5$ on $Q/84$. This proves~\eqref{eq:nine}. Both penalties are nonnegative, and $Q=0$ implies $H=0$. Thus every minimizer is pair balanced and has the displayed balanced distribution. Randomizing in advance over schedules cannot lower the minimum, since their means agree.

\paragraph{Random schedules and a variance allowance.}
With distinct triples, $H=0$ and $\sigma_A^2/\sigma_v^2-1=35Q/10368$. For each of the 474 classes in Appendix~\ref{app:census}, count $S_J<0$ over the 84 marked sets. As the allowed $Q$ increases, the only improvements in the minimum count occur at
\[
 (Q,\#\text{ reversals})=(0,12),\ (8,4),\ (12,2),\ (14,1),\ (16,0).
\]
Thus $5\%$ extra variance permits one reversal in 84 (class S124), and the first zero occurs at $35/648$ extra variance (S071). This constraint applies to each schedule before assignment. Weighting by class size and dividing by 84 gives counts $798{,}660$ and $666{,}300$ at $S_J=-4,-1$, respectively, out of $133{,}987{,}980$ unordered schedules. No other negative value or tie occurs. The corresponding deficits are $10/9$ and $5/18$ points. The check \texttt{frontier.py} independently fixes the first round and groups the second by intersection matrix up to row and column order. Matching positions cell by cell proves this equivalence. Enumerate the remaining unordered pair of compatible rounds and weight each result by the second-round multiplicity times $280/(4\cdot3)$, accounting for the choice of the first two rounds.

\section{Activity Data and Numerical Certificates}\label{app:data}

Both studies use fixed development data. The supplementary files \texttt{activity\_9.csv} and \texttt{activity\_21.csv} contain the 84 and 1,330 rows of integer counts used for Table~\ref{tab:har} and Appendix~\ref{app:fixed}. The script \texttt{verify.py} recomputes the comparisons from these counts and the archived schedule classes. In both appendices $L=RK$, $\calT=\triple$ is the set of triples and $m_T$ counts how often the position triple $T$ is tested.

\subsection{Data and models}

\paragraph{Nine participants.}
Use the phone accelerometer file in UCI Heterogeneity Activity Recognition \citep{hhar}. We required ten valid windows in every participant--activity cell. In the order \texttt{nexus4\_1}, \texttt{nexus4\_2}, \texttt{s3\_1}, \texttt{s3\_2}, the fourth phone was the first to qualify. For each participant on that phone, preserve file order. Start a new segment when the creation timestamp does not increase or the gap exceeds one second. Use consecutive nonoverlapping blocks of 512 samples within a segment, discarding any remainder. Keep only finite three-axis windows with one common label among cycling, sitting, standing, walking, going upstairs and going downstairs. Set the number of windows per cell to the minimum cell count capped at 40, giving 27 and hence 1,458 records.

\paragraph{Twenty-one participants.}
Use only the supplied training partition of UCI Human Activity Recognition Using Smartphones \citep{har}. Use the three total-acceleration channels in the provided 128-sample windows. Within each participant take windows $1,3,5,\ldots$ in file order before dividing them by the six activity labels. Cap the minimum cell count at 27, giving 18 windows per cell and 2,268 records. For both studies, to subsample $h$ out of $b$ windows in a cell, take the rounded zero-based indices $j(b-1)/(h-1)$ for $j=0,\ldots,h-1$ using NumPy's \texttt{linspace} and \texttt{round}.

\paragraph{Features.}
For each axis and the Euclidean norm of the three axes compute nine features. Seven are the mean, population standard deviation, minimum, maximum, median, interquartile range, and mean absolute successive difference. For a window of length $w$, use the squared magnitudes of the real Fourier transform of the centered series at positive indices $1,\ldots,w/2$. Divide by the larger of total power and $10^{-60}$ to get weights $p_j$. The final two features are the first maximizing index divided by $w$ (zero for power below $10^{-60}$), and $-\sum_j p_j\log(\max\{p_j,10^{-60}\})/\log(w/2)$. Add three pairwise inner products of the centered axes, each axis divided by its Euclidean length floored at $10^{-30}$. This gives 39 features.

\paragraph{Fitting.}
For each triple fit \texttt{StandardScaler} on the training participants. Use uniform Euclidean 1-NN and 5-NN with brute-force search, $\ell_2$-regularized logistic regression ($C=1$, L-BFGS, tolerance $10^{-6}$, 3,000 iterations maximum) and a support vector classifier (radial basis kernel, $C=10$, \texttt{gamma=scale}). Use seed 20261227, Python 3.12.16, NumPy 2.5.5, SciPy 1.18.1 and scikit-learn 1.10.0. Order rows by participant, then activity, then window within cell. At nine people, index participants \texttt{a} through \texttt{i} in that order. Encode \texttt{bike}, \texttt{sit}, \texttt{stand}, \texttt{walk}, \texttt{stairsup}, \texttt{stairsdown} as $0,\ldots,5$ respectively. At 21 retain the supplied integer labels. In a 2--2--1 vote among the five neighbors, the smallest tied class index wins. This vote convention is separate from any tie at the neighbor-distance cutoff, where the implementation and row order matter. Each triple has $b=486$ or $324$ test records. For a difference $y_T$ in correct counts let $g(T)=100y_T/b$. The original tables cost $4\cdot84=336$ and $4\cdot1330=5320$ fits. We use all four columns at nine people and LR and 5-NN at 21. We used the archived counts for all schedule comparisons.

\subsection{Exact counts and a certificate for every assignment}

\paragraph{Nine participants.}
Form all 280 partitions by pairing the least unused person with each possible unordered pair and recursing. Traverse increasing lists of four partition indices, rejecting a prefix as soon as a triple repeats. Each accepted list has the same $4!$ orderings. Thus the uniform list gives the conditional law of four independent rounds with no repeated triple. To restrict to the balanced law, discard lists that reuse any pair. With $y_T$ from LR minus 5-NN and $S=\sum_{a=1}^{12}y_{T_a}$, the counts are
\[
\begin{array}{lrrr}
\toprule
\text{Restriction} &\text{Lists}& S<0&S=0\\
\midrule
\text{All triples distinct} &133{,}987{,}980&10{,}499{,}034&349{,}080\\
\text{All pairs distinct} &840&8&0\\
\bottomrule
\end{array}
\]
The means of $100S/5832$ both equal the exhaustive $1.361944$ points to the precision shown. The exact variances in squared points are $10054294689125/11076598723428$ and $11257625/34720812$.

\paragraph{Twenty-one participants.}
The exhaustive mean is $3.169498$ points to the precision shown. Reverse the sign temporarily, writing $z_T=-y_T$, and put $a=10^7$. For any selection of distinct triples with ten appearances per person, and \emph{any} vector $u$, we have
\begin{equation}\label{eq:integer}
 a\sum_{T\ \mathrm{selected}} z_T
 \le 10\sum_i u_i+\sum_{T\in\calT}\left(a z_T-\sum_{i\in T}u_i\right)_+ .
\end{equation}
Indeed, remove the person terms from each selected triple, then retain every positive remainder in the full table. In increasing order of the original training participant IDs, read $u$ across rows as follows.
{\small
\[
\begin{array}{rrrrrrr}
-29473684 & -31578947 &44210526 & 75263158 & -38947368 &55789474 &-21052632\\
2105263 &30000000 &97368421 &-94736842 &-9473684 &-1052632 &-9473684\\
-1052632 &-50000000 &-9473684 &-34210526 &-77368421 &10000000 &-130000000
\end{array}
\]}
The right side of~\eqref{eq:integer} is $-2{,}231{,}578{,}940+1{,}081{,}052{,}626=-1{,}150{,}526{,}314$, with the second term summing only positive remainders. Integrality gives $\sum z_T\le-116$. Thus every such selection gives logistic regression a lead of at least $100\cdot116/22680$ points, even if no ordering into complete rounds exists.

\subsection{Variance from overlap counts}\label{app:overlap}

Let $c_{ij}$ be the number of times positions $i,j$ share a fold. We derive the specialization of the overlap calculation of \citet{fuchs} used here. Let $T,T'$ be independent uniform triples. Define
\[
 P_j=\frac{\binom3j\binom{n-3}{3-j}}{\trip},\qquad
 d_j=\tfrac12\E[(g(T)-g(T'))^2\mid |T\cap T'|=j],\qquad j=0,1,2,3 .
\]
Let $N_j$ count ordered pairs of slots sharing $j$ positions, including self-pairs. A uniform permutation maps a fixed pair of slots to the uniform law conditional on that overlap. Since both marginal second moments are the same at all overlaps,
\[
 \Var D_A=\sum_{j=0}^3 (P_j-N_j/L^2)d_j .
\]
Counting slots, common positions, common pairs and identical triples gives
\[
 \sum_j N_j=L^2,\qquad \sum_j jN_j=nR^2,\qquad N_2+3N_3=\sum_{i<l}c_{il}^2,\qquad N_3=\sum_T m_T^2 .
\]
When all triples are distinct and the mean pair count is one, $N_3=L$ and $\sum_{i<l}c_{il}^2=Q+\binom n2$ with $Q=\sum_{i<l}(c_{il}-1)^2$. Increasing $Q$ by a unit changes $(N_0,N_1,N_2,N_3)$ by $(1,-2,1,0)$. Hence the variance equals the balanced variance plus $Q(2d_1-d_0-d_2)/L^2$.

At $n=21$, $R=10$ the balanced overlap frequencies are $(42,27,0,1)/70$. The balanced variance is $0.0044499213403$ and the slope is $0.00013649604083$ to the precision shown. The original random comparison used 50,000 accepted schedules, obtaining $\bar Q=179.05224$. It sorted independent uniform keys within each round in batches of 1,000 schedules, retaining the first 50,000 after whole-schedule rejection (NumPy \texttt{default\_rng}, seed 2026122702). The balanced comparison permuted a single template (seed 2026122703). The balanced variance is exact and independent of this simulation.

For the balanced template label positions by $(i,j)\in\{0,1,2\}\times\mathbb Z/7\mathbb Z$. Write $D_*=\{1,2,4\}$ and $M(x,t)=\{(i,2^ix+t):i=0,1,2\}$. Each of the first seven rounds, indexed by $t$, contains the three triples $\{i\}\times(D_*+t)$ and the four triples $M(x,t)$ for $x\notin D_*$. Each remaining round fixes one $x\in D_*$ and takes all seven $M(x,t)$. Each nonzero difference occurs once among ordered pairs of $D_*$, proving within-row balance. For two positions in different rows, the equations for $(x,t)$ have a unique solution, proving cross-row balance.

\paragraph{How much of the range can be removed?}
For each comparison we computed the smallest range after removing zero-sum individual effects as in Section~\ref{sec:upper}. The units for both ranges are differences in counts of correct predictions per triple. The last two columns give the original and adjusted bounds on $\Delta_+$ for the full family of distinct triples.
\[
\begin{array}{lrrrrr}
\toprule
\text{Comparison} & n & R & \text{Range before and after} &
 \multicolumn{2}{c}{\text{Bound from~\eqref{eq:finite} (\%)}}\\
\midrule
\text{5-NN vs.\ 1-NN} &9&4&51\to26&74.25&42.84\\
\text{LR vs.\ 5-NN} &9&4&96\to66&86.80&75.65\\
\text{LR vs.\ 5-NN} &21&10&63\to59/2&13.56&3.32\\
\bottomrule
\end{array}
\]
For example, on the 21-person table the counts $y_T$ range from $-22$ to $41$. Use the zero-sum vector $c$ given below in zero-based participant order.
\[
 84c=\left(\begin{array}{rrrrrrr}
 208&-149&-380&-527&607&-758&208\\
 -380&-401&-611&943&-212&124&40\\
 -212&-107&208&292&460&-275&922
 \end{array}\right).
\]
After subtracting the three corresponding coefficients, the range runs from $-89/28$ to $737/28$. To certify minimality, take $(4,5,12),(7,9,14)$ with counts $26,12$ and $(4,7,12),(5,9,14)$ with counts $1,-22$. The two pairs cover the same people with the same multiplicities. Every individual correction therefore preserves the difference between their two averages, $(26+12-1+22)/2=59/2$. No smaller range is possible. The script \texttt{theory/range.py} checks matching upper and lower bounds for all three rows using rational arithmetic. These calculations do not require or establish any training stability assumption.

\subsection{Bounding the random comparator at 21 participants}\label{app:random}

Start with independent uniform rounds. Let $E_m$ denote no repeated triple in the first $m$ rounds and use subscript $m$ for conditioning on $E_m$. For rounds $i<j$, let $X_{ij}$ count pairs of triples sharing exactly two people across the rounds. Each triple of round $i$ can contribute at most once. Set
\[
 w_m=\binom m2,\qquad U_m=\sum_{i<j\le m}X_{ij},\qquad
 \theta_m=\E_m X_{12}=\E_m U_m/w_m.
\]
The equality uses exchangeability of rounds under the conditioning. Since $Q=2U_{10}$ on $E_{10}$, we need $90\theta_{10}$.

\paragraph{Two rounds.}
Fix the first round. With $A_v=v!/(6^{v/3}(v/3)!)$, $A_{-3}=0$ and $v_i=21-3i$, inclusion--exclusion over retained first-round triples gives
\[
 C_2=\sum_{i=0}^7(-1)^i\binom7i A_{v_i}=34{,}906{,}943{,}196,\qquad
 \theta_2=\frac{\sum_{i=0}^7(-1)^i\binom7i (7-i)3(v_i-3) A_{v_i-3}}{C_2}
 =\frac{15878303}{7980554}.
\]
The numerator marks a remaining old triple, two of its members and an outside partner. Without conditioning, one old triple contributes with probability $p=3\cdot18/190$. For two given old triples the joint probability is
\[
 p_{11}=9\left[\frac2{20}\frac{17}{19}\frac2{17}
               -\frac2{190}\frac2{17}+\frac1{190\cdot136}\right].
\]
Select a pair from each old triple, require both pairs to stay together, and exclude either old triple staying intact. Therefore $V=\Var X_{12}=7p+42p_{11}-(7p)^2=1910979/1227400$. The $X_{ij}$ are pairwise uncorrelated. Even when two indices share a round, conditioning on that round gives independence and constant conditional means. Thus $\Var U_m=w_m V$. Given a lower bound $s_m>0$ on $\Prob(E_m)$, centering at the unconditional mean shows $\Var_m U_m\le w_m V/s_m$.

\paragraph{Extending a prefix.}
On $E_m$ write $F$ for its $7m$ distinct triples, and $D_j(F)$ for the number of choices of $j$ mutually disjoint triples from $F$. Counting intersections gives
\[
 D_2=e_m+U_m,\qquad e_m=\binom{7m}2-21w_m.
\]
The subtraction counts a double intersection twice. A forbidden triple meets at most $3m-2$ forbidden triples counting itself. Two disjoint forbidden triples together meet at least two per round and at most $2(3m-2)$ in total. Three disjoint ones meet at least three per round. Counting extensions gives
\[
 (m+4)D_2\le3D_3\le5mD_2,\qquad 4D_4\le4mD_3.
\]
A fresh round contains specified disjoint triples with successive conditional probabilities $1/190,1/136,1/91,1/55$ for the first four. Bound the probability $A(F)$ of avoiding all of $F$ by the third and fourth inclusion--exclusion truncations. With $K_0=190\cdot136$, this gives
\begin{align*}
 A(F)&=1-7m/190+\lambda(F)(e_m+U_m)/K_0,\\
 a_m&=1-\frac{5m}{3\cdot91}\le\lambda(F)\le b_m=1-\frac{m+4}{3\cdot91}\left(1-\frac m{55}\right).
\end{align*}
Put $\ell_m=1-7m/190+a_me_m/K_0$. Then $\E_m A\ge\ell_m>0$. Start with $s_2=C_2/A_{21}$ and use $s_{m+1}=s_m\ell_m$.

\paragraph{Effect of conditioning.}
The next acceptance reweights the prefix by $A(F)$. By exchangeability of the extended sequence,
\[
 \theta_{m+1}-\theta_m=\frac{\Cov_m(U_m,A)}{w_m\E_m A}.
\]
Put $z_m=(a_m+b_m)/2$, $\rho_m=(b_m-a_m)/2$, $v_m=V/s_m$. Split $\lambda(F)(e_m+U_m)$ into $z_m(e_m+U_m)$ and an error bounded by $\rho_m(e_m+7w_m)$. The first term has covariance $z_m\Var_m U_m$ with $U_m$. Applying Cauchy--Schwarz to the error gives
\[
 -\eta_m\le\theta_{m+1}-\theta_m
 \le\eta_m+\frac{z_m v_m}{K_0\ell_m},\qquad
 \eta_m=\frac{\rho_m(e_m+7w_m)}{K_0\ell_m}\sqrt{\frac{v_m}{w_m}} .
\]
Sum these bounds for $m=2,\ldots,9$ with outward rounding of the square roots. The result is $178.5899<\E_{10}Q<179.6422$. Substituting in the overlap formula gives a variance between $0.02882$ and $0.02898$ squared points and a relative reduction between $84.563\%$ and $84.640\%$ using the unrounded variance bounds. This calculation accounts for the dependence introduced by rejecting a whole schedule. Replacing only the last round after a rejection would give a different law.

\subsection{A certificate from the schedule and two moments}\label{app:orbit}

For this paragraph $m_T$ counts occurrences of a position triple. If $r_A$ is the dimension of the span of the centered frequency vector under all relabelings, then
\begin{equation}\label{eq:orbit}
 |D_A-\mu|\le\sqrt{r_A}\,\sigma_A.
\end{equation}
This is the $k=1$ case of \citet[Corollary~2]{barvinok} for the symmetric group acting on triple coordinates. We give a direct proof to show how the dimension enters the certificate. Let $N=\binom n3$ and write $x_T=m_T/L-1/N$ for the entries of the centered frequency vector of a fixed schedule $A$. There is one coordinate for every possible triple. For a relabeling $\pi$ write $x_\pi(T)=x_{\pi^{-1}T}$. Stack $x_\pi^\top$ as the rows of an $n!\times N$ matrix $X$, so $(Xg)_\pi=D_A(\pi)-\mu$. Write $r_A=\operatorname{rank}X$. This construction is only for the proof. A dimension bound will suffice for the calculation.

\paragraph{Why the maximum is controlled by the variance.}
Let $P$ project orthogonally onto the column space of $X$. Relabeling all people permutes the rows transitively and permutes the columns, leaving the column space invariant. Thus all diagonal entries of $P$ equal $\operatorname{tr}(P)/n!=r_A/n!$. Writing $e_\pi$ for the coordinate vector of an assignment gives
\[
 |D_A(\pi)-\mu|^2
 =|\langle Pe_\pi,Xg\rangle|^2
 \le (r_A/n!)\|Xg\|^2=r_A\sigma_A^2 .
\]
If $r_A>0$, equality is possible for unrestricted real score tables. For a specified $\pi$, choose $g$ with $Xg=-Pe_\pi$, possible by the definition of $P$. Then $D_A(\pi)-\mu=-r_A/n!$ and $\sigma_A^2=r_A/(n!)^2$. Adding a constant to $g$ can set any desired mean since $X\mathbf 1=0$. This argument makes no claim of attainability by a particular classifier.

The bound also holds at rank or variance zero. Given a lower bound $m$ on $\mu$, an upper bound $s$ on $\sigma_A$ and a dimension bound $r$, the test $m>\sqrt r\,s$ certifies a strict lead on every assignment. Equality rules out a strict reversal but may allow ties. A mixture's average variance cannot in general replace a bound for each component.

\paragraph{Pair balance.}
Let $W$ be the pair-by-triple incidence matrix, $W_{pT}=\ind_{\{p\subset T\}}$. If all pairs meet equally often, their frequencies equal $3/\binom n2$, so $Wx_\pi=0$ for every $\pi$. Full row rank is a special case of the inclusion matrix theorem of \citet{gottlieb}. For a direct check, let $H$ be the vertex-by-pair incidence matrix. Counting triples containing two specified pairs gives $WW^\top=(n-4)I+H^\top H$. Hence $W$ has full row rank and
\[
 r_A\le \dim\ker W=N-\binom n2 .
\]
This argument only requires the pair counts. The arrangement into rounds plays no role in this bound.

\paragraph{The 21-person table.}
For any template testing each pair once, $r_A\le1120$. The common overlap counts in Appendix~\ref{app:overlap} give
\[
 \mu=\frac{34145}{10773},\qquad
 \sigma_A^2=\frac{590225}{132637176}
\]
in percentage-point units and their squares. Set $S=\sum_{T\ \mathrm{selected}} y_T=22680D_A/100$ in counts of correct predictions. Then~\eqref{eq:orbit} gives
\[
 S\ge\frac{13658}{19}-\sqrt{\frac{92547280}{361}} .
\]
The right side is strictly between 212 and 213. Thus $S\ge213$, or at least $355/378$ percentage points. Equation~\eqref{eq:integer} gives a separate bound of 116 counts without pair balance. These are guarantees for different families.

For an independent calculation, let $P_0$ project onto $\ker W$. The matrix $\E x_\pi x_\pi^\top$ has entries depending only on the overlap of two triples. For $z\in\ker W$, the sums of $z_U$ over triples $U$ meeting a fixed triple $T$ in $0,1,2,3$ points are respectively $(-1,3,-3,1)z_T$. Indeed the sums over triples containing each pair, each point and the empty set vanish. Hence the matrix acts as a scalar on $\ker W$ and vanishes on its orthogonal complement. Taking traces gives
\[
 \E x_\pi x_\pi^\top=\frac{1/70-1/1330}{1120}P_0,
 \qquad \|P_0 y\|^2=661052/171 .
\]
For the second equality, solve $WW^\top\beta=Wy$ and take the squared norm of $y-W^\top\beta$ in \texttt{theory/projection.py}. Multiplying by $(100/324)^2(1/70-1/1330)/1120$ recovers the variance above. Both calculations use the archived table. A single run of 70 fits does not supply these moments.

\clearpage
\subsection{Exact budgets for the 21-person comparison}\label{app:budgets}

\paragraph{Two decisions.}
Fix the archived LR and 5-NN scores. We ask for the smallest positive number of complete rounds that guarantees a given outcome for \emph{every} grouping. All triples must be distinct across and within rounds. LR cannot lose from three rounds on, and LR wins strictly from four rounds on. Since one round contains seven triples, the two thresholds are 21 and 28 fits per learner. Finding them uses the full archive.

\paragraph{A bound for every selection.}
Continue to write $z_T$ for the number correct under 5-NN minus the number correct under LR. Number the people from 0 to 20 in the order used for~\eqref{eq:integer}. Put
\[
 v=(-5,-8,19,25,-8,19,-5,1,7,31,-26,-8,4,-2,10,-14,-2,-11,-23,1,-35).
\]
All entries equal 1 modulo 3. The residuals $e_T=z_T-\frac13\sum_{i\in T}v_i$ are therefore integers. The vector sums to $-30$ and the 1,330 rows give $\sum_T(e_T)_+=32$. For a selection $\mathcal S$ covering each person $R$ times,
\begin{equation}\label{eq:resbudget}
 Z=\sum_{T\in\mathcal S}z_T=-10R+\sum_{T\in\mathcal S}e_T\le32-10R .
\end{equation}
In particular, $R=4$ guarantees at least eight more correct predictions for LR. At ten rounds~\eqref{eq:integer} gives the stronger margin. We found $v$ using the linear relaxation that maximizes $\sum_T z_T x_T$ under $0\le x_T\le1$ and $\sum_{T\ni i}x_T=3$ for each person. The integer checks suffice regardless of how $v$ was found.

\paragraph{Why three rounds rule out a loss.}
If $Z\ge1$ at $R=3$, then
\[
  \sum_{T\notin\mathcal S}(e_T)_+ + \sum_{T\in\mathcal S}(-e_T)_+=2-Z\le1 .
\]
Every triple with $e_T\ge2$ must occur, and at least two rounds contain only nonnegative residuals. People 5, 14 and 20 each belong to three compulsory triples. It suffices to use this observation for 5 and 20, excluding every other triple incident to either of them. Keep the triples with $e_T\ge0$ and, if they touch 5 or 20, require $e_T\ge2$. The 40 remaining triples admit exactly the four complete rounds below. To enumerate them, take the least uncovered person, branch over retained triples containing that person and no covered person, and recurse until all are covered. Each cover follows exactly one branch at each step.
{\small\setlength{\arraycolsep}{3pt}
\[
\begin{array}{c@{\quad}lllllll}
 A_1 &(0,5,14)&(1,3,4)&(2,13,19)&(6,11,15)&(7,12,20)&(8,10,17)&(9,16,18)\\
 A_2 &(0,5,14)&(1,3,18)&(2,13,19)&(4,11,12)&(6,8,16)&(7,9,20)&(10,15,17)\\
 A_3 &(0,13,16)&(1,3,4)&(2,19,20)&(5,11,14)&(6,8,18)&(7,9,12)&(10,15,17)\\
 A_4 &(0,13,16)&(1,3,18)&(2,19,20)&(4,7,12)&(5,9,14)&(6,11,15)&(8,10,17)
\end{array}
\]}
Each pair shares a triple. For clarity, the following array gives one common triple per pair.
\[
 \begin{array}{c|cccccc}
 (i,j)&(1,2)&(1,3)&(1,4)&(2,3)&(2,4)&(3,4)\\
 \text{In } A_i\cap A_j &(0,5,14)&(1,3,4)&(6,11,15)&(10,15,17)&(1,3,18)&(0,13,16)
 \end{array}
\]
Thus two nonnegative rounds cannot coexist under global distinctness. This is where the proof needs a decomposition into complete rounds. The supplementary file \texttt{theory/candidates\_21.csv} gives the 40 retained triples, their $z_T$ values and their residuals.

\paragraph{Why both thresholds are necessary.}
Read the next three rounds in order. The last column is the sum of $z_T$ within that round.
{\small\setlength{\arraycolsep}{3pt}
\[
\begin{array}{c@{\quad}lllllll@{\quad}r}
 1 &(0,8,16)&(1,3,4)&(2,13,19)&(5,11,14)&(6,9,18)&(7,12,20)&(10,15,17)&5\\
 2 &(0,13,16)&(1,3,18)&(2,19,20)&(4,7,12)&(5,9,14)&(6,11,15)&(8,10,17)&1\\
 3 &(0,5,14)&(1,3,15)&(2,17,19)&(4,11,12)&(6,10,13)&(7,9,20)&(8,16,18)&-6
\end{array}
\]}
The cumulative sums are $5,6,0$. LR loses at one and two rounds and ties at three. The file \texttt{theory/budget.py} checks the residuals, enumerates the covers and verifies this witness against \texttt{activity\_21.csv}.

\section{Comparing Fixed Schedules on the Nine-Person Table}\label{app:fixed}

\subsection{Reference scores, ties and reversal magnitudes}

Here SVM denotes the support vector classifier with a radial basis kernel. The exhaustive accuracies over 84 triples are $85.3248\%$ for the SVM, $83.2280\%$ for LR, $81.8661\%$ for 5-NN and $80.7736\%$ for 1-NN. We designated 1-NN versus 5-NN before seeing these results. We selected the LR versus 5-NN comparison after inspecting them. The ranking of these four models defines a reference on this fixed table. The same nine people and predictions enter all six comparisons.

The following counts refer to \emph{labeled schedules} and orient the score so that $\mu>0$. The deficit on a reversal is $-D$ in percentage points. A dash means that there were no reversals. Since $D=100S/5832$ for the integer score total $S$, a deficit greater than half a point is equivalent to $S\le-30$.
\begin{center}
\begin{tabular}{@{}llrrrrr@{}}
\toprule
 & & \multicolumn{3}{c}{Number of schedules} & \multicolumn{2}{c}{Deficit given $D<0$}\\
\cmidrule(lr){3-5}\cmidrule(l){6-7}
Comparison & Design & $D<0$ & $D=0$ & $D<-0.5$ & Mean & Max.\\
\midrule
5-NN vs.\ 1-NN & Random & 46,976 & 13,769 & 0 & 0.0675 & 0.3944\\
 & Balanced & 0 & 0 & 0 & --- & ---\\
LR vs.\ 5-NN & Random & 10,499,034 & 349,080 & 3,593,096 & 0.4420 & 3.3093\\
 & Balanced & 8 & 0 & 1 & 0.2743 & 0.6687\\
\bottomrule
\end{tabular}
\end{center}
The denominators are $133{,}987{,}980$ for random and $840$ for balanced. For LR versus 5-NN, fair tie breaking gives error rates of $7.9661\%$ and $0.9524\%$. Multiplying by the reference lead gives expected losses of $0.1085$ and $0.0130$ points in exhaustive accuracy. The half-point threshold was chosen for illustration.

\subsection{Enumeration and equal-variance comparisons}\label{app:census}

A fixed class identifies schedules up to one relabeling of all nine positions, permutation of rounds and reordering within rounds. We retain the partition of triples into rounds. There are 474 classes, or 473 if the grouping into rounds is forgotten. The latter count combines two ways of resolving the same set of triples.

To reproduce the enumeration, fix one round to $012,345,678$ and enumerate three additional unordered rounds among the 280 partitions, requiring twelve distinct triples. This gives $1{,}914{,}114$ lists. To compare two lists up to relabeling, map any one of the four source rounds to the first target round, trying the $3!(3!)^3$ permutations of groups and their members. Compare the sorted rounds. The number of labeled schedules in a class is $9!$ divided by the number of permutations preserving its unordered list of rounds. The weights sum to $133{,}987{,}980$, also equal to $280\cdot1{,}914{,}114/4$. Every fixed class is evaluated over all $9!$ assignments. Averaging with the labeled weights recovers the random comparator in Table~\ref{tab:har}.

For LR versus 5-NN, the table gives the range of strict reversal counts out of $362{,}880$ within each value of $Q$. Equation~\eqref{eq:nine} concerns a different score table. For these data, Appendix~\ref{app:overlap} gives variance $11257625/34720812+Q\cdot80747875/3214155168$.
\begin{center}
\begin{tabular}{@{}rrrr@{\hspace{10mm}}rrrr@{}}
\toprule
$Q$ & Classes & Min. & Max. & $Q$ & Classes & Min. & Max.\\
\midrule
0 & 1 & 3456 & 3456 & 22 & 71 & 26946 & 27498\\
8 & 2 & 11904 & 12176 & 24 & 96 & 28624 & 30864\\
12 & 6 & 16212 & 16494 & 26 & 80 & 30804 & 32098\\
14 & 7 & 18292 & 18617 & 28 & 56 & 32804 & 33784\\
16 & 23 & 20538 & 21252 & 30 & 32 & 34700 & 35988\\
18 & 33 & 22392 & 23310 & 32 & 8 & 36552 & 37476\\
20 & 58 & 24600 & 25326 & 34 & 1 & 39400 & 39400\\
\bottomrule
\end{tabular}
\end{center}
The widest range occurs at $Q=24$. The risk difference is $2240/362880=1/162$. The original alternative in Appendix~\ref{app:nineplans} has $Q=26$, 31,100 reversals and 992 ties on this table. The single balanced class has 3,456 reversals and no ties, giving the same probability as $8/840$.

\clearpage
\subsection{All six model pairs}\label{app:six}

For each model pair the slope in Appendix~\ref{app:overlap} is positive. Thus the same $97{,}361$ unordered pairs of classes differ in variance for each comparison. A disagreement means that the lower-variance class has higher loss under the indicated tie cost. The last column gives the largest positive increase in strict reversal risk, in percentage points, with zero when there is no increase.
\begin{center}
\begin{tabular}{@{}lrrrrrr@{}}
\toprule
 & \multicolumn{2}{c}{Strict reversals (\%)} & \multicolumn{3}{c}{Disagreements} & Max.\\
\cmidrule(lr){2-3}\cmidrule(lr){4-6}
Comparison & Random & Balanced & $p$ & $p+t/2$ & $p+t$ & increase\\
\midrule
5-NN vs.\ 1-NN & 0.03506 & 0 & 12,676 & 12,143 & 11,730 & 0.04960\\
LR vs.\ 1-NN & 0.81033 & 0 & 609 & 581 & 554 & 0.32793\\
SVM vs.\ 1-NN & 0.00000 & 0 & 0 & 0 & 0 & 0.00000\\
LR vs.\ 5-NN & 7.83580 & 0.95238 & 2 & 0 & 0 & 0.01653\\
SVM vs.\ 5-NN & 0.00082 & 0 & 11,218 & 11,961 & 11,427 & 0.01213\\
SVM vs.\ LR & 2.91293 & 0 & 897 & 867 & 841 & 1.09899\\
\bottomrule
\end{tabular}
\end{center}

In all six rows the single balanced class is among the minimizers of $p$ and has no ties. For LR versus 5-NN the two strictly adverse comparisons have signed differences $(60-294w)/362880$ and $(38-172w)/362880$ at tie cost $w\in[0,1]$. Both disagreements disappear for $w\ge19/86$. For SVM versus LR, the largest strict increase remains positive for all $w$ on the same schedule pair. These counts describe dependent comparisons on the same participants.

For the whole ranking, Kendall's $\tau_a$ is the number of concordant pairs minus discordant pairs, divided by six, with ties contributing zero. The exhaustive ranking is strict, so $\E\tau_a=1-\frac{2}{6}\sum_{j=1}^6(p_j+t_j/2)$ by linearity. This weights all pairs equally. Choosing the top model leads to a different loss, considered next.

\subsection{A four-way decision with arbitrary tie breaking}\label{app:four}

\paragraph{How the comparison was chosen.}
For each model pair and each pair of classes with different variances, subtract the strict reversal rate of the higher-variance schedule from that of the lower-variance schedule. The maximum over these comparisons on the development table occurs for SVM versus LR and the following two schedules. We then checked the choice of winner among all four models. We used the same two templates throughout this comparison, with one uniform random assignment to all rounds in each template.
\begin{center}
\begin{tabular}{@{}cll@{}}
\toprule
Round & $U$ & $V$\\
\midrule
1 & 048 \enspace 123 \enspace 567 & 056 \enspace 147 \enspace 238\\
2 & 056 \enspace 178 \enspace 234 & 057 \enspace 148 \enspace 236\\
3 & 057 \enspace 134 \enspace 268 & 058 \enspace 146 \enspace 237\\
4 & 067 \enspace 124 \enspace 358 & 078 \enspace 126 \enspace 345\\
\bottomrule
\end{tabular}
\end{center}

\paragraph{Variance of the six differences.}
All entries are in squared percentage points. Appendix~\ref{app:overlap} gives $N=(24+Q,108-2Q,Q,12)$ for this family. Since $Q_U=24$, $Q_V=26$ and $Q_{\mathrm{bal}}=0$, each variance difference between $V$ and $U$ is twice the corresponding slope.
\begin{center}
\begin{tabular}{@{}lrrr@{}}
\toprule
Comparison & $U$ & $V$ & Balanced\\
\midrule
5-NN vs.\ 1-NN & 0.14610 & 0.15451 & 0.04525\\
LR vs.\ 1-NN & 1.08168 & 1.14775 & 0.28892\\
SVM vs.\ 1-NN & 0.85946 & 0.91251 & 0.22287\\
LR vs.\ 5-NN & 0.92717 & 0.97742 & 0.32423\\
SVM vs.\ 5-NN & 0.81106 & 0.85673 & 0.26300\\
SVM vs.\ LR & 1.25507 & 1.32312 & 0.43846\\
\bottomrule
\end{tabular}
\end{center}

\clearpage
\paragraph{Pairwise evidence for a difference in the four-way decision.}
Let $M$ be the SVM. In the next table each cell gives the number of assignments in which $M$ loses to the specified competitor, followed by its number of ties. Each denominator is $9!$.
\begin{center}
\begin{tabular}{@{}lrrr@{}}
\toprule
Competitor & $U$ & $V$ & Balanced\\
\midrule
LR & $(15{,}024,384)$ & $(11{,}036,436)$ & $(0,0)$\\
5-NN & $(0,0)$ & $(4,4)$ & $(0,0)$\\
1-NN & $(0,0)$ & $(0,0)$ & $(0,0)$\\
\bottomrule
\end{tabular}
\end{center}
For SVM versus LR, the increase in $p+wt$ from $V$ to $U$ is $(3988-52w)/362880$, positive for all $0\le w\le1$. For a four-way choice let $e$ denote the probability of selecting someone other than $M$ from the empirical maximizers. Write $p_j,t_j$ for the probabilities of $M$ losing or tying against competitor $j$. Then
\[
 \max_j p_j\le e\le \sum_j(p_j+t_j).
\]
A strict loss against any one competitor prevents selection of $M$. To select a competitor it must at least tie $M$. The bounds require no independence and give $9!\,e_U\in[15024,15408]$ and $9!\,e_V\in[11036,11480]$. Hence $e_U-e_V\ge3544/362880$. The bounds allow different tie rules under $U$ and $V$.

\paragraph{How costly is the difference?}
Let $\mu_j$ be the exhaustive lead of $M$ over competitor $j$. The loss of exhaustive accuracy on selecting $j$ is $\mu_j$. Its expectation $\mathcal R$ lies between $(\min_j\mu_j)\max_j p_j$ and $\sum_j\mu_j(p_j+t_j)$. The relevant leads over LR and 5-NN are $10700/5103$ and $17650/5103$ points. Thus
\[
 \frac{(15024-11472)10700-8\cdot17650}{5103\cdot362880}
 \le \mathcal R_U-\mathcal R_V \le
 \frac{(15408-11036)10700}{5103\cdot362880}.
\]
The difference is between $0.0204$ and $0.0253$ percentage points. This loss concerns the same exhaustive reference used to define the winner.

\paragraph{Every contrast in the three leads.}
Write $y_T$ for the column of SVM correct-count leads over LR, 5-NN and 1-NN, in that order, on triple $T$. Put $G_j=\sum_{|T\cap T'|=j}y_Ty_{T'}^\top$ over ordered pairs of triples. For a given $T$ there are $20,45,18$ choices for $T'$ at overlaps $0,1,2$. Let $\Sigma_X$ denote the covariance of the three average leads in percentage points under schedule $X$. As their mean vector is common and $N(V)-N(U)=(2,-4,2,0)$,
\begin{align*}
 \Sigma_V-\Sigma_U
 &=\frac2{84}\left(\frac{100}{5832}\right)^2
 \left(\frac{G_0}{20}-\frac{2G_1}{45}+\frac{G_2}{18}\right)\\
 &=\frac{125}{3214155168}
 \begin{pmatrix}
 1749804&816100&707583\\
 816100&1174362&1161168\\
 707583&1161168&1364084
 \end{pmatrix}.
\end{align*}
The integer matrix $9G_0-8G_1+10G_2$ has leading principal minors $1749804$, $1388884115048$ and $288354862121710918$. All are positive. Hence the variance decreases for every nonzero linear combination of the three leads. Missing the winner depends on whether any lead crosses zero, a property that this covariance ordering does not determine.

\IfFileExists{outline.tex}{\input{outline}}{}
\end{document}